%% file: main_arxiv.tex
\documentclass[journal,10pt]{IEEEtran}

\usepackage[T1]{fontenc}
\usepackage[utf8]{inputenc}
\usepackage{cite}
\usepackage{graphicx}
\usepackage{amsmath}
\usepackage{amssymb}
\usepackage{booktabs}
\usepackage{adjustbox}
\usepackage{multirow}
\usepackage{array}
\usepackage{makecell}
\usepackage{url}
\usepackage[hidelinks]{hyperref}
\usepackage{orcidlink}

\graphicspath{{images/}{img/}{./}}
\newcommand{\MaxPages}{14}
\AtEndDocument{%
  \ifnum\value{page}>\MaxPages\relax
    \GenericWarning{}{^^J%
*** PAGE BUDGET EXCEEDED: \the\value{page} pages; target is \MaxPages. ***^^J}%
  \fi}

\newcommand{\SM}{the supplementary material}

\newcommand{\smproto}{Section~S-II}
\newcommand{\sminitial}{Section~S-III}
\newcommand{\smdep}{Section~S-IV}
\newcommand{\smfeat}{Section~S-V}
\newcommand{\smcomb}{Section~S-VI}
\newcommand{\smstat}{Section~S-VII}
\newcommand{\smgen}{Section~S-VIII}
\newcommand{\smgran}{Section~S-IX}
\newcommand{\sminterp}{Section~S-X}
\newcommand{\smmath}{Section~S-XI}

\newcommand{\smlc}{Section~S-XII}
\newcommand{\smacq}{Section~S-XIII}
\newcommand{\smnested}{Section~S-XIV}
\newcommand{\smlimits}{Section~S-XV}

\usepackage[table]{xcolor}
\definecolor{rulegray}{gray}{0.72}
\definecolor{rowtint}{gray}{0.957}
\definecolor{grouptint}{gray}{0.90}
\newcolumntype{?}{!{\color{rulegray}\vrule width 0.4pt}}

\begin{document}

\title{Predicting Neural Network Accuracy \\from Early Training:
Activation-Based \\Taylor Importance and Input Redundancy}

\author{Trisrota~Bose\,\orcidlink{0009-0002-0615-6009},
        Radu~Timofte\,\orcidlink{0000-0002-1478-0402},~\IEEEmembership{Senior~Member,~IEEE,}
        and~Dmitry~Ignatov\,\orcidlink{0000-0002-6339-1200},~\IEEEmembership{Member,~IEEE}%
\thanks{The authors are with the Chair for Computer Science~IV
(Computer Vision), Department of Computer Science and CAIDAS,
University of W\"urzburg, W\"urzburg, Germany.}}

\maketitle

\begin{abstract}
Designing a neural network involves training many candidates to find
the one that performs best, which is time-consuming and computationally
expensive. We ask whether a cheap internal measurement from the first
three training epochs improves prediction of final accuracy beyond
early accuracy alone. The measurement we study, activation-based Taylor
importance, estimates to first order how much the training loss would
change if each activation of a layer were removed individually, and
averages these estimates over the layer. On the independent
NAS-Bench-201 benchmark, adding Taylor to the early accuracies of a
language-model predictor lowers the mean absolute error (MAE) by
23.7--26.6\%, and all six primary tests
survive joint Holm correction; on the full test cohorts, Spearman rank
correlation rises by 0.19--0.22. The gain is not specific to the
language model: gradient-boosted trees given Taylor also improve on
all five metrics on all three NAS-Bench-201 datasets. On the LEMUR corpus, where Taylor was
selected as the best of seven layer statistics, it lowers RMSE from
9.09 to 8.47 and MAE on targets of at least 20\% from 6.51 to 6.01
accuracy points; a nested, architecture-grouped evaluation with the
prompt and learning rate selected on training folds lowers MAE from
7.08 to 6.81 over 1\,139 held-out records. Added on top of the
network's loss and confidence, Taylor improves 14 of 15 metric--dataset
pairs. Measuring Taylor takes 0.49 seconds per checkpoint, about
0.35\% of a training epoch. Code to reproduce all tables and figures:
\url{https://github.com/trisrota-commits/LAYER-ANALYSIS}.
\end{abstract}


\section{Introduction}
\label{sec:intro}

\begin{figure*}[t]
\centering
\includegraphics[width=\textwidth]{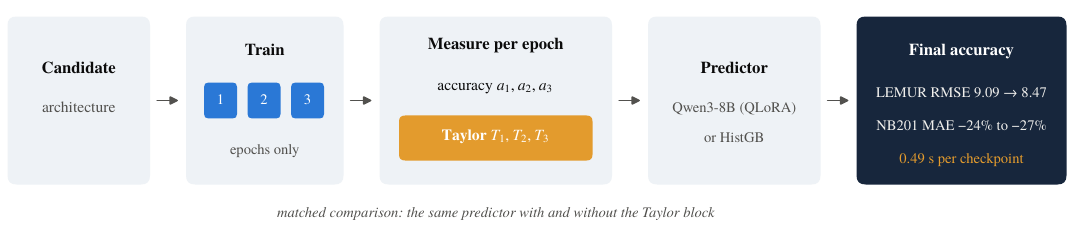}
\caption{Overview. Each candidate is trained for three epochs; at
each epoch we record validation accuracy and one layer-averaged
Taylor importance value, and a predictor fitted across run records
estimates the final accuracy. Every comparison holds the predictor
fixed and adds or removes the Taylor block. Headline results:
LEMUR RMSE falls from 9.09 to 8.47, NAS-Bench-201 MAE falls by
23.7--26.6\%, and extraction takes 0.49\,s per checkpoint.}
\label{fig:overview}
\end{figure*}

Designing a neural network architecture from scratch is a
time-consuming and complicated process. Each candidate architecture
generated during the design process is evaluated for accuracy, and
eventually only the best one is used, so the training spent on the
others is wasted. Several approaches avoid training every candidate
to completion.

Performance predictors estimate eventual accuracy from cheap
evidence: early training observations, properties of the untrained
network, or both~\cite{Elsken2019NAS,White2023NAS1000}.
Zero-cost proxies (ZCPs) score networks at
initialization~\cite{Mellor2021NASWithoutTraining,Tanaka2020SynFlow,Abdelfattah2021ZeroCost},
while learning-curve methods extrapolate partial
training~\cite{Domhan2015Extrapolating,Baker2018LearningCurve}
and surrogate models predict from architecture
encodings~\cite{Dudziak2020BRPNAS,Qin2025TransferrableSurrogates}.
A complementary source is the internal state of a partially
trained network, summarized through activations, gradients,
spectral properties, or sensitivity
measurements~\cite{Molchanov2019Taylor,MartinPengMahoney2021WeightWatcher}.

\begin{figure}[t]
\centering
\includegraphics[width=\columnwidth]{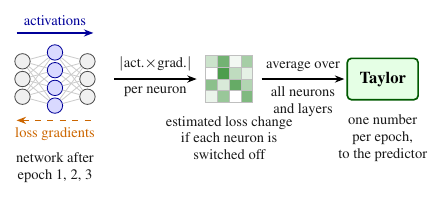}
\caption{Taylor importance in one picture. After each of the first three
epochs, one forward and one backward pass give every neuron's activation
and loss gradient; their product estimates how much the loss would change
if that neuron were switched off. Averaging these values over all neurons
and layers gives one Taylor number per epoch.}
\label{fig:taylor}
\end{figure}

We study activation-based Taylor importance as an additional input to
such a predictor (Fig.~\ref{fig:overview}). For each layer, it multiplies every output value by
how strongly the loss reacts to it and averages the size of these
products (Fig.~\ref{fig:taylor}). Each product estimates, to first order, how much the loss
would change if that one value were removed, the quantity used to
decide which parts of a network to prune~\cite{Molchanov2017Pruning,Molchanov2019Taylor}.
Two networks with the same early accuracy can have different Taylor
scores, because accuracy only counts right and wrong answers, whereas
activations and gradients change even when no prediction changes.
We give the statistic to a fine-tuned language model (Qwen) that reads
each training run as text together with its metadata, and check the
result with standard numerical predictors.

Taylor was chosen as the best of seven layer statistics on LEMUR.
Because this choice used the LEMUR test records, we check it in two
further ways: on NAS-Bench-201 with newly trained predictors, a corpus
that played no part in the choice, and with a nested evaluation on
LEMUR that refits the Taylor and no-layer predictors with the prompt
and learning rate selected on training folds only and tests them on
held-out architectures.
Further experiments compare Taylor with the network's loss and
confidence and test how stable and reliable its measurement is.

\subsection{Contributions}

Figure~\ref{fig:overview} summarizes the approach.

With three accuracy observations and ZCPs disabled, Taylor has the
lowest mean RMSE among seven individual layer statistics on the
115-record LEMUR test partition. On 106 records with targets of at
least 20\%, MAE decreases from 6.51 to 6.01 points; both record- and
seed-paired tests survive Holm correction on the partition used for
selection. A nested evaluation further provides a separate
out-of-fold estimate, with configuration selection inside the
training folds.
We replicate this on NAS-Bench-201: Taylor reduces primary Qwen MAE
by 23.7--26.6\%, with all six primary tests significant after joint
Holm correction. HistGB also benefits on both CIFAR datasets, so the
gain is not specific to the language-model predictor. Evaluated
alongside loss and confidence, the combined inputs give the lowest
observed MAE on both complete CIFAR cohorts.
Taylor extraction costs 0.49~s per checkpoint, against 139.53~s for a
training epoch, and a controlled acquisition study documents its
sensitivity to network mode, augmentation and batch size, its
variability, coverage and failures, and shows that batch rescaling
makes values comparable across batch sizes.
Adding ZCPs, more layer statistics, or individual-layer Taylor inputs
does not improve on Taylor alone. With three epochs of training, the
Taylor predictor's RMSE (8.47) is about a third of that of calibrated
SynFlow and NASWOT (27.80 and 24.45), which see no training.
A simple error breakdown explains why extra inputs can hurt and
motivates three side analyses (overlapping inputs, seed averaging,
dataset mix), and all 90 exploratory tests behind them are reported
with multiplicity correction.

Section~\ref{sec:related} positions the approach,
Section~\ref{sec:method} specifies the experiments,
and Section~\ref{sec:theory} develops the interpretive framework.
Section~\ref{sec:results} reports the results.
Sections~\ref{sec:discussion} and~\ref{sec:conclusion}
discuss their implications and conclude.
Detailed methods, tables, and supporting analyses are in \SM.

\section{Related Work}
\label{sec:related}

Neural architecture search reduces design effort through
reinforcement learning, parameter sharing, differentiable search, and
one-shot or hardware-aware
estimation~\cite{Zoph2017NASRL,Zoph2018NASNet,Pham2018ENAS,Bender2018OneShot,Liu2019DARTS,Cai2019ProxylessNAS},
and performance estimation aims to avoid fully training every
candidate. NAS-Bench-101 and NAS-Bench-201 provide reproducible
architecture evaluations within fixed search
spaces~\cite{Ying2019NASBench101,Dong2020NASBench201}, and surveys and
benchmark studies compare learning-curve extrapolation, weight sharing,
zero-cost proxies, and surrogate
models~\cite{Elsken2019NAS,White2023NAS1000,White2021Predictors}.
In that benchmark study, White et al.'s OMNI predictor combines an
architecture encoding with a learning-curve statistic (the sum of
training losses) and a zero-cost proxy in one model-based
predictor~\cite{White2021Predictors}; our predictor likewise combines
early accuracies with optional proxy inputs, and adds an internal layer
statistic. NATS-Bench extends the NAS-Bench-201 topology space with
more training runs and adds a size space~\cite{Dong2021NATSBench},
and NAS-Bench-x11 provides surrogate benchmarks with full learning
curves~\cite{Yan2021NASBenchx11}.
LEMUR instead contains heterogeneous architectures, datasets, and
training records~\cite{ABrain.NN-Dataset,ABrain.LEMUR2}, which
motivates the stratified evaluation in Section~\ref{sec:p3}.

\emph{Why early training is informative.}
Several studies show that the first phase of training shapes the
rest of it. Temporary input deficits early in training can permanently
impair a network, and the information in its weights rises quickly in
the first epochs~\cite{Achille2019CriticalPeriods}. Weights become
strongly interdependent within a few hundred
iterations~\cite{frankle2020early}, the early learning rate and batch
size determine the curvature and gradient noise of the later
trajectory~\cite{jastrzebski2020breakeven}, and after brief training
the gradient concentrates in a small subspace spanned by the top
Hessian eigenvectors~\cite{gurari2018tiny}. These results motivate
measuring a network's internal state after a few epochs rather than
only at initialization.

\emph{Learning curves and training speed.}
Learning-curve methods predict later performance from partial
training~\cite{Domhan2015Extrapolating,Baker2018LearningCurve}, and
Bayesian neural networks predict learning curves across
configurations~\cite{Klein2017LCNet}. Multi-fidelity schedulers such as
Hyperband and BOHB use partial training to stop unpromising candidates
early~\cite{li2018hyperband,Falkner2018BOHB}.
LC-PFN performs Bayesian curve extrapolation with a prior-fitted
network~\cite{Adriaensen2023LCPFN}, and ifBO uses a learned curve
surrogate to decide which configurations to continue
training~\cite{Rakotoarison2024ifBO}. More recent extrapolators
condition on the architecture graph~\cite{Ding2025GraphODE}, on task
difficulty estimated from the early curve~\cite{Li2026DALCE}, or on a
variable number of hyperparameters~\cite{Fredsgaard2026ICICLE}.
RiPPLE trains only a few anchor architectures, extrapolates their early
training-loss curves, and propagates the result over proxy and encoding
features~\cite{Yang2026RiPPLE}. Training-speed estimation ranks
architectures by the sum of their training losses, without a fitted
model~\cite{Ru2021SoTL}; our loss/confidence baseline includes early
training losses but is not a direct comparison with that method.
These methods model the curve or its loss; our predictor receives the
early accuracies directly and tests what an internal statistic adds.
Luo et al. split the risk of predicting the outcome of LLM fine-tuning
into an intrinsic limit and an optimization variance that observing
early training can reduce~\cite{Luo2026RiskDecomposition}; we instead
test the incremental usefulness of one activation--gradient
measurement through matched predictor comparisons.

\emph{Zero-cost proxies.}
Zero-cost proxies score networks at initialization.
NASWOT measures how differently the untrained network's units
switch on for different images~\cite{Mellor2021NASWithoutTraining},
SynFlow measures how much signal can pass through the untrained
weights, computed without any data~\cite{Tanaka2020SynFlow}, and
other proxies use initialization-time gradient and saliency
summaries~\cite{Abdelfattah2021ZeroCost,Lee2019SNIP,Wang2020GraSP},
including ZiCo, which uses the mean and spread of
gradients~\cite{Li2023ZiCo}. More recent proxies use feature-map
correlation~\cite{Jiang2023MeCo}, sample-wise activation
patterns~\cite{Peng2024SWAP}, the effective rank of activation
matrices~\cite{Husistein2025NEAR}, or the topology alone~\cite{Wu2024SED}; earlier proxies use
the neural-tangent-kernel spectrum and the number of linear
regions~\cite{Chen2021TENAS} or an expressivity score from forward
passes of the untrained network~\cite{Lin2022ZenNAS},
and AZ-NAS assembles several proxies~\cite{Lee2022AZNAS}; ParZC
learns how much each node's zero-cost statistics contribute instead
of aggregating them equally~\cite{Dong2025ParZC}, and
layer-level studies show that layers differ in how much they matter,
which motivates choosing inputs selectively~\cite{Zhang2022AllLayers}.
GreenFactory fits a random forest on many proxies to predict accuracy
directly~\cite{Cortes2025GreenFactory}, and FENAS combines four proxies
with a meta-predictor trained on few labelled
architectures~\cite{Mao2026FENAS}. Their
usefulness varies across search spaces and
tasks~\cite{Krishnakumar2022NASBenchSuiteZero,Lukasik2025ZeroCostRobustness}.
These proxies avoid training the candidate they score, although
learned combinations need performance-labelled architectures; our
Taylor measurements require three epochs of training.

\emph{Architecture-encoding predictors.}
A different family predicts from architecture structure.
BRP-NAS learns performance relations from architecture
graphs~\cite{Dudziak2020BRPNAS}, Qin et al. study transferable surrogates
in more expressive search spaces~\cite{Qin2025TransferrableSurrogates},
neural graph features such as operation counts and path lengths give
strong predictions, especially combined with zero-cost
proxies~\cite{Kadlecova2024GRAF}, and CAP and NN-Former learn graph
representations that need fewer annotated
architectures~\cite{Ji2024CAP,Xu2025NNFormer}. FLAN combines
flow attention with unified encodings and transfer learning to reduce
the cost of training accuracy predictors~\cite{Akhauri2024FLAN}, and
MetaD2A meta-learns a performance predictor across datasets so that
it transfers to an unseen dataset~\cite{Lee2021MetaD2A}, a setting
close to the cross-dataset structure of LEMUR.
These predictors use architecture representations, sometimes with
proxy or dataset information, but no training measurements of the
candidate; we add
early training measurements across heterogeneous architectures.

\emph{Internal training measurements.}
The closest studies use measurements from inside a training network.
Cao et al. \cite{Cao2021FeatureHistories} store the outputs of the
layer just before the classifier (penultimate features) at successive
checkpoints, fit a linear classifier on each, and combine their
predictions.
Reported NAS-Bench-201 overhead is about
half a candidate-training epoch.
Jiang et al.~\cite{jiang2024networkproperties} attach a small
frozen probe network to the model, measure a quantity called neural
capacitance on it during fine-tuning, fit a Bayesian ridge regression
between capacitance and validation accuracy, and read off the accuracy
predicted at zero capacitance.
Reported acquisition cost averages about 1.3
training-epoch times per observed epoch.
Unlike Taylor, both need extra storage or an added network: Cao et al.
store per-example features, and Jiang et al. add a probe. Acquisition costs follow each
study's protocol.

\emph{Closest concurrent work.}
Naik et al.~\cite{Naik2026Telemetry} predict final test accuracy from
early-training telemetry over 23\,788 hyperparameter-sweep runs of
ResNet-18, a small convolutional network, and an MLP on CIFAR-10 and
Fashion-MNIST, each capped at 15 epochs. Gradient-boosted trees use
summaries of training loss, training accuracy, gradient
signal-to-noise, and weight-norm growth over the first epochs, plus a
saturation fraction of penultimate-layer activations. In matched
comparisons, adding the gradient and weight signals to the loss and
accuracy curves improves prediction in all six architecture--dataset
domains, most on CIFAR-10 with ResNet-18. Their question is the closest
to ours, but they vary hyperparameters within three fixed
architectures, and none of their signals is an activation--gradient product; a
related quantity in our study, the dead-activation fraction, worsens
all five metrics when added to Taylor (\smcomb{}).

\emph{Language-model predictors.}
Language-model approaches use prompting or fine-tuning to map
structured experimental information to performance estimates~\cite{Song2024OmniPred,Jawahar2024LLMPP,ABrain.NNGPT}.
Within NNGPT, a fine-tuned LLM reads a network's code and predicts
which of two datasets yields the higher normalized accuracy at epoch
5~\cite{Hanouneh2026CodeToPrediction}; we predict numerical accuracy
from early training measurements.
ONNX-Net predicts accuracy across search spaces from text
descriptions of architectures alone~\cite{Qin2025ONNXNet}, the
regression language model RLM predicts the accuracy and latency of
networks from their ONNX text~\cite{Akhauri2026RLM}, and RZ-NAS
uses an LLM to generate architectures guided by zero-cost
proxies~\cite{Ji2025RZNAS}. Our use of Qwen belongs to this line, but
the contribution is the evaluation of additional predictor inputs, not
the use of a language model; Section~\ref{sec:classical} compares it
with classical predictors.

\emph{Layer statistics.}
Taylor criteria originated in pruning, where activation--gradient
products guide which components to
remove~\cite{Molchanov2017Pruning,Molchanov2019Taylor}; they are the
first-order counterpart of second-order saliency such as Optimal Brain
Damage~\cite{LeCun1989OBD}. Multiplying an input by the gradient of a chosen output score with
respect to it gives the ``gradient~$\times$~input'' attribution used
to explain predictions, whose relations to other attribution methods,
including DeepLIFT~\cite{Shrikumar2017DeepLIFT}, are analysed by Ancona
et al.~\cite{Ancona2018Attribution}. Taylor has the same algebraic form
but differentiates the training loss rather than an output score, and
applies it to hidden activations, averaging magnitudes over a layer
instead of explaining one prediction. Spectral analyses link weight
properties to training and model
quality~\cite{MartinMahoney2018SelfRegularization,MartinMahoney2019HeavyTailed,Olsen2025SGDtoSpectra},
and WeightWatcher summarizes weight
spectra~\cite{MartinPengMahoney2021WeightWatcher},
and CKA measures representation similarity~\cite{Kornblith2019CKA}.

\emph{How this work differs.}
Learning-curve methods and training-speed estimation use the accuracy
or loss curve, zero-cost proxies and architecture encoders see no
training, and language-model predictors have so far received
architecture or configuration descriptions or code. The internal measurements closest
to ours store per-example features, add a probe, or summarize gradients
and weights over hyperparameter sweeps within a few architecture--dataset
domains. We train
every candidate for three epochs and ask a narrower question: whether
one compact activation--gradient statistic, a layer-averaged Taylor
score from each epoch, improves prediction across heterogeneous
architectures beyond early accuracy and supplied loss/confidence
measurements. We test this through matched comparisons, a nested
evaluation that keeps the selection of Taylor out of testing, and an
independent NAS-Bench-201 replication.

\section{Method}
\label{sec:method}

\subsection{Corpus, Targets, and Splits}

The study uses LEMUR and nn-Dataset
\cite{ABrain.NN-Dataset,ABrain.LEMUR2}.
A \emph{record} is one training run of one architecture on one
dataset. All predictor experiments use one fixed copy of the data
(the frozen predictor snapshot) with 1\,151 records:
1\,139 classification records and 12 detection or segmentation
records (Table~\ref{tab:corpus}).
The quantity to predict (the target) is \texttt{best\_accuracy},
the best accuracy the run reached during full training, in percent.

\begin{table}[t]
\centering
\caption{Classification records in the frozen predictor
snapshot. Counts are run records, not unique architecture
names. Twelve additional detection/segmentation records
give 1\,151 records overall.}
\label{tab:corpus}
\small
\adjustbox{max width=\columnwidth}{%
\rowcolors{2}{}{rowtint}
\begin{tabular}{@{}l?r?l@{}}
\toprule
Dataset & Records & What the images show \\
\midrule
ImageNette    & 325 & 10 easy ImageNet classes, full-size photos \\
CIFAR-100     & 304 & 100 object classes, $32{\times}32$ color photos \\
MNIST         & 261 & Handwritten digits 0--9, $28{\times}28$ grayscale \\
SVHN          & 136 & House-number digits from street photos \\
CelebA-Gender & 84  & Celebrity faces, labeled male or female \\
CIFAR-10      & 24  & 10 object classes, $32{\times}32$ color photos \\
Places365     & 5   & 365 scene types, e.g.\ kitchen or beach \\
\midrule
Total         & 1\,139 & Seven classification datasets \\
\bottomrule
\end{tabular}}
\end{table}

The records are split into 978 training, 58 validation, and 115
test records, each test record a different architecture. We call
this the selection split, because Taylor and the main statistical
test (the primary endpoint) were chosen on it. The final predictor
is retrained on training and validation together. Every predictor is
trained six times with different random seeds (42--47), and all
compared inputs are evaluated on the same test records.
The nested evaluation instead splits the architectures into several
folds; for each fold, the input configuration is chosen using the
other folds only and then tested on that fold (\smnested{}).

\subsection{Layer Statistics and Input Blocks}
\label{sec:layerstats}

Seven statistics are measured in every convolutional and linear
layer after epochs 1--3 and then averaged over the layers (layers
that give no valid value are skipped). The WeightWatcher exponent
measures how heavy-tailed the eigenvalues of a layer's weights are;
gradient flow, the size of the gradient on a layer's weights, i.e.\
how strongly the layer is still being updated; dead-activation
fraction, the share of a layer's outputs that are (almost) zero;
Taylor importance, the average first-order loss change from removing
one output value of a layer; CKA redundancy, how similar a layer's outputs
are to those of the other layers; effective rank ratio, how many
independent directions a layer's weights use, as a fraction of the
maximum; and sensitivity, the relative rise in loss when a layer's
weights are set to zero.
Taylor is defined in \sminterp{} and the other statistics
in \smmath{}.

The predictor receives early accuracies $E$, an optional
layer-statistic block $\Lambda$, and an optional ZCP block
$Z$ comprising SynFlow, NASWOT, initialization gradient norm,
log parameter count, and depth.
A configuration selects blocks and statistics within
$\Lambda$.

\paragraph{Taylor importance}
Let $\mathcal B=\{(x_j,y_j)\}_{j=1}^{B}$ be an analysis minibatch of $B$
labelled examples and $\mathcal L_{\mathcal B}$ the training loss of
the network on it. For a supported layer $l$, let $A_l$ be its output
activation tensor on $\mathcal B$, and let $u$ index its $|A_l|$ elements
over batch, channel, and spatial positions, so that $A_{l,u}$ is a single
activation. Following~\cite{Molchanov2019Taylor}, multiply $A_l$
elementwise by gates $g_l$ and write $\mathcal L_{\mathcal B}(g_l)$ for the
resulting loss. With parameters, minibatch, and stochastic realization
fixed,
\begin{equation}
\label{eq:taylor-activation-gate}
\left.\frac{\partial\mathcal L_{\mathcal B}(g_l)}{\partial g_{l,u}}
\right|_{g_l=\mathbf 1}
= A_{l,u}\,\frac{\partial\mathcal L_{\mathcal B}}{\partial A_{l,u}} .
\end{equation}
To first order, removing $A_{l,u}$ ($g_{l,u}=0$) changes the loss by
$-A_{l,u}\,\partial\mathcal L_{\mathcal B}/\partial A_{l,u}$
\cite{Molchanov2017Pruning}. The layer score averages the magnitudes of
these changes,
\begin{equation}
\label{eq:taylor-layer-score}
T_l=\frac{1}{|A_l|}\sum_u
\left|A_{l,u}\,\frac{\partial\mathcal L_{\mathcal B}}{\partial A_{l,u}}\right| ,
\end{equation}
and the predictor receives, at checkpoint $k\in\{1,2,3\}$, the unweighted
mean over the set $\mathcal S_k$ of layers with finite scores,
\begin{equation}
\label{eq:taylor-run}
\overline T_k=\frac{1}{|\mathcal S_k|}\sum_{l\in\mathcal S_k}T_l .
\end{equation}
Absolute values precede averaging, so positive and negative contributions
do not cancel, and division by $|A_l|$ makes layers of different sizes
comparable. Pruning criteria instead score individual channels or
parameters, taking the magnitude after spatial
aggregation~\cite{Molchanov2017Pruning} or squaring
it~\cite{Molchanov2019Taylor}; $\overline T_k$ summarizes the network in a
single value, the activation-space counterpart of parameter-gate
sensitivity~\cite{Lee2019SNIP}.
The LEMUR extraction pipeline computes Taylor statistics in
training mode on one minibatch from the candidate's training
loader, using its configured batch size and the loss function
selected by the training wrapper. The classification fallback
uses mean-reduced cross-entropy, while model-defined losses
take precedence.
For NAS-Bench-201, the acquisition implementation computes
Taylor in training mode on one fixed 256-image training batch
per dataset, reused across checkpoints, with mean-reduced
cross-entropy.
The local expansion is detailed in \sminterp{}.

\subsection{Predictor and Evaluation}

The predictor is Qwen3-8B~\cite{Yang2025Qwen3}, fine-tuned
in 4-bit form with LoRA~\cite{Hu2022LoRA} as in
QLoRA~\cite{Dettmers2023QLoRA}, using rank 32,
scaling 64, and dropout 0.05.
It emits \texttt{best\_accuracy} and \texttt{best\_epoch}
as JSON~\cite{ABrain.NNGPT}.
Generation is greedy with at most 64 new tokens.
Prompt and optimization settings are in \smproto{}.
Fitting and inference run on NVIDIA RTX 3090 and 4090 GPUs with
24\,GB of memory, on the CVL Kubernetes cluster of the Chair for
Computer Science~IV (Computer Vision), University of W\"urzburg, and
on a dedicated workstation.

We report MAE, RMSE, Pearson and Spearman correlation,
and $R^2$. MAE is the average number of accuracy points by
which the predicted final accuracy misses the true value.
RMSE measures the same miss in accuracy points but weights
large errors more, so it exposes candidates that are badly
mispredicted. Pearson correlation measures whether
architectures with higher predicted accuracy also have higher
true accuracy, as a linear relationship. Spearman correlation
measures whether the predictor orders architectures correctly
from best to worst, which matters when choosing which
candidates to train fully. $R^2$ is the fraction of the
variation in true accuracy across architectures that the
predictor explains, relative to predicting the mean accuracy.
Six-seed summaries average metrics computed per fitted
predictor; predictions are ensembled only in the explicit
seed-averaging experiment.
The nested evaluation instead pools out-of-fold predictions.

To see how certain a difference is, we use the bootstrap: the test
records are drawn again at random, with replacement, the difference
between the two predictors is recomputed on the new draw, and this is
repeated many times; the middle 95\% of the recomputed differences
forms the interval. The bootstrap is \emph{paired}: both predictors
are always scored on the same drawn records. The 90 exploratory
comparisons use 10\,000 draws, and in each draw the metric is computed
for each of the six predictor seeds and then averaged.
The other analyses keep the number of draws fixed in their own
protocols: 20\,000 for the checks of the primary LEMUR result and for
the comparisons with classical predictors; 10\,000 for the
seed-averaging comparisons and for the separate epoch-3 baseline
comparison; and 5\,000 for the AUROC intervals, drawn separately within
each class so that both classes stay represented.
The checks of the primary result resample either the records or the
records and seeds together, and add a sign-flip test, which randomly
flips the sign of each architecture--seed difference to see how often
a gain this large appears by chance.
Definitions are in \smmath{} and complete outputs in \smstat{}.

\subsection{Primary and Exploratory Analyses}
\label{sec:endpoints}

Each difference is reported with a 95\% interval; an interval that
excludes zero supports the direction of the effect, whereas one that
includes zero cannot rule out no difference.
A $p$-value is the probability of a difference at least as large as
the observed one if the two methods truly performed the same; values
below 0.05 are conventionally called significant. A paired $t$ test
reports $t(\mathrm{df})$, the mean difference divided by its standard
error, with df degrees of freedom. When several tests are run
together, Holm or Bonferroni correction raises the $p$-values or
widens the intervals so that the chance of any false positive stays
at 5\%.
We use Holm correction for $p$-values, because it keeps the same
guarantee as Bonferroni while rejecting at least as often, and
Bonferroni correction for intervals, because Holm correction has no
simple interval form. For the exploratory tests we use the
Benjamini--Hochberg procedure, which tolerates a small share of false
positives and suits a search for patterns rather than a confirmation.
The supplement gives the reason for each procedure.
The selection-split comparison evaluates Taylor
against no-layer inputs on 106 test records with target
accuracy at least 20\%; the nine lower-target records
are reported separately.
Two primary tests compare the absolute errors of the two
predictors: once per record, after averaging the six seeds, and once
per seed, after averaging the records. Holm correction is applied to
these two tests. Both Taylor and this test were chosen on this same
split.

The other comparisons on all 115 test records are exploratory.
They fall into four groups; Holm correction~\cite{Holm1979} is
applied within each group, and the Benjamini--Hochberg
procedure~\cite{Benjamini1995FDR} limits the expected share of false
positives among the significant results across all 90 tests.
In the nested evaluation, the input configuration, prompt, and
learning rate are chosen using only the training folds, fixed, and
only then tested on the held-out fold (\smnested{}).

\subsection{Replication on NAS-Bench-201}
\label{sec:nb201-method}

We fit fresh predictors on NAS-Bench-201
\cite{Dong2020NASBench201} for CIFAR-10-valid
(CIFAR-10 scored on a held-out validation split),
CIFAR-100~\cite{Krizhevsky2009CIFAR}, and
ImageNet16-120~\cite{Chrabaszcz2017ImageNet16}
(120 ImageNet classes downsampled to $16{\times}16$ pixels).
We use a fixed sample of 1\,100 architectures, split into 772
training, 53 validation, and 275 test records per dataset.
Architectures that use the same operations in the same numbers,
only in different positions, are kept in the same part, so such
near-identical architectures never appear in both training and test.
Qwen is fine-tuned for seven epochs on training and validation
together, with predictor seeds 42--47.

Both conditions receive three early accuracies and no ZCPs;
Taylor adds measurements from epochs 1--3.
On CIFAR-10-valid, the early accuracies are the benchmark's own,
averaged over its training seeds, and the target is the highest point
of the seed-averaged validation-accuracy curve.
On CIFAR-100 and ImageNet16-120, the early accuracies come from our
own training runs, and the target is the benchmark's validation
accuracy at epoch 200, averaged over seeds 777 and 888.
The primary MAE comparisons keep architectures whose target is at
least 20\%: 273, 272, and 258 test architectures, respectively.
This 20\% cutoff was taken from the LEMUR analysis and fixed before
any NAS-Bench-201 result was seen; it is not the chance level of
each dataset.
Detailed protocols, pairing checks, and supporting
operation-group bootstrap analyses are in \smproto{}
and \smstat{}.

Taylor was selected on the LEMUR selection split
(Section~\ref{sec:features}); the NAS-Bench-201 cohort played no part
in that selection and is therefore the confirmatory test.
A further HistGB comparison trains four versions of the
predictor (accuracy; accuracy plus loss/confidence; accuracy plus
Taylor; all three), all measured in the same new training runs and
with the same settings (\smlc{}).
The controlled LEMUR acquisition study separately varies
measurement conditions (\smacq{}).

\section{A Risk Decomposition for Input-Block Selection}
\label{sec:theory}

This section explains \emph{why} adding an input block can help
or hurt a predictor. We split the predictor's error into parts
with different causes and use the split to state three
predictions that Section~\ref{sec:results} tests.

\subsection{Setup}

Let $Y\in[0,100]$ be the target best accuracy (\%) of an
architecture, and let $S\subseteq\{E,\Lambda,Z\}$ be the input
blocks given to the predictor: early accuracies $E$, layer
statistics $\Lambda$, and ZCPs $Z$. Write $U_S$ for the input
values. The risk $R(f)=\mathbb E[(Y-f(U_S))^2]$ of a predictor
$f$ is its mean squared error.

The best possible predictor from these inputs is
$f^\star_S(u)=\mathbb E[Y\mid U_S=u]$, the average target among
architectures with inputs $u$. In practice we fit a predictor
$\hat f_{S,n,\sigma}$ on $n$ training records with random seed
$\sigma$. Because $Y$ is bounded, its expected error splits
into three parts:
\begin{equation}
\label{eq:decomp}
\mathbb E_{n,\sigma}[R(\hat f_{S,n,\sigma})]
=
R(f^\star_S)+\mathcal A(S)+\mathcal E(S,n).
\end{equation}
The first part, $R(f^\star_S)$, is the error that remains even
with a perfect predictor, because the inputs do not determine the
target; only more informative inputs reduce it. The second,
$\mathcal A(S)$, is approximation error: the model family cannot
represent $f^\star_S$ exactly. The third, $\mathcal E(S,n)$, is
fitting error from a finite training set, and it can grow when
more inputs must be learned from the same $n$ records. Adding an
input block therefore helps only if it lowers the first part by
more than it raises the other two.

Predictors fitted with different seeds also disagree; this
disagreement is part of the fitting error $\mathcal E(S,n)$.
Given the training sample, the average disagreement is
\begin{equation}
\label{eq:seedvar}
b_S=
\mathbb E_{U_S}
\left[\operatorname{Var}_{\sigma}
\bigl(\hat f_{S,n,\sigma}(U_S)\bigr)\right].
\end{equation}
Averaging the predictions of $m$ conditionally independent seeds
divides this part by $m$ and leaves the rest unchanged:
\begin{equation}
\label{eq:ensemble}
\mathbb E\left[
\left(Y-\frac{1}{m}\sum_{j=1}^{m}
\hat f_{S,n,\sigma_j}(U_S)\right)^2
\right]
=a_S+\frac{b_S}{m},
\end{equation}
where $\bar f_S=\mathbb E_\sigma[\hat f_{S,n,\sigma}]$ is the
average over seeds and $a_S=\mathbb E[(Y-\bar f_S(U_S))^2]$ is
its error, which seed averaging cannot remove.
Seed averaging therefore lowers error most for configurations
whose seeds disagree most, and never below $a_S$.

\subsection{Conditional Redundancy}

An extra input block $Z$ can help only if it tells the predictor
something that the inputs in $S$ do not already tell it; we
call the opposite case \emph{conditional redundancy}.
Definition~1 makes this precise.

\emph{Definition 1.}
$Z$ is conditionally redundant for mean prediction given
$S$, that is, $Y$ is conditionally mean independent of $Z$
given $U_S$, if
$\mathbb E[Y\mid U_S,Z]=\mathbb E[Y\mid U_S]$
almost surely.
This is weaker than the Markov-blanket notion of a redundant
feature, which requires $Y$ to be conditionally independent of
$Z$ given $U_S$~\cite{Koller1996Optimal}.
In words: among architectures with the same values of $U_S$,
the average target does not depend on $Z$.

\emph{Remark 1.}
If $Z$ is redundant, the best possible predictor is the same
with or without $Z$, so the first part of \eqref{eq:decomp} does
not change. Only the other two parts can differ:
\begin{equation}
\label{eq:prop1}
\begin{aligned}
&\mathbb E_{n,\sigma}[R(\hat f_{S\cup Z})]
-\mathbb E_{n,\sigma}[R(\hat f_S)]\\
&\quad=\mathcal A(S\cup Z)-\mathcal A(S)
+\mathcal E(S\cup Z,n)-\mathcal E(S,n).
\end{aligned}
\end{equation}
Adding $Z$ gives the model more inputs to fit from the same $n$
records. If this does not lower the fitting term, the difference
is at least $\mathcal A(S\cup Z)-\mathcal A(S)$, and it is
nonnegative when the two approximation terms are equal: a
redundant block then cannot help, and it hurts when fitting
becomes harder.

The practical question is therefore whether an input adds
information, not only whether it is cheap. Taylor and several
ZCPs are built from sensitivity-type measurements, so they may
overlap; Section~\ref{sec:results} tests whether they complement
or substitute for each other. Extended derivations, including
the absolute-error version, are in \sminterp{}
(Proposition~S5).

\subsection{Taylor as Local Activation Sensitivity}
\label{sec:taylor-theory}

This subsection states what the Taylor score measures and why it
can carry information that early accuracy does not. The three
statements below are exact; proofs are in \sminterp{}
(Propositions~S4, S1, and S6--S7), with extensions to residual
paths (Proposition~S2) and to the layer-averaged score
(Proposition~S3).

We need three quantities. The logit residual of example $j$,
$r_j=\nabla_{z_j}\mathcal L_{\mathcal B}=(p_j-e_{y_j})/B$, is the
gap between the predicted class probabilities and the one-hot
label, so it measures how wrong the network still is. The
Jacobian $J_l$ of the batch logits with respect to $A_l$ measures
how strongly layer~$l$ moves the outputs. The gate kernel
$K_l=J_l\operatorname{diag}(A_l)^2J_l^{\mathsf T}$ combines this
influence with the activation sizes. Write $N_l=|A_l|$.

\emph{Proposition 1 (sensitivity).}
The gate gradient $\gamma_l$ of \eqref{eq:taylor-activation-gate}
satisfies $N_lT_l=\|\gamma_l\|_1$ and
$\|\gamma_l\|_2^2=r^{\mathsf T}K_lr$.
Hence $\epsilon N_lT_l$ is the worst-case linearized loss change
under elementwise relative activation perturbations of size at
most $\epsilon$, and
\begin{equation}
\label{eq:brier-bound}
N_lT_l\le\bigl(N_l\,\lambda_{\max}(K_l)\,\beta_{\mathcal B}/B\bigr)^{1/2},
\end{equation}
where $\beta_{\mathcal B}$ is the minibatch Brier score, the mean
squared gap between predicted probabilities and labels.
In words: $\epsilon N_lT_l$ is the largest loss change, to first
order, when each activation of the layer is shifted up or down by at
most a fraction $\epsilon$, and Taylor can be large only when the
product of how wrong the network still is ($\beta_{\mathcal B}$) and
how strongly the layer influences the outputs ($\lambda_{\max}(K_l)$)
is large.

\emph{Proposition 2 (signed score).}
If the map from $A_l$ to the logits is positively homogeneous of
degree one (bias-free, unnormalized, without bypassing skip
connections), then
$\sum_uA_{l,u}\partial\mathcal L_{\mathcal B}/\partial A_{l,u}
=\mathcal L_{\mathcal B}-\overline H_{\mathcal B}$, the loss minus
the mean predictive entropy, in every such layer.
In words: without the absolute values in \eqref{eq:taylor-layer-score},
the score would equal the same output quantity in every such layer
and carry no layer-specific information. The absolute values
prevent this cancellation, but Taylor can still overlap with loss
and confidence signals; the four-arm comparison in
Section~\ref{sec:lc-results} tests whether it adds to them.

\emph{Proposition 3 (separation).}
In a scalar logistic model trained by gradient flow, states with
identical accuracy have distinct Taylor values and distinct times
to the decision boundary; at intermediate horizons, Taylor reduces
the minimum squared prediction error from $1/4$ to $0$.
With an unknown learning rate, one checkpoint does not determine
the crossing time, but two checkpoints do.
In words: two models can look identical by accuracy yet differ in
how soon they will improve, and Taylor tells them apart. Accuracy
alone can only guess, while Taylor from two checkpoints predicts
exactly.

In this model, therefore, Taylor is not conditionally redundant
given early accuracy (Definition~1). It is not the only signal
that helps: the loss separates the same states. And no
early-training input can predict final accuracy if later training
changes in ways that are not observed (\sminterp{}). Whether this
mechanism operates in real network populations is tested in
Section~\ref{sec:results}.

\subsection{Three Predictions}
\label{sec:predictions}

The framework suggests three things to check in the data
(Section~\ref{sec:results}). \textbf{P1:} layer statistics and ZCPs
may carry overlapping information, so the more a layer statistic
helps on its own, the less adding the ZCP block should help on top of
it. \textbf{P2:} averaging the predictions of several seeds cancels
part of their random disagreement and lowers squared error;
configurations whose seeds disagree more should gain more.
\textbf{P3:} when accuracy levels differ strongly between datasets,
or between collapsed and normal runs, a predictor that only
recognizes the group already achieves high pooled correlation and
$R^2$; results within a single group show how well it ranks
architectures within one task. P2 follows directly from
\eqref{eq:ensemble}; P1 and P3 are expectations that the data can
confirm or contradict.

\section{Results}
\label{sec:results}

\subsection{Replication on NAS-Bench-201}
\label{sec:nb201-results}

\begin{table*}[t]
\centering
\caption{NAS-Bench-201 Qwen replication. Primary MAE uses
targets at least 20\% ($n$); $\Delta$ is no-layer minus Taylor
MAE, with an unadjusted record-paired 95\% $t$ interval.
Both $p_{\mathrm{H6}}$ columns use joint Holm correction across
six primary tests. Spearman $\rho$ uses all 275 test
architectures. Values are means of metrics computed
separately for seeds 42--47.}
\label{tab:nb201-main}
\small
\setlength{\tabcolsep}{4pt}
\adjustbox{max width=\textwidth}{%
\rowcolors{2}{}{rowtint}
\begin{tabular}{@{}l?r?r?r?r?l?r?r?r?r@{}}
\toprule
Dataset & $n$ & \makecell{No-layer\\MAE}
 & \makecell{Taylor\\MAE} & $\Delta$ & 95\% CI
 & \makecell{Record-paired\\$p_{\mathrm{H6}}$}
 & \makecell{Seed-paired\\$p_{\mathrm{H6}}$}
 & \makecell{$\rho$\\no layer} & \makecell{$\rho$\\Taylor} \\
\midrule
CIFAR-10-valid & 273 & 2.92 & \textbf{2.23} & $+0.69$
 & $[0.42,0.97]$ & $4.7\times10^{-6}$ & $3.8\times10^{-4}$
 & 0.495 & \textbf{0.707} \\
CIFAR-100 & 272 & 3.74 & \textbf{2.74} & $+0.99$
 & $[0.63,1.35]$ & $7.2\times10^{-7}$ & $3.8\times10^{-4}$
 & 0.584 & \textbf{0.806} \\
ImageNet16-120 & 258 & 4.47 & \textbf{3.41} & $+1.07$
 & $[0.65,1.48]$ & $3.7\times10^{-6}$ & $3.8\times10^{-4}$
 & 0.513 & \textbf{0.698} \\
\bottomrule
\end{tabular}}
\end{table*}

\begin{figure*}[t]
\centering
\includegraphics[width=0.70\textwidth]{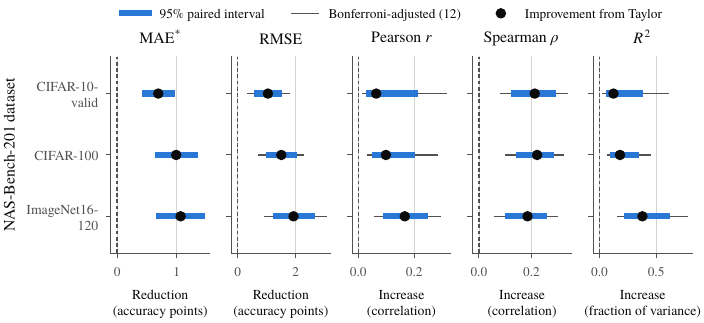}
\caption{NAS-Bench-201 replication with freshly fitted Qwen
predictors. Improvement from
Taylor; positive values favour Taylor. *MAE uses the primary
population and record-paired 95\% $t$ intervals (Holm-significant;
no Bonferroni line, as Holm correction is applied in Table~\ref{tab:nb201-main});
RMSE, Pearson, Spearman, and $R^2$ use all 275 test architectures,
with 95\% operation-group bootstrap intervals (10\,000 draws) and
Bonferroni adjustment across 12 intervals.}
\label{fig:nb201}
\end{figure*}

NAS-Bench-201 is the confirmatory test: it played no part in
selecting Taylor. Taylor reduces primary MAE by 23.7\% on CIFAR-10-valid,
26.6\% on CIFAR-100, and 23.9\% on ImageNet16-120
(Table~\ref{tab:nb201-main}).
Taylor lowers the error for every one of the six predictor seeds on
each dataset. All six primary tests stay significant after Holm
correction, and bootstrap intervals that resample whole groups of
similar architectures (operation groups) exclude zero.
Spearman correlation on all test architectures rises
by 0.21, 0.22, and 0.19, respectively, and ImageNet16-120
$R^2$ rises from 0.23 to 0.61.
The other four metrics (RMSE, Pearson, Spearman, $R^2$) also improve
on every dataset, and all 12 of their intervals exclude zero even
after Bonferroni correction (Fig.~\ref{fig:nb201}).

\subsection{The Gain Is Not Specific to the Language Model}
\label{sec:notqwen}

HistGB also benefits: MAE on all test architectures
decreases from 2.70 to 1.85 on CIFAR-10-valid and from
3.37 to 2.52 on CIFAR-100, with Bonferroni-adjusted
operation-group intervals excluding zero; ridge improves
CIFAR-100 MAE by 0.55 under the same adjustment and is
inconclusive on CIFAR-10-valid.
Full results are in \smstat{}.
In the four-version HistGB comparison of
Section~\ref{sec:lc-results}, which uses its own training runs,
adding Taylor to accuracy alone improves all five metrics on all
three datasets, and every interval excludes zero even after
Bonferroni correction over 40 intervals (\smlc{}).
On LEMUR, the classical predictors respond less uniformly
(Section~\ref{sec:classical}).

\subsection{LEMUR: Selected Comparison and Nested Evaluation}
\label{sec:primary}

\begin{figure}[t]
\centering
\includegraphics[width=\columnwidth]{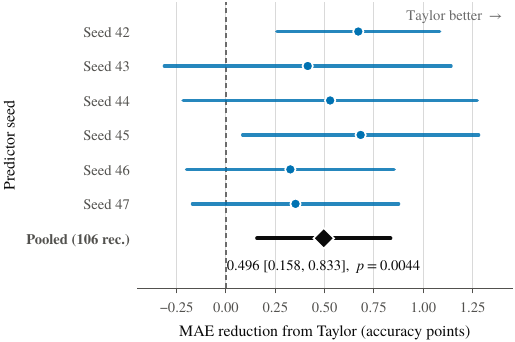}
\caption{MAE reduction from Taylor on the 106 test records
with targets at least 20\%, by predictor seed and pooled
over records. Bars are 95\% confidence intervals.
Every seed improves.}
\label{fig:primary}
\end{figure}

Taylor was chosen from seven statistics on this split
(Section~\ref{sec:features}), so these tests use the same data on
which it was chosen.
On the 106 test records with target accuracy at least 20\%,
Taylor lowers MAE from 6.51 to 6.01 points
(Table~\ref{tab:primary}).
Compared architecture by architecture, the error drops by 0.50
points on average (95\% CI $[0.16,0.83]$, $t(105)=2.915$,
$p=0.0044$). Every predictor seed improves, by 0.33--0.68 points
($t(5)=7.761$, $p=0.0006$).
After Holm correction for these two tests, $p=0.0044$ and $0.0011$.
Fig.~\ref{fig:primary} shows the seed-level comparisons.

\begin{table}[t]
\centering
\caption{Selected and supporting Taylor/no-layer comparisons,
three accuracy observations, ZCPs disabled, means across
predictor seeds 42--47. Positive $\Delta$ favors Taylor.
The first row's two tests form the Holm-corrected family.
$p_{\mathrm{rec}}$: record-paired $t$-test on seed-averaged
absolute errors; $p_{\mathrm{seed}}$: seed-paired $t$-test.
RMSE does not decompose by record, so it has no
record-paired test.}
\label{tab:primary}
\small
\setlength{\tabcolsep}{3pt}
\adjustbox{max width=\columnwidth}{%
\rowcolors{2}{}{rowtint}
\begin{tabular}{@{}l?r?r?r?r?r@{}}
\toprule
Comparison & No layer & Taylor & $\Delta$
 & $p_{\mathrm{rec}}$ & $p_{\mathrm{seed}}$ \\
\midrule
\textbf{MAE, targets $\geq20\%$ (106)}
 & 6.51 & \textbf{6.01} & $\mathbf{+0.50}$
 & \textbf{0.0044} & \textbf{0.0006} \\
\midrule
MAE, all records (115)
 & 6.30 & 5.90 & $+0.40$ & 0.0268 & 0.0017 \\
RMSE, targets $\geq20\%$
 & 9.36 & 8.66 & $+0.69$ & --- & 0.0131 \\
RMSE, all records
 & 9.09 & 8.47 & $+0.62$ & --- & 0.0170 \\
\midrule
MAE, targets $<20\%$ (9)
 & 3.89 & 4.58 & $-0.69$ & 0.5503 & --- \\
\bottomrule
\end{tabular}}
\end{table}

Four further tests point the same way: a bootstrap over records and
seeds (CI $[0.11,0.92]$, $p=0.0127$), a bootstrap over records
($p=0.0012$), the Wilcoxon test~\cite{Wilcoxon1945}, which uses only
the ranks of the differences ($p=0.0111$), and the sign-flip test
($p=0.0002$). The median absolute error decreases from 4.70 to 4.51,
and the mean error after dropping the 20\% smallest and 20\% largest
errors from 5.16 to 4.72, so the gain is not driven by a few
extreme records.
Full outputs are in \smstat{} and resampling definitions
in \smmath{}.
Across all 115 records, Taylor retains lower mean MAE
and RMSE.

\emph{Nested grouped evaluation.}
The nested evaluation chooses the input configuration, prompt, and
learning rate on three development folds of architectures and fixes
them before the held-out folds are evaluated. On each held-out fold,
Taylor and no-layer predictors are refitted with the selected prompt
and learning rate.
Across 1\,139 classification records and six predictor seeds,
Taylor gives mean MAE 6.8115 versus 7.0754 without layer inputs
(lower in all six seeds) and RMSE 12.3685 versus 12.6246 (lower
in four). The MAE interval excludes zero before correction
($[0.019, 0.524]$); after Bonferroni correction over the five
metrics, none does.

Partitions, selections, and fold results are in \smnested{}.
The 90 exploratory LEMUR comparisons, with within-family Holm and
global Benjamini--Hochberg correction, are reported in \smstat{};
the evidence for Taylor that survives correction for multiple
testing comes from the primary test above and the NAS-Bench-201
replication.

\subsection{Beyond Loss and Confidence}
\label{sec:lc-results}

\begin{table}[t]
\centering
\caption{Matched four-arm HistGB comparison, test records with
targets at least 20\% (273, 272, and 187 records). A: early
accuracy; LC: loss and confidence; T: Taylor. Bold marks the
lowest error per row. $^\dagger$Partial, nonrandom cohort.}
\label{tab:fourarm}
\small
\setlength{\tabcolsep}{3pt}
\adjustbox{max width=\columnwidth}{%
\rowcolors{2}{}{rowtint}
\begin{tabular}{@{}l?l?r?r?r?r@{}}
\toprule
Dataset & Metric & A & A+LC & A+T & A+LC+T \\
\midrule
CIFAR-10-valid & MAE & 2.97 & 1.63 & 1.96 & \textbf{1.43} \\
 & RMSE & 4.78 & 2.94 & 3.65 & \textbf{2.36} \\
CIFAR-100 & MAE & 3.45 & 2.28 & 2.36 & \textbf{2.02} \\
 & RMSE & 5.24 & 4.62 & \textbf{3.90} & 4.01 \\
ImageNet16-120$^\dagger$ & MAE & 3.68 & \textbf{1.57} & 2.66 & 1.60 \\
 & RMSE & 5.19 & 2.44 & 3.77 & \textbf{2.31} \\
\bottomrule
\end{tabular}}
\end{table}

The HistGB comparison (Table~\ref{tab:fourarm}, \smlc{}) trains four
versions of the predictor: accuracy (A), accuracy plus
loss/confidence (A+LC), accuracy plus Taylor (A+T), and all signals
(A+LC+T). LC contains five output signals at each of the three
epochs: training loss, loss on a fixed probe batch, the probability
of the correct class, the probability of the top class, and the
entropy of the prediction.
All signals together give the lowest observed MAE and
highest Spearman correlation on the complete CIFAR cohorts.
Accuracy with Taylor gives the lowest RMSE of all four arms on
CIFAR-100.
On targets at least 20\%, adding Taylor to A+LC improves
all five metrics on both complete CIFAR cohorts: MAE by
0.1937 and 0.2584 points, with operation-group 95\% intervals
$[-0.0030,0.4365]$ and $[-0.0011,0.5300]$, and RMSE by
0.5782 and 0.6122 points (19.7\% and 13.2\%).
With the planned (percentile) intervals, the CIFAR-100 intervals
for RMSE, Spearman correlation, and $R^2$ exclude zero before
correction; after Bonferroni correction over 40 intervals per
dataset, none does.
The reverse direction is supported more strongly: adding loss and
confidence to accuracy and Taylor improves four of five metrics on
CIFAR-10-valid, all five on the partial ImageNet16-120 cohort, and
Spearman correlation on CIFAR-100, with intervals that exclude zero
after the same correction.
\begin{table}[t]
\centering
\caption{Adding Taylor to accuracy and loss/confidence
(A+LC versus A+LC+T), HistGB, all available test records
(275, 275, and 198). Reductions are in accuracy percentage
points; positive values favour Taylor. Post-hoc, unadjusted 95\%
BCa intervals from 100\,000 paired operation-family bootstrap
draws~\cite{Efron1987BCa}. Bold intervals exclude zero.
$^\dagger$Partial, nonrandom cohort.}
\label{tab:lc-bca}
\small
\setlength{\tabcolsep}{3pt}
\adjustbox{max width=\columnwidth}{%
\rowcolors{2}{}{rowtint}
\begin{tabular}{@{}l?l?r?r?r?c@{}}
\toprule
Dataset & Metric & A+LC & A+LC+T & Reduction & BCa 95\% interval \\
\midrule
CIFAR-10-valid & MAE & 1.615 & \textbf{1.424} & $+0.191$ & $\mathbf{[0.014,\ 0.465]}$ \\
 & RMSE & 2.928 & \textbf{2.351} & $+0.576$ & $\mathbf{[0.087,\ 1.420]}$ \\
CIFAR-100 & MAE & 2.349 & \textbf{2.094} & $+0.255$ & $\mathbf{[0.018,\ 0.555]}$ \\
 & RMSE & 4.817 & \textbf{4.241} & $+0.576$ & $\mathbf{[0.110,\ 1.352]}$ \\
ImageNet16-120$^\dagger$ & MAE & \textbf{1.569} & 1.596 & $-0.027$ & $[-0.153,\ 0.103]$ \\
 & RMSE & 2.428 & \textbf{2.296} & $+0.131$ & $[-0.012,\ 0.318]$ \\
\bottomrule
\end{tabular}}
\end{table}

As a check added after the planned analysis, on all available test
records (Table~\ref{tab:lc-bca}), we also computed BCa
intervals~\cite{Efron1987BCa}, bootstrap intervals adjusted for bias
and skew, resampling whole operation families (100\,000 draws, no
correction for multiple tests). They exclude zero for the MAE and RMSE
reductions on both complete CIFAR cohorts: MAE by 0.191
$[0.014,0.465]$ and 0.255 $[0.018,0.555]$ points, RMSE by 0.576
$[0.087,1.420]$ and 0.576 $[0.110,1.352]$ points.
Across all five metrics, BCa intervals exclude zero for nine of the
ten CIFAR pairs, all but CIFAR-10-valid Spearman, and Zou's
interval for the difference between two correlations, which treats
architectures as independent, is positive for the Pearson increase
on all three datasets (\smlc{}).
The CIFAR-100 Spearman increase ($+0.058$) remains positive after
Bonferroni adjustment over 15 metric--dataset comparisons, with
interval $[0.003,0.165]$.
The result depends on the interval type: the plain percentile
intervals from the same bootstrap include zero for every comparison
except CIFAR-100 Spearman.
On the partial ImageNet16-120 cohort, only the Pearson interval
excludes zero, and its lower end lies so close to zero that it flips
sign with the number of draws.

\subsection{Which Inputs Are Selected, and at What Cost}
\label{sec:features}

\begin{figure}[t]
\centering
\includegraphics[width=\columnwidth]{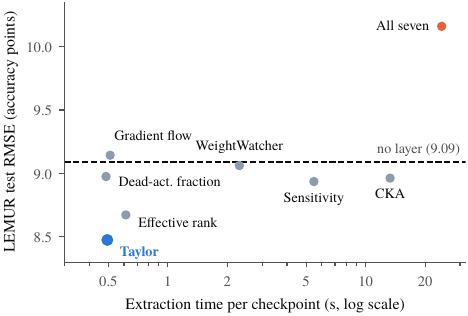}
\caption{Extraction cost per checkpoint against LEMUR RMSE for
each single statistic and the full block (three accuracies, ZCPs
disabled, means over seeds 42--47). The dashed line is the
no-layer predictor. Taylor has the lowest RMSE at 0.49\,s per
checkpoint, 0.35\% of a 139.5\,s training epoch.}
\label{fig:cost}
\end{figure}

Taylor gives the lowest mean RMSE and MAE and the highest
Pearson correlation and $R^2$ among the seven individual
statistics with three accuracies and ZCPs disabled
(Table~\ref{tab:singlefeat}).
WeightWatcher has slightly higher Spearman correlation.
The full feature block instead increases mean RMSE
relative to no layer.
Taylor is also among the cheapest statistics to extract
(Fig.~\ref{fig:cost}).

\begin{table}[t]
\centering
\caption{Individual statistics with three early accuracies
and ZCPs disabled, on 115 test records.
Entries are mean metrics across seeds 42--47.
Bold identifies the best observed mean.}
\label{tab:singlefeat}
\small
\setlength{\tabcolsep}{4pt}
\adjustbox{max width=\columnwidth}{%
\rowcolors{2}{}{rowtint}
\begin{tabular}{@{}l?r?r?r?r?r@{}}
\toprule
Layer input & RMSE & MAE & $r$ & $\rho$ & $R^2$ \\
\midrule
No layer & 9.09 & 6.30 & 0.9327 & 0.8209 & 0.8386 \\
WeightWatcher & 9.06 & 6.23 & 0.9358 & \textbf{0.8224} & 0.8396 \\
CKA & 8.96 & 6.23 & 0.9347 & 0.8132 & 0.8431 \\
Effective rank & 8.67 & 6.10 & 0.9341 & 0.8180 & 0.8530 \\
Taylor importance & \textbf{8.47} & \textbf{5.90}
 & \textbf{0.9401} & 0.8218 & \textbf{0.8595} \\
Gradient flow & 9.14 & 6.42 & 0.9342 & 0.8168 & 0.8367 \\
Sensitivity & 8.94 & 6.09 & 0.9360 & 0.8186 & 0.8438 \\
Dead-act.\ fraction & 8.98 & 6.19 & 0.9290 & 0.8066 & 0.8426 \\
All seven & 10.16 & 6.63 & 0.9068 & 0.7799 & 0.7967 \\
\bottomrule
\end{tabular}}
\end{table}

The preferred statistic depends on the input setting:
sensitivity leads with two accuracy observations, where Taylor
still improves all five metrics over no layer,
while gradient flow leads by prediction error with
three observations and ZCPs enabled (\smfeat{}).
Among numerical baselines, three-observation
XGBoost~\cite{Chen2016XGBoost} gives RMSE 8.76 and
MAE 6.14. Qwen with Taylor has slightly lower observed RMSE
and MAE, but post-hoc paired BCa intervals~\cite{Efron1987BCa}
from 100\,000 test-record bootstrap draws include zero for all
five metrics, before and after Bonferroni adjustment across the
five. Zero-cost proxies measured before training and turned into
accuracy predictions by a fitted straight line have RMSE above 24
(\sminitial{}).

The tested additions to Taylor give no supported
improvement. Sensitivity slightly lowers mean MAE
and raises rank correlation, and gradient flow
slightly raises both correlations, but their
paired intervals include zero.
Every tested pair or triple has higher mean RMSE
than Taylor alone (\smcomb{}).
Layer-averaged inputs also have better observed means
than individual-layer inputs, with RMSE 8.47 versus 9.05.
The initialization-time comparison on 86 matched records
gives RMSE 24.82 for the calibrated Taylor proxy and
9.17 for the early-training Taylor/Qwen predictor
(\smgran{}).

Taylor's measured extraction cost is 0.49~s per checkpoint,
against 2.30~s for WeightWatcher, 5.48~s for sensitivity,
13.30~s for CKA, and 24.25~s for all seven statistics.
One candidate-training epoch averages 139.53~s
in the cost benchmark (\smfeat{}).

The controlled acquisition study (\smacq{}) complements
these costs with measurement guidance.
Turning on data augmentation leaves the ranking of architectures by
Taylor practically unchanged (rank correlation at least 0.999), and
so does measuring on 128 instead of 32 images in evaluation mode
(at least 0.993).
Switching the network from evaluation to training mode changes the
ranking more. With a mean loss, the size of Taylor depends on the number of
images measured, but multiplying it by that number makes values from
different batch sizes nearly equal.
Coverage, variability, state checks, failures, and
condition-specific results are reported in full.

\subsection{P1: Input-Block Substitution}
\label{sec:p1}

\begin{figure}[t]
\centering
\includegraphics[width=\columnwidth]{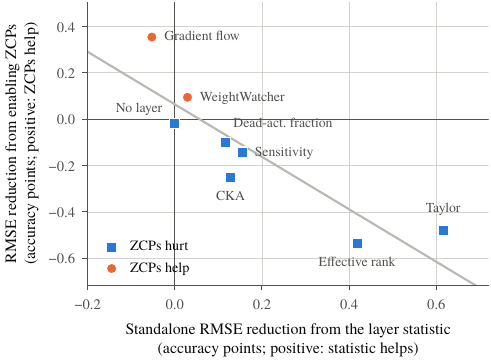}
\caption{Descriptive substitution analysis on the same
115 test records and seeds 42--47.
The horizontal axis is standalone layer-input RMSE benefit;
the vertical axis is the benefit of enabling ZCPs.
Positive values indicate improvement.
The line is a least-squares fit; both axes contain the
ZCP-disabled RMSE with opposite signs
(Section~\ref{sec:p1}).}
\label{fig:subst}
\end{figure}

For each layer input, two benefits are computed. The
\emph{layer benefit} is how much that input lowers RMSE compared with
no layer input, both without ZCPs. The \emph{ZCP benefit} is how much
adding the ZCPs then lowers RMSE further.
Fig.~\ref{fig:subst} shows the three-observation comparison.

The two coordinates share the ZCP-disabled RMSE with
opposite signs, so a negative association arises even
without substitution: if ZCP-enabled RMSE were unrelated
to ZCP-disabled RMSE, the observed spreads alone would give
$r\approx-0.85$ (observed $r=-0.881$).
The direct comparison is between the two RMSE columns.
Across the eight conditions, their standard deviation falls
from 0.23 with ZCPs disabled to 0.14 with ZCPs enabled, and
ZCP-enabled RMSE does not track ZCP-disabled RMSE
(Pearson $r=-0.21$, slope $-0.13$): adding the ZCP block
removes most of the differences between layer inputs,
including Taylor's advantage.
Across the broader 18-condition comparison,
ZCP-disabled inputs have lower mean RMSE in 15 conditions
and better means in 76 of 90 condition--metric comparisons.

For Taylor, disabling ZCPs lowers observed mean RMSE
from 8.96 to 8.47 and removes the proxy block.
The paired intervals include zero.
We therefore use the smaller input without ZCPs, since adding them
showed no benefit.
The complete per-condition comparison is in \smstat{}.

\subsection{P2: Gains from Seed Averaging}
\label{sec:p2}

Averaging the six fitted predictors improves every
evaluated configuration, with paired-bootstrap
$p\leq0.0001$.
Selected Taylor RMSE decreases from 8.4749 to 8.0498;
Taylor with ZCPs from 8.9553 to 8.3250;
no layer from 9.0906 to 8.8992; and
two-observation Taylor from 11.7173 to 9.8972.
Full results are in \smstat{}.

Larger averaging gains occur for two observations
than three, and for ZCP-enabled Taylor than the
selected ZCP-disabled configuration.
Seed averaging therefore complements input selection:
the selected ensemble reaches RMSE 8.0498 without
additional candidate training; the fitted
ensemble-size curve is in \smstat{}.

\subsection{P3: Stratification and Collapse Detection}
\label{sec:p3}

\begin{figure}[t]
\centering
\includegraphics[width=\columnwidth]{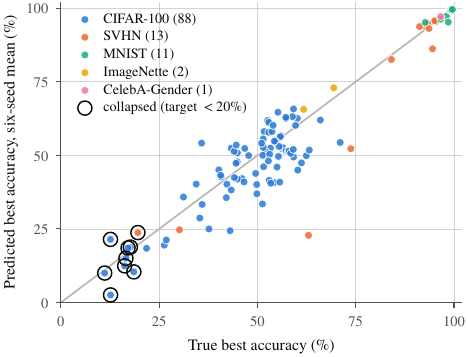}
\caption{Predicted versus true best accuracy for selected
Taylor, six-seed mean predictions, on 115 test records.
Colors indicate datasets; records below 20\% target
accuracy are ringed.}
\label{fig:strata}
\end{figure}

Taylor's numerical-error advantage persists after
stratifying the 115-record test population.
Table~\ref{tab:strata} and Fig.~\ref{fig:strata}
also show why pooled and within-task metrics should
be reported separately.

\begin{table}[t]
\centering
\caption{Selected Taylor configuration using six-seed
mean predictions, evaluated on pooled and stratified
records. Group-mean references describe dataset and
target-derived collapse structure.}
\label{tab:strata}
\small
\setlength{\tabcolsep}{3pt}
\adjustbox{max width=\columnwidth}{%
\rowcolors{2}{}{rowtint}
\begin{tabular}{@{}l?r?r?r?r?r@{}}
\toprule
Population & $n$ & RMSE & $r$ & $\rho$ & $R^2$ \\
\midrule
All records & 115 & 8.05 & 0.9456 & 0.8297 & 0.8735 \\
Targets $\geq20\%$ & 106 & 8.22 & 0.9311 & 0.7841 & 0.8325 \\
CIFAR-100 & 88 & 7.69 & 0.8582 & 0.6951 & 0.6676 \\
CIFAR-100, targets $\geq20\%$
 & 80 & 7.85 & 0.7146 & 0.5956 & 0.2641 \\
\midrule
Dataset-mean reference
 & 115 & 14.37 & 0.7725 & --- & 0.5968 \\
Dataset $\times$ collapse reference
 & 115 & 9.82 & 0.9010 & --- & 0.8118 \\
\bottomrule
\end{tabular}}
\end{table}

Knowing only which dataset a record belongs to already explains
59.7\% of the variation in final accuracy, and knowing the dataset
and whether the run collapsed explains 81.2\%. A large part of the
pooled correlation and $R^2$ therefore comes from differences between
datasets, not from ranking architectures within one.
With the six seeds averaged, Taylor's RMSE advantage over no layer is
0.849 points pooled, 0.949 on targets at least 20\%,
0.508 on CIFAR-100, and 0.633 on its non-collapsed subset.

Collapse-risk AUROC, the probability that a randomly chosen
collapsed record is ranked as riskier than a randomly chosen
normal one (1 is perfect, 0.5 is chance), is 0.991 at the 20\%
threshold
(CI $[0.973,1.000]$) and 0.999 at 30\%
($[0.995,1.000]$).
Epoch-3 accuracy alone reaches 0.974 at 20\%.
Regret@1 is how many accuracy points the architecture predicted to
be best falls short of the truly best one, and Precision@10 is the
share of the true top 10 among the predicted top 10. Across the
complete selection table, mean Regret@1 ranges from 11.21 to 15.49
points, against about 23.97 for picking at random.
Within CIFAR-100, Taylor lowers RMSE from 8.45 to 7.94 and
Regret@1 from 13.16 to 12.37 points, but has lower Precision@10
than the no-layer predictor (0.317 versus 0.383); selection
metrics are in \smstat{}.

\subsection{Classical Predictor Comparisons}
\label{sec:classical}

Ridge, random forest, and HistGB
\cite{Pedregosa2011sklearn} receive three early accuracies,
three Taylor values, log parameter count, and depth.
Hyperparameters are selected on validation data,
followed by refitting on 1\,036 training-plus-validation
records and evaluation on the same 115 test records.
Qwen receives task, dataset, metric, and budget metadata
alongside the shared accuracy and Taylor observations.

\begin{table}[t]
\centering
\caption{Classical predictors and selected Qwen on
115 test records. Entries are mean metrics over six fits labelled with seeds 42--47;
ridge and HistGB give identical fits.
Bold marks the best observed mean.}
\label{tab:classical}
\footnotesize
\setlength{\tabcolsep}{3pt}
\adjustbox{max width=\columnwidth}{%
\rowcolors{2}{}{rowtint}
\begin{tabular}{@{}l?r?r?r?r?r@{}}
\toprule
Predictor & RMSE & MAE & $r$ & $\rho$ & $R^2$ \\
\midrule
Ridge & 9.58 & 7.12 & 0.9167 & 0.8260 & 0.8207 \\
Random forest & 10.01 & 7.39 & 0.9085 & 0.8191 & 0.8042 \\
HistGB & 10.00 & 7.55 & 0.9046 & \textbf{0.8327} & 0.8046 \\
Qwen Taylor/OFF & \textbf{8.47} & \textbf{5.90}
 & \textbf{0.9401} & 0.8218 & \textbf{0.8595} \\
\bottomrule
\end{tabular}}
\end{table}

Qwen has the lowest mean prediction errors, while
HistGB has the highest mean Spearman correlation
(Table~\ref{tab:classical}).
All paired RMSE intervals include zero, and no
contrast survives Bonferroni adjustment across
15 model--metric comparisons.
Ridge and HistGB produce identical predictions
across the six seed-labeled fits.
Against ridge, random forest, and HistGB fitted without
Taylor, Qwen with Taylor has better observed RMSE, MAE,
Pearson correlation, and $R^2$, with MAE lower by
1.31--1.69 points; its Spearman correlation is higher than
that of random forest and lower than those of ridge and
HistGB. The MAE intervals exclude zero before adjustment,
and none of the 15 intervals survives Bonferroni adjustment
(\sminitial{}). This compares complete predictor and input
combinations and does not isolate Taylor, and Qwen with Taylor has
no demonstrated ranking advantage.
Within each classical predictor, adding Taylor gives modest
observed improvements for ridge (MAE 7.21 to 7.12) and random
forest (7.59 to 7.39) but worsens HistGB (7.26 to 7.55; RMSE 9.65
to 10.00), without within-model intervals. The NAS-Bench-201
comparisons, in contrast, support a Taylor benefit for HistGB on
both CIFAR datasets, so the usefulness of Taylor inputs depends on
the predictor and the evaluation setting.
Matched classical Taylor/no-Taylor comparisons
are reported in Section~\ref{sec:notqwen}.

\section{Discussion and Limitations}
\label{sec:discussion}

\textbf{What Taylor adds.}
Taylor measures how strongly the loss reacts when a layer's outputs
change (Section~\ref{sec:taylor-theory}). In a simple theoretical
model, two networks with the same early accuracy can have different
Taylor values, and adding Taylor then strictly lowers the prediction
error; the loss can tell the two networks apart as well.

\textbf{Dependence is not usefulness.}
On its own, Taylor is not the statistic most strongly related to
final accuracy. Its MIC, a measure of any kind of relationship between
two quantities (0 for none, 1 for perfect), is 0.138, tied third of
seven, and the relationship is significant in only 7 of 21
dataset--checkpoint combinations, against 18 of 21 for sensitivity
(\smdep{}). By distance correlation it ranks only fifth of seven
(0.299), yet it gives the lowest prediction error. Its value appears
only when it is added to early accuracy. This is expected: an extra
input lowers the best possible error only when it changes the
prediction given the inputs already available, and how strongly it
is related to the target on its own does not decide this
(Proposition~S5, \sminterp{}).

\textbf{The baseline to beat.}
Adding all seven statistics at once worsens the three-accuracy
predictor (RMSE 10.16 versus 9.09 without layer inputs, ZCPs
disabled), which is
why the statistics are evaluated individually.
XGBoost with three accuracies reaches RMSE 8.76, whereas SynFlow and
NASWOT, measured before training and turned into accuracy predictions
by a fitted straight line, reach 27.80 and 24.45. Qwen with Taylor
beats both proxies on all five metrics even after Bonferroni
correction, but it also sees the early accuracies, so this comparison
is not about Taylor alone (\sminitial{}).
XGBoost is therefore the reference that a layer input must beat.
Qwen with Taylor has lower observed RMSE and MAE than XGBoost,
but the BCa intervals added after the planned analysis include zero
for all five metrics (Section~\ref{sec:features}, \sminitial{}), so it does not establish
superiority over XGBoost.

\textbf{Taylor is the strongest observed single-statistic configuration.}
With three accuracies and ZCPs disabled, Taylor gives the lowest
RMSE (8.47) and MAE (5.90) and the highest Pearson correlation
(0.940) and $R^2$ (0.860) of all seven statistics.
The gap is more than coming first in a ranking: the 95\% interval of
its RMSE across the six seeds, $[8.07, 8.88]$, lies entirely below
that of no layer, $[9.02, 9.17]$, and its Pearson advantage over all
seven statistics together remains after Bonferroni correction
(\sminitial{}). No statistic wins every setting, and adding the
dead-activation fraction or CKA to Taylor worsens all five metrics,
with intervals excluding zero before correction for multiple tests
(\smcomb{}).

\textbf{Checkpoints and representation.}
Taylor from epoch~1 alone matches the no-layer predictor (RMSE
9.09), whereas epochs~1--3 give 8.47; after Bonferroni adjustment
across ten contrasts, every interval includes zero (\smfeat{}).
This is consistent with two Taylor measurements revealing training
dynamics that one cannot (Section~\ref{sec:taylor-theory}), but
does not establish that mechanism. We use the layer average
because it is compact and performs well; it is not shown to be
superior to individual-layer inputs (\smgran{}).

\textbf{Held-out datasets and families.}
When the predictor is trained without one dataset and tested on it
(leave-one-dataset-out), Taylor improves all five
metrics on ImageNette (MAE $-1.78$), four on SVHN, and RMSE, MAE,
and $R^2$ on CIFAR-10. It worsens all five on MNIST (RMSE $+3.31$).
CIFAR-100 and Places365 (five records) are inconclusive, and
CelebA-Gender worsens Spearman correlation with the other metrics
inconclusive.
When a whole architecture family is held out instead
(leave-one-family-out), CNNs gain 0.24 MAE with an interval excluding
zero; for the other families the baseline has the better mean, with
intervals including zero. In this comparison the baseline uses ZCPs
and Taylor does not (\smgen{}).

\textbf{Cost.}
Taylor costs 0.49\,s per checkpoint, 0.35\% of a training epoch,
and gives the lowest RMSE of any statistic (Fig.~\ref{fig:cost}).

\textbf{Taylor needs training.}
Used alone at initialization, Taylor predicts poorly,
although its Pearson correlation with final accuracy exceeds that
of SynFlow and NASWOT (0.47 versus 0.19), and adding it to either
proxy improves RMSE, MAE, Pearson correlation, and $R^2$, with
intervals excluding zero before correction for multiple tests
(\smgran{}).

\textbf{Strength of the evidence.}
The NAS-Bench-201 replication is the strongest evidence, because
that corpus played no part in selecting Taylor. The LEMUR
comparisons use the data on which Taylor was chosen. The nested
evaluation keeps the tuning of the Taylor and no-layer predictors
inside the training folds, but its records include those on which
Taylor was chosen.

\textbf{Taylor and loss/confidence.}
Taylor and output-level signals are complementary: combining them
gives the lowest errors on both complete CIFAR cohorts. Adding Taylor
to accuracy and loss/confidence improves 14 of 15 metric--dataset
pairs, a consistent directional improvement, and the CIFAR-100 rank
correlation gain remains significant after Bonferroni correction in
the BCa check added after the planned analysis
(Section~\ref{sec:lc-results}).

\textbf{How Taylor is measured.}
Taylor rankings are nearly unchanged by augmentation and batch size
($\rho \ge 0.99$) but drop to 0.83 in training mode; single readings
vary by about 10\%, and rescaling by batch size reduces the
cross-batch $\log_2$ discrepancy from about 2 to 0.02--0.07
(\smacq{}). Network mode affected Taylor rankings more than
augmentation or batch size in the controlled study, making it an
important acquisition setting to fix and report.

\subsection{Limitations}
\label{sec:limitations}

On the LEMUR selection split, Taylor and the primary endpoint were both
chosen after seeing the results, and multiplicity correction does not
remove that selection. The ImageNet16-120 cohort is partial and
nonrandom. Taylor's gain beyond loss/confidence excludes zero only in
the post-hoc BCa analysis; under the planned intervals it includes
zero. Stored Taylor values were measured in training mode and, on
LEMUR, at each candidate's own batch size without rescaling, so the
results are conditional on that protocol. Timing depends on hardware,
and LODO and LOFO outcomes vary by dataset and family. Full
limitations are in \smlimits{}.

\section{Conclusion}
\label{sec:conclusion}

Early-training Taylor importance is a compact, inexpensive
input for neural-network accuracy prediction.
It gives the lowest observed RMSE among seven individual
statistics in the selected LEMUR setting, and its benefit
beyond early accuracy replicates on all three NAS-Bench-201
datasets with newly trained Qwen predictors.
Added on top of loss and confidence, Taylor improves 14 of 15
metric--dataset pairs, and BCa intervals support nine of the ten
pairs on the complete CIFAR datasets.
Three epochs of training already make the predictor far more
accurate than training-free proxies: early accuracy with Taylor
reaches RMSE 8.47, against 27.80 for SynFlow and 24.45 for
NASWOT. Most of this gap comes from the early accuracies; Taylor
lowers RMSE further from 9.09 to 8.47 at 0.49\,s per checkpoint.

Future work should evaluate matched loss/confidence inputs
with language-model predictors, and measure architecture
selection per unit of total computation.

\section*{Data and Code Availability}
Code and supporting data are available at
\url{https://github.com/trisrota-commits/LAYER-ANALYSIS}. In the NN Dataset
project, the layer statistics are implemented in
\url{https://github.com/ABrain-One/nn-dataset/blob/main/ab/nn/util/LayerAnalysis.py}
and recorded per epoch during candidate training by
\url{https://github.com/ABrain-One/nn-dataset/blob/main/ab/nn/util/Train.py}.
The accuracy predictor is part of the NN GPT project
\url{https://github.com/ABrain-One/nn-gpt/blob/main/ab/gpt/act/AccPredictor.py};
the layer-statistic prompt features used here are in
\url{https://github.com/ABrain-One/nn-gpt/tree/main/ab/gpt/act/acc_predictor}.

\section*{Acknowledgment}
In line with IEEE policy, the authors disclose the use of AI tools in
preparing this manuscript: drafting and language editing, LaTeX and table
formatting, code and analysis assistance, and figure preparation from
recorded experimental output. All reported measurements and numerical
results come from the experimental runs described in the manuscript.

\bibliographystyle{IEEEtran}
\bibliography{bibmain}

\end{document}


\title{Supplementary Material for\\
``Predicting Neural Network Accuracy from Early Training:
Activation-Based Taylor Importance and Input Redundancy''}
\author{}%
\maketitle

\listoftables
\clearpage

\input{_sm_body_arxiv}

\bibliographystyle{IEEEtran}
\bibliography{bibmain}

%% file: _sm_body_arxiv.tex
\section*{How to Read This Document}

This supplement gives the full protocols, result tables, and
derivations behind the main article. Its core finding is the same:
a single layer-averaged statistic, activation-based Taylor
importance, measured during the first three training epochs, makes
early-training accuracy prediction more accurate at a cost of about
half a second per checkpoint.

The evidence for this is spread over several sections.
On the LEMUR selection split, Taylor gives the lowest RMSE of the
seven layer statistics and lowers MAE on the primary endpoint with
Holm-corrected support (Sections~\ref{sm:sec5}
and~\ref{smsec:primary}). On NAS-Bench-201, freshly fitted
predictors reduce primary MAE by 23.7--26.6\% on all three
datasets,
and gradient-boosted trees benefit as well
(Section~\ref{sm:nb201-results}). Taylor improves held-out
ImageNette, SVHN, and CIFAR-10 (Section~\ref{sm:sec8}), adds
information to SynFlow and NASWOT already at initialization
(Section~\ref{sm:sec9}), and lowers RMSE and raises rank
correlation when added to loss and confidence signals
(Section~\ref{sm:matched-lc}). Its measurement is stable under
augmentation and batch-size changes (Section~\ref{sm:acq}), and a
nested grouped evaluation that selects the prompt and learning rate
on training folds only lowers MAE in all six predictor seeds
(Section~\ref{sm:nested-taylor}).

Sections~\ref{sm:sec1} and~\ref{sm:sec2} describe the corpus and
the protocols, and Sections~\ref{sm:sec3} to~\ref{sm:sec9} report
the selection-split experiments and the replication.
All mathematics is collected in two sections:
Section~\ref{sm:sec10} explains why Taylor works, and
Section~\ref{sm:sec-math} defines the other layer statistics, the
dependence measures, the error metrics, and the statistical methods.
Sections~\ref{sm:matched-lc} to~\ref{sm:nested-taylor} cover the
loss/confidence comparison, the controlled acquisition study, and
the nested evaluation, and Section~\ref{sm:limitations} collects the
limitations.
Each experiment keeps its own population, target definition,
fitting protocol, and uncertainty calculation.

In a paired comparison, both methods are compared on the same
architectures, one architecture at a time.
We report each difference as a 95\% interval rather than a single
number, because the measured difference would change if other
architectures had been tested; the interval gives the range of
differences consistent with the data. If the interval excludes
zero, zero is not among the values the interval procedure finds
consistent with the data, under its assumptions, so the direction of
the effect is supported; if it includes zero, the data cannot rule
out that the two methods perform the same.
A $p$-value is the probability, assuming the two methods perform the
same and the test's assumptions hold, of a test statistic at least
as extreme as the observed one; values below 0.05 are conventionally
called significant. A paired $t$ test
reports $t(\mathrm{df})$, the mean difference divided by its standard
error, with df degrees of freedom; the record-paired test compares
methods architecture by architecture, and the seed-paired test
compares them predictor seed by predictor seed. When several tests
are run together, Holm or Bonferroni correction raises the $p$-values
or widens the intervals so that the chance of any false positive
within that group of tests is at most 5\%, provided the underlying
tests are valid; for bootstrap-based tests this guarantee is
approximate.

\emph{Why each procedure is used.}
\begin{itemize}
\item \emph{Paired comparisons and paired intervals.} Both methods
predict the same records, so each record gives one difference. Taking
differences controls variation that both methods share on each record, so a smaller real effect
can be detected than by comparing two separate averages. Every
interval for a difference is therefore paired: the $t$ intervals are
computed on the per-record (or per-seed) differences, and in each
bootstrap draw both methods are scored on the same redrawn records.
\item \emph{Paired $t$ tests} (record-paired and seed-paired) for the
two primary LEMUR tests and the six primary NAS-Bench-201 tests.
These are planned tests of a mean difference in absolute error, which
averages over records or seeds, so a $t$ test is the standard and
simplest choice.
\item \emph{Paired bootstrap intervals} for RMSE, Pearson and Spearman
correlation, and $R^2$. These metrics do not split into one value per
record; the bootstrap handles their paired differences under one
consistent protocol, redrawing the test records and recomputing each
metric without assuming a normal distribution (analytical
approximations, such as Fisher's $z$ for correlations, also exist).
\item \emph{Grouped bootstrap} (architecture, operation-family, or
operation-multiset groups). Closely related architectures are not
independent; redrawing whole groups stops near-duplicates from
narrowing the intervals.
\item \emph{Sign-flip and Wilcoxon tests} as checks of the primary
LEMUR result. They rest on different assumptions from the $t$ test:
with no real difference, the differences are assumed symmetric about
zero, so that each is equally likely to be positive or negative.
\item \emph{Holm correction} for families of $p$-values: the two
primary LEMUR tests, the six primary NAS-Bench-201 tests, and the
tests within each of the four exploratory groups. Holm gives the same
guarantee as Bonferroni (at most 5\% chance of any false positive in
the family) but rejects at least as often, so it misses fewer real
effects.
\item \emph{Bonferroni correction} for families of intervals, for
example the 12 NAS-Bench-201 supporting intervals or the 40 intervals
per dataset in Section~\ref{sm:matched-lc}. Holm works step by step on sorted
$p$-values and gives no simple adjusted interval, whereas Bonferroni
computes each of $k$ intervals at level $1-0.05/k$.
\item \emph{Benjamini--Hochberg correction} across the 90 exploratory
LEMUR tests. These tests look for patterns rather than confirm a
claim, so they control the expected share of false positives among
the significant results instead of the chance of any false positive,
which across 90 tests would leave almost nothing significant.
\item \emph{BCa intervals}, added after the planned analysis. Plain
percentile intervals can be off when the bootstrap distribution is
biased or skewed, which happens for small effects and correlation
differences; BCa intervals adjust for both and can improve coverage
under suitable conditions. They are labelled
post-hoc and are unadjusted unless a Bonferroni family is stated.
\item \emph{Zou's interval} for differences between two correlations
measured on the same architectures. The two correlations share data,
so a test for independent correlations does not apply.
\item \emph{Permutation test} for MIC, which has no simple null
distribution: shuffling the targets 200 times breaks any real relation
and shows how large a score appears by chance. Distance correlation
has an analytical independence test, which is used instead.
\end{itemize}

\emph{Terms used in the table captions.} The same phrases recur in
many captions and mean the following.
\begin{itemize}
\item \emph{95\% seed-level Student's $t$ interval ($df=5$)}: an
interval for the mean over the six predictor seeds; it reflects how
much results vary between seeds, not the range expected for a single
new fit.
\item \emph{Percentile interval from 10\,000 paired resamples}: the
bootstrap interval described above, with both methods scored on the
same redrawn test records.
\item \emph{Fitted models held fixed} or \emph{seeds not resampled}:
the bootstrap redraws only test records; the predictors are not
retrained, so fitting variability is not included.
\item \emph{Architecture-grouped}, \emph{operation-family}, or
\emph{operation-multiset group} bootstrap: whole groups of closely
related architectures are redrawn together, so that similar
architectures do not count as independent evidence.
\item \emph{Record-weighted}: every sampled record counts equally in
a metric (a record drawn twice counts twice), rather than every group
counting equally.
\item \emph{Metrics computed per fitted predictor and then averaged;
predictions not ensembled}: each of the six predictors is scored
separately and the six scores are averaged, instead of averaging the
six predictions first.
\item \emph{Unadjusted}: not corrected for multiple tests.
\emph{Bonferroni-$k$}: Bonferroni correction over $k$ intervals.
\emph{BH} or $q$: Benjamini--Hochberg correction, which limits the
expected share of false positives among the results declared
significant, under its dependence assumptions.
\emph{Prior feature selection}: Taylor was chosen on the same records,
which the interval does not take into account.
\item \emph{An interval containing zero does not establish
equivalence}: the data cannot tell the two methods apart, which is not
the same as showing that they are equal.
\item \emph{Valid resamples} or \emph{finite differences}: draws in
which a metric can be computed; for example, a correlation is
undefined when all predictions are equal.
\item \emph{Resolution floor} ($p=0.0001$): with 10\,000 draws, the
smallest $p$-value the test can report.
\item \emph{Without clipping to metric bounds}: interval ends are shown
as computed, even where they pass a metric's possible range (for
example, a correlation above 1).
\item \emph{Calibration} (for zero-cost proxies): a straight line,
fitted on training records, that turns a proxy score into a predicted
accuracy.
\item \emph{Cohort}: the set of records used in one analysis.
\emph{Bold} always marks the best observed value, not statistical
significance.
\end{itemize}

\emph{Released artifacts.} Two scripts in the public repository
reproduce the confirmatory analysis end to end.
\path{paper_runners/article_analysis/original/build_panel.py}
rebuilds the record-level panel of 1\,380 predictions (115 held-out
records $\times$ 6 predictor seeds $\times$ 2 input conditions) with
the matched ground-truth targets from the archived per-run prediction
files in
\path{evidence/overleaf-table-evidence-reproducible-20261019-v2.zip}.
\path{paper_runners/article_analysis/original/primary_endpoint.py}
recomputes every number in Section~\ref{smsec:primary} and in the
primary endpoint of the main article from that panel under a fixed
random seed. Running \path{run_tables.py} performs both steps and
writes the panel and results to
\path{workflows/base/workflows/article/}.

\subsection*{Where Taylor Improves Prediction}

Taylor's clearest advantages appear in three places.
On NAS-Bench-201, freshly fitted Qwen predictors improve primary MAE by
23.7--26.6\% on all three datasets, all five metrics improve on every
dataset, every predictor seed improves, and all six primary tests
remain significant after joint Holm correction; gradient-boosted trees
improve as well.
On the LEMUR selection split, Taylor is the best of the seven layer
statistics and has lower observed error than the full statistic block,
Taylor with ZCPs, individual-layer Taylor inputs, and three-observation
XGBoost. A predictor using Taylor and the early accuracies also has far
lower error than zero-cost proxies measured before training, mostly
because of the early accuracies. Taylor improves the main test (primary
endpoint) with Holm-corrected support.
Its extraction cost is about 0.35\% of a training epoch, about the same
as the cheapest of the seven statistics.
The benefit is limited in four respects.
Accuracy plus loss/confidence beats accuracy plus Taylor on 11 of 15
metric--dataset pairs; Taylor is better only on CIFAR-100, for RMSE,
Pearson, Spearman, and $R^2$. Adding Taylor to loss and confidence
improves 14 of 15 pairs, and post-hoc BCa intervals exclude zero for
nine of the ten pairs on the complete CIFAR cohorts.
Within the classical predictors on LEMUR, adding Taylor improves ridge
and random forest slightly but worsens HistGB.
Transfer to held-out datasets and families depends on the setting.
Measured on its own, by distance correlation with final accuracy,
Taylor ranks only fifth of seven: how strongly a statistic is related to
the target by itself does not show how much it helps once the early
accuracies are already known (Section~\ref{sm:sec10}).

\section{Corpus, Checkpoints, and Targets}
\label{sm:sec1}

\subsection{Corpus and Datasets}
\label{sec:corpus-datasets}

All experiments use records from LEMUR and LEMUR~2
\cite{ABrain.NN-Dataset,ABrain.LEMUR2}.
The frozen predictor snapshot contains 1\,151 run records:
1\,139 image-classification records and 12 detection or
segmentation records.
It is built on nn-Dataset release 2.2.13, extended with
storage and preprocessing for layer statistics.

Each record identifies the architecture, task, dataset, metric,
transformation, and supported hyperparameter configuration.
Layer measurements, where available, are stored as per-epoch
\texttt{layer\_stat} payloads.

The seven classification datasets are CelebA-Gender
\cite{Liu2015CelebA}, CIFAR-10 and CIFAR-100
\cite{Krizhevsky2009CIFAR}, ImageNette
\cite{Howard2019Imagenette}, MNIST
\cite{LeCun1998MNIST}, Places365
\cite{Zhou2018Places365}, and SVHN
\cite{Netzer2011SVHN}.
Per-dataset record counts are given in Table~I of the main
article and are not repeated here.

\subsection{Checkpoints and Targets}
\label{sec:checkpoints-targets}

Layer payloads are stored at epochs
$1,2,3,4,5,10,15,20,25,30,35,40,45,50$.
The dependence analysis uses epochs 1, 2, 3, and 50.
The early-to-final analysis pairs $\overline z_{r,e}$,
$e\in\{1,2,3\}$, with epoch-50 accuracy, and the same-epoch
analysis pairs the statistic and accuracy at the same
checkpoint.

Records are matched on their complete configuration: task,
dataset, metric, model, batch, transform, and hyperparameters.
The LEMUR predictor itself targets the full-run
\texttt{best\_accuracy} and its epoch.

\subsection{Per-Dataset Analysis}
\label{sec:per-dataset-design}

Each eligible run contributes one observation per dataset and
checkpoint, and the early-to-final analysis requires the same
run at both epochs.
We report results per dataset; means across dataset--checkpoint
cells are secondary summaries.

\section{Predictor Configuration and Experimental Protocol}
\label{sm:sec2}

\subsection{Language-Model Predictor}
\label{sec:llm-predictor}

The predictor is
\texttt{unsloth/\allowbreak Qwen3-8B-\allowbreak unsloth-bnb-4bit},
fine-tuned with Unsloth QLoRA (LoRA rank 32, scaling 64,
dropout 0.05).
Each prompt contains the task, dataset, metric, training budget,
early accuracies, and the measurement blocks of its condition.
Generation is greedy with at most 64 new tokens.

Prompts with layer statistics contain one table row per
checkpoint. A single-feature condition includes exactly one of
\texttt{ww\_alpha}, \texttt{cka\_redund},
\texttt{rank\_ratio}, \texttt{taylor\_imp},
\texttt{grad\_norm}, \texttt{dead\_frac}, or
\texttt{sensitivity}.
Conditions with ZCPs also contain SynFlow, NASWOT,
initialization gradient norm, log parameter count, and depth.

\subsection{Pilot and Selection Splits}
\label{sec:experimental-protocol}

A pilot split of 1\,082 training, 47 validation, and 22 test
records (four test architectures) compared two or three
accuracy observations with and without all seven layer
statistics, with ZCPs enabled, over three repetitions at
nominal seed 42.

Pilot fitting used batch 4, accumulation 8, learning rate
$10^{-4}$, weight decay 0.013, 8-bit AdamW, a linear schedule
with 13 warm-up steps, gradient clipping 0.5, and BF16.
Training ran for at most 20 epochs with validation-loss early
stopping (patience 3) and best-checkpoint loading.
The training sequence limit is 1\,024 tokens and the
evaluation context 6\,144 tokens.

The selection split contains 978 training, 58 validation, and
115 test records.
Final predictors are refitted on the 1\,036 non-test records for
seven epochs with seeds 42--47.
Matched conditions share record identities, targets, order,
split membership, and all common inputs.

LODO and LOFO use their own fold-specific partitions.
The Taylor LODO comparison excludes ZCPs in both arms, and the
Taylor LOFO comparison sets Taylor/ZCP-OFF against
no-layer/ZCP-ON.
The individual-layer condition needs a 16\,384-token context,
batch 1, and accumulation 32, and refits on 1\,035 records after
excluding one MaxVit training record.

\subsection{Classical and Initialization Baselines}

XGBoost receives metadata, training budget, and two or three
early accuracies, with 400 trees chosen on validation data.
Its final fits use the same 1\,036 non-test records and seeds
42--47.

SynFlow and NASWOT are calibrated with affine maps fitted on
953 and 948 valid training records. SynFlow enters through a
signed-log transform and NASWOT through its raw score.

Initialization-time Taylor builds a fresh network with seed 0,
feeds eight synthetic Gaussian inputs with random labels, and
extracts mean absolute activation--gradient products without
an optimizer step. Layer scores are averaged without weighting.
An affine least-squares map is fitted on 858 training records
and evaluated on the 86 test records that pass extraction and
repeat checks; predictions are not clipped.
The combination experiment refits all proxy calibrators on 852
common training records.

\subsection{Cost Measurement}

We time candidate training, accuracy evaluation, feature
extraction, and predictor fitting and inference separately.
Layer-extraction timing uses 96 complete candidates; ZCP timing
uses 96, of which 93 are common to both cohorts.
ZCP preprocessing runs once per candidate.
Per-checkpoint costs are measured per call, not as end-to-end
totals over several checkpoints.

\subsection{NAS-Bench-201 Replication Protocol}
\label{sm:nb201-protocol}

We sample 1\,100 NAS-Bench-201 architectures with seed 2026 and
assign operation-multiset groups, again with seed 2026, to 772
training, 53 validation, and 275 test architectures.
Predictors are fitted from scratch for each dataset.

Candidates are trained locally with seed 777, $C=16$, $N=5$,
batch 256, and SGD (learning rate 0.1, momentum 0.9,
weight decay $5\times10^{-4}$) for the first three epochs of the
200-epoch schedule.
Taylor is measured on a copy of the network with one fixed
augmented minibatch of 256 training images, reused across
checkpoints, and mean-reduced cross-entropy, leaving the original network and random
states untouched.

For CIFAR-10-valid, the Qwen inputs use the benchmark's
seed-mean early accuracies and the target is the maximum of the
seed-mean validation curve.
For CIFAR-100 and ImageNet16-120, the inputs use local early
accuracies and the target is the mean epoch-200 benchmark
validation accuracy over seeds 777 and 888.
Qwen targets are written with two decimal places.

Qwen refits use seven epochs, batch 4, accumulation 8, learning
rate $10^{-4}$, weight decay 0.013, gradient clipping 0.5, three
warm-up steps, a 1\,024-token training limit, and a 6\,144-token
inference context, with seeds 42--47 and greedy generation of up
to 64 tokens. Neither ZCPs nor model source are supplied.

The primary MAE comparison keeps targets of at least 20\%.
The record-paired test averages absolute-error differences over
seeds, and the seed-paired test averages over records.
Holm correction is applied within each dataset's two tests and
jointly across all six.
Supporting bootstraps (10\,000 draws) resample records, records
and seeds, or operation-multiset groups.

The classical replication uses the three accuracies and their
two differences, and its Taylor arm adds the three Taylor values.
RidgeCV searches 13 penalties from $10^{-3}$ to $10^3$, and
HistGB uses scikit-learn defaults. Targets are not rounded.
Bonferroni adjustment covers two datasets, two models, and two
target populations.

\section{Pilot Comparison and the Selection Split}
\label{sm:sec3}

The pilot compared two or three accuracy observations with and
without the full block of layer statistics.
A third accuracy observation improved the means in both layer
settings.
With three observations, adding all seven statistics lowered
RMSE from 8.2712 to 6.7903; with two, it raised RMSE from
11.4715 to 13.9244.

\SMInitialMetricsTable

\subsection{Selection Split}

The selection split has 978 training, 58 validation, and 115
test records, which come from 478, 58, and 115 architecture
groups. All conditions and seeds use the same split.

A third accuracy observation again helps in both layer settings.
With two observations, the full block improves every mean
metric over no layer. With three, however, the no-layer
condition has the best means of the four conditions, which
suggests that seven statistics at once are more than this
predictor can use.
This is what led us to test the statistics one at a time
(Section~\ref{sm:sec5}).

\SMGroupedMetricsTable

\subsection{Numerical and Proxy Baselines}

XGBoost with three observations reaches RMSE 8.7590 and MAE
6.1370, whereas the calibrated SynFlow and NASWOT baselines have
much larger errors in this heterogeneous population.

\SMBaselineTable

Paired test-record bootstrap intervals (10\,000 draws, seed 0) with
Bonferroni correction across the 20 intervals of four contrasts
compare Qwen with Taylor against the full block of seven statistics,
XGBoost, and the calibrated proxies on the same 115 test records
(Table~\ref{tab:sm-lemur-extra}). All five metrics favour Qwen with
Taylor against SynFlow and NASWOT after correction; these contrasts
compare complete approaches with unequal information, since the
proxies receive no training information. Against the full block, all
five unadjusted intervals exclude zero and the Pearson interval
survives correction. Against XGBoost, every interval includes zero.
XGBoost and proxy predictions are rescored against the same
two-decimal targets as Qwen, so last digits can differ from the
descriptive tables.

\begin{table}[H]
\centering
\caption[Qwen with Taylor against reference predictors, LEMUR]{Paired comparisons of Qwen with Taylor (candidate) against
reference predictors on the 115 LEMUR test records. Positive gains
favour Qwen with Taylor. Paired test-record bootstrap, 10\,000 draws;
Bonferroni correction across 20 intervals.}
\label{tab:sm-lemur-extra}
\footnotesize
\setlength{\tabcolsep}{5pt}
\renewcommand{\arraystretch}{1.18}
\begin{tabular}{@{}l?r?r?r?c@{}}
\toprule
Metric & Reference & Candidate & Gain & Adjusted interval \\
\midrule
\rowcolor{grouptint}\multicolumn{5}{@{}l}{\emph{All seven statistics $\rightarrow$ Qwen with Taylor}}\\
RMSE & 10.1603 & 8.4749 & $+1.6854$ & $[-0.1829,\ 4.5972]$ \\
\rowcolor{rowtint}MAE & 6.6267 & 5.8987 & $+0.7280$ & $[-0.1116,\ 2.0094]$ \\
Pearson & 0.9068 & 0.9401 & $+0.0333$ & $[0.0015,\ 0.1052]$ \\
\rowcolor{rowtint}Spearman & 0.7799 & 0.8218 & $+0.0418$ & $[-0.0039,\ 0.1109]$ \\
$R^2$ & 0.7967 & 0.8595 & $+0.0628$ & $[-0.0056,\ 0.2047]$ \\
\midrule
\rowcolor{grouptint}\multicolumn{5}{@{}l}{\emph{XGBoost, three accuracies $\rightarrow$ Qwen with Taylor}}\\
RMSE & 8.7593 & 8.4749 & $+0.2844$ & $[-1.6755,\ 2.9617]$ \\
\rowcolor{rowtint}MAE & 6.1371 & 5.8987 & $+0.2384$ & $[-0.8717,\ 1.5796]$ \\
Pearson & 0.9258 & 0.9401 & $+0.0143$ & $[-0.0179,\ 0.0625]$ \\
\rowcolor{rowtint}Spearman & 0.8089 & 0.8218 & $+0.0129$ & $[-0.0536,\ 0.0747]$ \\
$R^2$ & 0.8502 & 0.8595 & $+0.0093$ & $[-0.0655,\ 0.1012]$ \\
\midrule
\rowcolor{grouptint}\multicolumn{5}{@{}l}{\emph{Calibrated SynFlow $\rightarrow$ Qwen with Taylor}}\\
RMSE & 27.7951 & 8.4749 & $+19.3202$ & $[14.1265,\ 24.5752]$ \\
\rowcolor{rowtint}MAE & 24.3374 & 5.8987 & $+18.4387$ & $[14.1709,\ 22.8399]$ \\
Pearson & 0.0519 & 0.9401 & $+0.8882$ & $[0.6007,\ 1.1766]$ \\
\rowcolor{rowtint}Spearman & 0.0838 & 0.8218 & $+0.7380$ & $[0.4199,\ 1.0700]$ \\
$R^2$ & $-0.5086$ & 0.8595 & $+1.3681$ & $[0.9948,\ 2.0741]$ \\
\midrule
\rowcolor{grouptint}\multicolumn{5}{@{}l}{\emph{Calibrated NASWOT $\rightarrow$ Qwen with Taylor}}\\
RMSE & 24.4536 & 8.4749 & $+15.9787$ & $[10.6117,\ 21.1516]$ \\
\rowcolor{rowtint}MAE & 20.7234 & 5.8987 & $+14.8248$ & $[10.4088,\ 19.3048]$ \\
Pearson & 0.1083 & 0.9401 & $+0.8318$ & $[0.5569,\ 1.1327]$ \\
\rowcolor{rowtint}Spearman & 0.0846 & 0.8218 & $+0.7372$ & $[0.4265,\ 1.0474]$ \\
$R^2$ & $-0.1677$ & 0.8595 & $+1.0272$ & $[0.8208,\ 1.3918]$ \\
\bottomrule
\end{tabular}
\end{table}

\paragraph{Post-hoc BCa comparison with XGBoost}
We additionally compared Qwen with Taylor against the three-accuracy
XGBoost baseline using 100\,000 paired record-bootstrap resamples
(random seed 0) of the 115 test records, each representing a distinct
architecture. Each resample used the same records across both
predictors and all six fixed predictor seeds (42--47); metrics were
computed per seed and then averaged, without ensembling predictions.
The BCa skew correction~\cite{Efron1987BCa} was estimated by leaving
out one record at a time (jackknife).
Table~\ref{tab:xgboost-bca} reports 95\% BCa intervals and, as the
Bonferroni correction over these five metrics, 99\% BCa intervals
($0.05/5=0.01$). This correction covers only these five comparisons;
the percentile analysis in Table~\ref{tab:sm-lemur-extra} uses its own
correction over 20 intervals.
All intervals include zero: the observed advantages establish neither
superiority nor equivalence. Inference conditions on the fitted
predictors and test records and does not correct for prior feature
selection.

\begin{table}[H]
\centering
\caption[Qwen with Taylor against XGBoost, post-hoc BCa]{Post-hoc paired
BCa comparison of Qwen with Taylor against three-accuracy XGBoost on the
115 LEMUR test records. Positive differences favour Qwen with Taylor:
XGBoost minus Qwen for RMSE and MAE, and Qwen minus XGBoost for the
correlations and $R^2$. 100\,000 paired record-bootstrap draws;
Bonferroni correction across five intervals.}
\label{tab:xgboost-bca}
\footnotesize
\setlength{\tabcolsep}{5pt}
\rowcolors{2}{}{rowtint}
\begin{tabular}{@{}l?r?c?c@{}}
\toprule
Metric & Difference & 95\% BCa interval & Bonferroni-5 BCa interval \\
\midrule
RMSE & $+0.2844$ & $[-0.8472,\ 2.2761]$ & $[-1.1415,\ 3.1015]$ \\
MAE & $+0.2384$ & $[-0.4285,\ 1.1273]$ & $[-0.6183,\ 1.4606]$ \\
Pearson & $+0.0143$ & $[-0.0025,\ 0.0532]$ & $[-0.0067,\ 0.0747]$ \\
Spearman & $+0.0129$ & $[-0.0329,\ 0.0458]$ & $[-0.0517,\ 0.0562]$ \\
$R^2$ & $+0.0093$ & $[-0.0301,\ 0.0812]$ & $[-0.0412,\ 0.1131]$ \\
\bottomrule
\end{tabular}
\end{table}

\subsection{Qwen with Taylor Versus Classical Predictors Without Taylor}
\label{sec:sm-classical-notaylor}

This comparison pits the selected Qwen predictor with Taylor against
ridge, random forest, and HistGB fitted without the Taylor inputs,
on the same 115 test records. Improvements are oriented so that
positive values favour Qwen with Taylor: classical minus Qwen error
for RMSE and MAE, and Qwen minus classical score for Pearson
correlation, Spearman correlation, and $R^2$. Metrics are computed
for each seed-labelled fit and then averaged; for Qwen, this is the
mean of the metrics of six separately fitted predictors, not an
ensemble of their predictions. Intervals use
10\,000 paired test-record bootstrap draws; Bonferroni adjustment
covers 15 intervals (three baselines $\times$ five metrics).

Qwen with Taylor has better observed RMSE, MAE, Pearson correlation,
and $R^2$ than all three baselines, with MAE improvements of
1.31--1.69 points (Table~\ref{tab:sm-classical-notaylor}). Its
Spearman correlation is higher than that of random forest and lower
than those of ridge and HistGB, so Qwen with Taylor has no
demonstrated ranking advantage. Before adjustment, the MAE intervals
against all three baselines and the Pearson interval against HistGB
exclude zero; after adjustment, all 15 intervals include zero.
The comparison concerns complete predictor and input combinations
and does not isolate Taylor's contribution.

\paragraph{Adding Taylor within each classical predictor}
The no-Taylor fits use the same training, validation, and test
records, targets, hyperparameter grids, validation-selection rule,
preprocessing, refitting, and seed labels as the with-Taylor fits of
the main article, with the three Taylor columns removed; the
selected hyperparameters can differ because the validation search is
rerun. Both sets of fits use the same NumPy, SciPy, and scikit-learn
versions, in different Python and operating-system environments.
Adding Taylor lowers observed RMSE and MAE for ridge and random
forest and raises both for HistGB
(Table~\ref{tab:sm-classical-within}). Within-model paired intervals
were not computed, so these are observed differences only.
The NAS-Bench-201 classical comparisons, in contrast, support a
Taylor benefit for HistGB on both CIFAR datasets
(Section~\ref{sm:nb201-results}). The usefulness of Taylor inputs
therefore depends on the predictor and the evaluation setting; these
results do not identify the cause.

\begin{table}[H]
\centering
\caption[Classical predictors with and without Taylor, LEMUR]{Classical predictors on the 115 LEMUR test records with and
without Taylor inputs; means over seed labels 42--47. Change is with
minus without Taylor; negative values favour Taylor. No paired
intervals were computed.}
\label{tab:sm-classical-within}
\footnotesize
\setlength{\tabcolsep}{3pt}
\rowcolors{2}{}{rowtint}
\begin{tabular}{@{}l?r?r?r?r?r?r@{}}
\toprule
 & \multicolumn{3}{c}{RMSE} & \multicolumn{3}{c}{MAE} \\
\cmidrule(lr){2-4}\cmidrule(l){5-7}
Predictor & without & with & change & without & with & change \\
\midrule
Ridge & 9.6494 & 9.5816 & $-0.0678$ & 7.2055 & 7.1184 & $-0.0871$ \\
Random forest & 10.0892 & 10.0122 & $-0.0770$ & 7.5879 & 7.3899 & $-0.1980$ \\
HistGB & 9.6536 & 10.0043 & $+0.3506$ & 7.2580 & 7.5542 & $+0.2962$ \\
\bottomrule
\end{tabular}
\end{table}

\begin{table}[H]
\centering
\caption[Qwen with Taylor versus classical predictors without Taylor]{Qwen with Taylor versus classical predictors without Taylor
on 115 test records. Positive improvements favour Qwen with Taylor.
Bold intervals exclude zero before adjustment; all Bonferroni-adjusted
intervals (15 in total) include zero.}
\label{tab:sm-classical-notaylor}
\footnotesize
\setlength{\tabcolsep}{3pt}
\rowcolors{2}{}{rowtint}
\begin{tabular}{@{}l?r?c?c@{}}
\toprule
Metric & Improvement & 95\% interval & Adjusted interval \\
\midrule
\multicolumn{4}{@{}l}{\emph{Versus Ridge without Taylor}}\\
RMSE & $+1.1744$ & $[-1.0236,\ 3.5708]$ & $[-1.9036,\ 4.8416]$ \\
MAE & $+1.3068$ & $\mathbf{[0.0126,\ 2.6412]}$ & $[-0.6133,\ 3.3458]$ \\
Pearson & $+0.0234$ & $[-0.0106,\ 0.0703]$ & $[-0.0232,\ 0.0978]$ \\
Spearman & $-0.0019$ & $[-0.0541,\ 0.0568]$ & $[-0.0856,\ 0.0970]$ \\
$R^2$ & $+0.0413$ & $[-0.0419,\ 0.1243]$ & $[-0.0852,\ 0.1732]$ \\
\midrule
\multicolumn{4}{@{}l}{\emph{Versus random forest without Taylor}}\\
RMSE & $+1.6143$ & $[-0.6444,\ 3.9350]$ & $[-1.7083,\ 5.0294]$ \\
MAE & $+1.6892$ & $\mathbf{[0.3223,\ 3.0551]}$ & $[-0.2591,\ 3.7304]$ \\
Pearson & $+0.0329$ & $[-0.0014,\ 0.0783]$ & $[-0.0159,\ 0.1080]$ \\
Spearman & $+0.0043$ & $[-0.0502,\ 0.0623]$ & $[-0.0794,\ 0.0934]$ \\
$R^2$ & $+0.0584$ & $[-0.0259,\ 0.1492]$ & $[-0.0683,\ 0.2021]$ \\
\midrule
\multicolumn{4}{@{}l}{\emph{Versus HistGB without Taylor}}\\
RMSE & $+1.1787$ & $[-0.5903,\ 3.0951]$ & $[-1.3029,\ 4.0085]$ \\
MAE & $+1.3594$ & $\mathbf{[0.2223,\ 2.5108]}$ & $[-0.2908,\ 3.0441]$ \\
Pearson & $+0.0300$ & $\mathbf{[0.0034,\ 0.0655]}$ & $[-0.0072,\ 0.0866]$ \\
Spearman & $-0.0198$ & $[-0.0719,\ 0.0288]$ & $[-0.1041,\ 0.0512]$ \\
$R^2$ & $+0.0415$ & $[-0.0231,\ 0.1101]$ & $[-0.0571,\ 0.1470]$ \\
\bottomrule
\end{tabular}
\end{table}

\section{Layer-Feature Dependence Analysis}
\label{sm:sec4}

\subsection{Same-Epoch Dependence}

Averaged over seven datasets and epochs 1, 2, 3, and 50,
same-epoch dCor is highest for CKA (0.346), followed by
effective rank (0.338), gradient flow (0.318), WeightWatcher
(0.307), Taylor (0.299), sensitivity (0.287), and
dead-activation fraction (0.188).
A middle rank in this list does not keep Taylor from being the
most useful predictor input (Section~\ref{sm:sec5}): marginal
association and incremental predictive value are different
quantities.

\begin{figure}[H]
\centering
\includegraphics[width=0.56\textwidth]{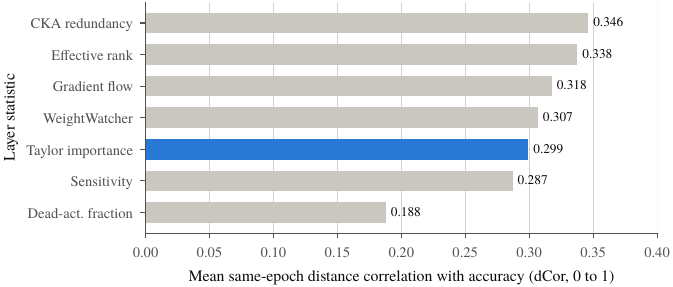}
\caption{Mean same-epoch distance correlation across
28 dataset--checkpoint estimates.}
\label{fig:mean-layer-dcor}
\end{figure}

\begin{figure}[H]
\centering
\includegraphics[width=0.9\textwidth]{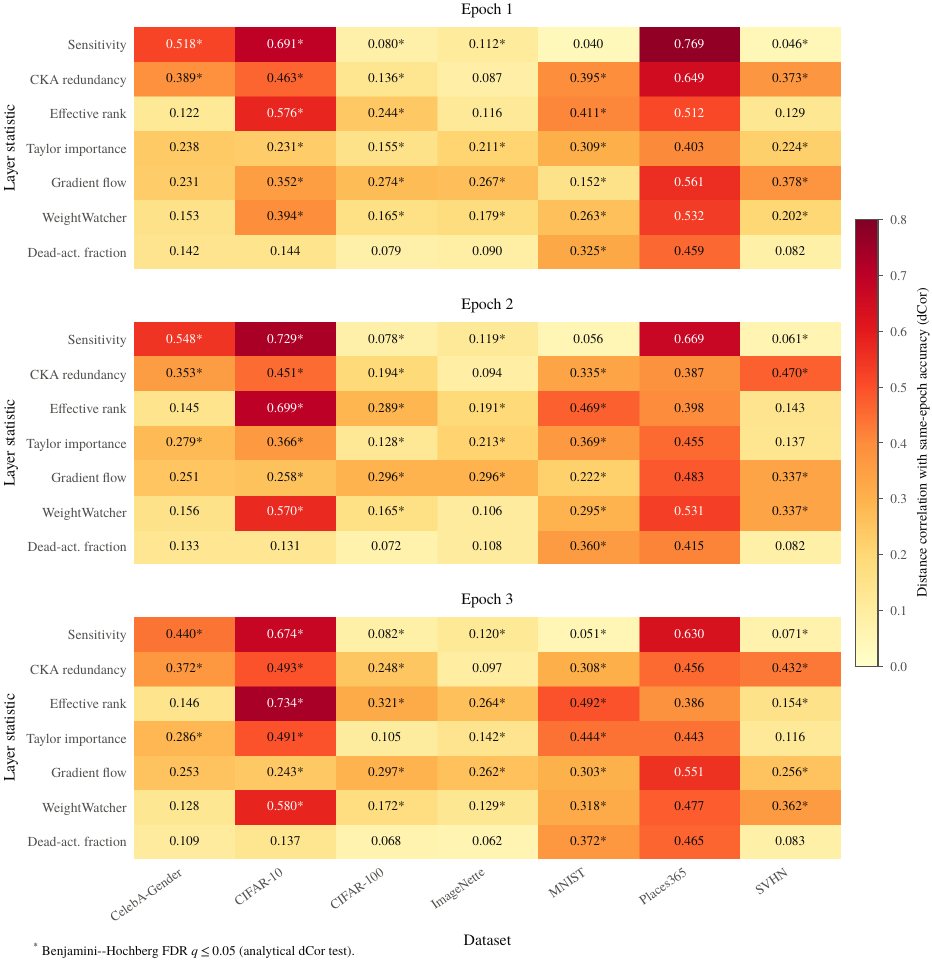}
\caption{Same-epoch distance correlation at epochs 1--3.
Asterisks indicate BH-adjusted significance under the
analytical test.}
\label{smfig:dcor}
\end{figure}

\begin{figure}[H]
\centering
\includegraphics[width=0.74\textwidth]{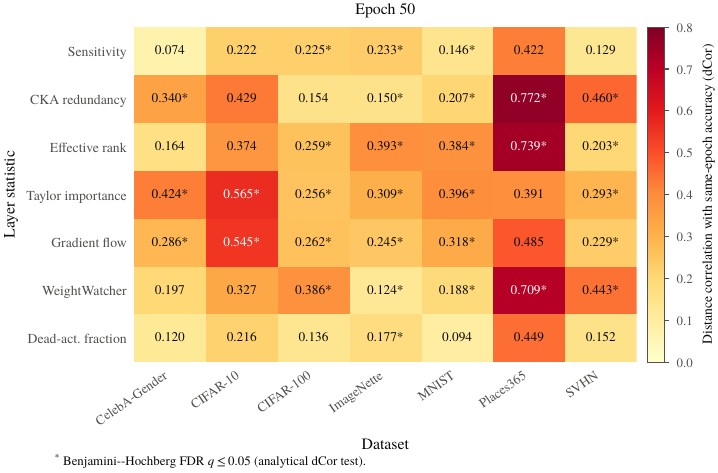}
\caption{Same-epoch distance correlation at epoch 50.
The feature ordering changes across datasets and checkpoints.}
\label{smfig:dcor50}
\end{figure}

Taylor's association with accuracy strengthens quickly on
some datasets: its dCor rises from 0.231 to 0.491 on CIFAR-10
and from 0.309 to 0.444 on MNIST between epochs 1 and 3, and
reaches 0.565 on CIFAR-10 at epoch 50. On SVHN it falls from
0.224 to 0.116. Because the ordering shifts in this way, we
report results per dataset and checkpoint instead of relying on
a single pooled ranking.

\subsection{MIC Summaries}

Sensitivity leads mean MIC and absolute Spearman correlation
in both target alignments and is significant in 18 of 21
early-to-final cells and 23 of 28 same-epoch cells.
Since the MIC and dCor rankings disagree with each other and
with the predictive results, we choose inputs by matched
predictive comparisons rather than by association.

\SMEarlyMICTable
\SMSameEpochMICTable

\section{Predictive Utility of Individual Layer Features}
\label{sm:sec5}

All single-feature comparisons use the same 115 test records and
seeds 42--47. Layer-enabled conditions always receive
measurements from epochs 1--3, even when only two accuracy
observations are visible.

\subsection{Two Accuracy Observations}

With ZCPs enabled, sensitivity has the lowest mean RMSE and the
highest correlations, and the full block has the lowest MAE.
With ZCPs disabled, sensitivity leads all five metrics, and
Taylor improves all five over the no-layer reference.

\SMFeaturesTwoOnTable
\SMFeaturesTwoOffTable

\subsection{Three Accuracy Observations}

This is the setting used in the rest of the paper.
With ZCPs disabled, Taylor gives the lowest mean RMSE and MAE
and the highest Pearson correlation and $R^2$ of all seven
statistics; only WeightWatcher has a marginally higher Spearman
correlation.
Taylor improves all five metrics over the matched no-layer
baseline and also beats three-observation XGBoost, whereas the
full block of seven statistics raises RMSE to 10.1603.
With ZCPs enabled, gradient flow has the lowest mean RMSE and
MAE and WeightWatcher the highest correlations.

\SMFeaturesThreeOnTable
\SMFeaturesThreeOffTable

\subsection{Taylor With and Without ZCPs}

Taylor works best on its own: disabling ZCPs improves all five
Taylor means, including RMSE (8.4749 versus 8.9553).
Section~\ref{sm:sec6} reports the paired analysis.

\SMTaylorZCPTable

\subsection{Number of Taylor Checkpoints}
\label{sec:sm-checkpoints}

The checkpoint ablation keeps the accuracy observations from epochs
1--3 in every condition and changes only the Taylor observations.
It therefore tests whether a single early Taylor measurement can
replace the three-checkpoint representation, not whether the
candidate can be evaluated after one epoch.
Epoch-1 Taylor gives RMSE 9.0864, close to the no-layer 9.0906,
whereas Taylor from epochs 1--3 gives 8.4749
(Table~\ref{tab:sm-checkpoints}). Relative to three-checkpoint
Taylor, the paired RMSE difference is $-0.6115$ with unadjusted
interval $[-1.1902,-0.0813]$, and the $R^2$ interval also favours
three checkpoints; the other three intervals include zero, as do all
five comparisons of epoch-1 Taylor against no layer. Epoch-1 Taylor
therefore performs about the same as no layer statistics (RMSE 9.09
for both), and no metric shows a detectable difference between
them. After
Bonferroni adjustment across the ten contrasts, every interval
includes zero. The results favour three checkpoints descriptively
and are consistent with the two-checkpoint result of
Section~\ref{sm:sec10}, without isolating its mechanism.

\begin{table}[H]
\centering
\caption[Taylor checkpoint comparison, LEMUR]{Taylor checkpoints, three accuracy observations, ZCPs
disabled, means over seeds 42--47 on the 115 test records.}
\label{tab:sm-checkpoints}
\footnotesize
\setlength{\tabcolsep}{7pt}
\renewcommand{\arraystretch}{1.25}
\begin{tabular}{@{}l?r?r?r?r?r@{}}
\toprule
Taylor inputs & RMSE $\downarrow$ & MAE $\downarrow$ &
$r$ $\uparrow$ & $\rho$ $\uparrow$ & $R^2$ $\uparrow$ \\
\midrule
Epochs 1--3 & \textbf{8.4749} & \textbf{5.8987} & \textbf{0.9401} & \textbf{0.8218} & \textbf{0.8595} \\
\rowcolor{rowtint}
Epoch 1 only & 9.0864 & 6.1647 & 0.9348 & 0.8166 & 0.8387 \\
\midrule
No layer & 9.0906 & 6.3013 & 0.9327 & 0.8209 & 0.8386 \\
\bottomrule
\end{tabular}
\end{table}

\subsection{Feature-Acquisition Cost}

Taylor is also among the cheapest statistics to measure.
Extraction takes 0.4942\,s per checkpoint, against 139.53\,s for
one training epoch, or about 0.35\% of an epoch.
Gradient flow and dead-activation fraction take about half a
second each, while extracting all seven statistics takes
24.2493\,s.

\SMExtractionTimeTable

\begin{figure}[H]
\centering
\includegraphics[width=0.7\textwidth]{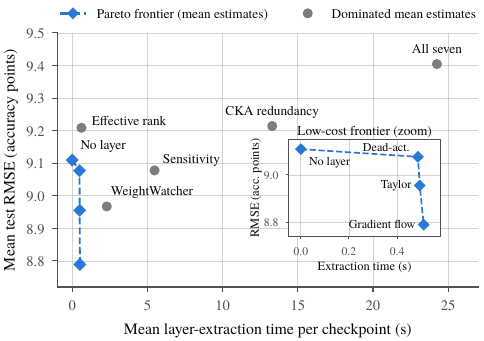}
\caption{Mean extraction cost versus RMSE for the
three-observation, ZCP-enabled conditions.
The frontier, the conditions for which no other condition is both
cheaper and more accurate, contains no layer, dead-activation
fraction, Taylor, and gradient flow.}
\label{fig:layer-cost-pareto}
\end{figure}

Its accuracy, compact form, and low cost are why we carry
layer-averaged Taylor with three accuracies and no ZCPs into all
later experiments.

\section{Feature Combinations Built on Taylor Importance}
\label{sm:sec6}

\subsection{Pairs and Triples}

No combination improves on Taylor alone, which keeps the lowest
mean RMSE and highest $R^2$.
Adding sensitivity slightly improves MAE and Spearman
correlation, and adding gradient flow slightly improves both
correlations, but neither change is supported by the paired
intervals.

\SMTaylorPairsTable
\SMTaylorSensitivityZCPTable
\SMZCPPairedTable
\SMTaylorTriplesTable

Some additions actively hurt: adding dead-activation fraction or
CKA to Taylor worsens all five metrics under the unadjusted
intervals. Section~\ref{smsec:mult} gives the
multiplicity-controlled view.

\SMTaylorCombinationsPairedTable

\subsection{Gradient Flow and Effective Rank}

Adding gradient flow to Taylor gives the highest observed
correlations but higher prediction errors, and adding effective
rank gives no supported improvement.

\SMReadmissionTable
\SMReadmissionPairedTable

\section{Statistical Consolidation and Replication Results}
\label{sm:sec7}

\subsection{Primary Endpoint on the Selection Split}
\label{smsec:primary}

The selection-split panel has 115 records, six predictor seeds,
and two conditions. The primary population keeps the 106 records
with targets of at least 20\%.
On these records, Taylor lowers MAE by 0.4956 points
($t(105)=2.915$, $p=0.0044$,
95\% CI $[0.1584,0.8328]$), and 63 records improve.
The seed-paired test gives $t(5)=7.761$ and $p=0.0006$, and
every seed improves.
After Holm correction, the two tests give 0.0044 and 0.0011.

\SMPrimaryRobustnessTable

Every supporting analysis with valid inference points the same
way: the record and record--seed bootstraps, the Wilcoxon test,
and the cell-wise sign flips, each under its own exchangeability
assumptions. The crossed mixed model gives the same estimate, but
its fit has invalid diagnostics. The nine records below 20\% are
reported separately.

\subsection{Collapse Detection}
\label{smsec:collapse-baseline}

At the 20\% threshold, nine records count as collapsed.
AUROC measures how well a score separates collapsed from normal
records: it is the probability that a randomly chosen collapsed
record receives a lower score than a randomly chosen normal one,
so 1 means perfect separation and 0.5 means no better than chance.
Scores treat lower predicted or observed accuracy as higher
collapse risk, and the epoch-3 comparison uses 10\,000 paired
class-stratified bootstrap draws with seed 1.

\SMCollapseTable

Epoch-3 accuracy alone already reaches AUROC 0.9738, and
Taylor's six-seed mean prediction raises it to 0.9906; the
paired interval for the difference includes zero.

\subsection{Multiplicity Control}
\label{smsec:mult}

The 90 exploratory tests fall into four families: five
Taylor/no-layer tests, ten ZCP-inclusion tests, 45
Taylor-addition tests, and 30 Taylor-versus-other-feature tests.
We apply Holm correction within each family and BH correction
across all 90.

Bootstrap $p$-values follow \eqref{eq:sm-boot-p}
(Section~\ref{sm:sec-math}).

Thirty tests have unadjusted $p<0.05$.
One survives within-family Holm correction, the Pearson
decrease from adding dead-activation fraction to Taylor, and
none survives global BH correction.
In family A, four of the five Taylor-versus-no-layer metrics
have unadjusted $p<0.05$, with a smallest Holm-adjusted value of
0.0640 (RMSE and $R^2$).
The multiplicity-controlled evidence for Taylor therefore comes
from the primary endpoint (Section~\ref{smsec:primary}) and the
NAS-Bench-201 replication (Section~\ref{sm:nb201-results}),
where all tests survive correction.

\SMMultiplicitySummaryTable

\subsection{ZCP Effects Across Conditions}
\label{sec:zcp-aggregate}

Across conditions, ZCPs rarely help: ZCP-disabled inputs have
better means in 76 of 90 condition--metric comparisons and lower
mean RMSE in 15 of 18 conditions.
For the eight three-observation conditions, standalone layer
benefit and ZCP benefit correlate at $r=-0.881$, but the two
quantities share the ZCP-disabled RMSE with opposite signs, so
most of this correlation follows from their construction.
The direct evidence is that ZCP-enabled RMSE does not track
ZCP-disabled RMSE ($r=-0.21$) and varies less across conditions
(standard deviation 0.14 versus 0.23). Adding the ZCP block
therefore evens out the layer inputs and removes Taylor's
advantage, which is why Taylor is used without ZCPs.
With two observations, the same coordinates give $r=+0.470$.

\SMZCPAggregateTable

\subsection{Population Composition and Selection Quality}
\label{sec:selection-quality}

Dataset identity alone explains 59.7\% of target variance in
the 115-record test population, and a dataset-mean reference
reaches RMSE 14.3700, $r=0.7725$, and $R^2=0.5968$.
To see what Taylor does within a single dataset, we turn to the
88 CIFAR-100 records.

There, Taylor lowers mean RMSE from 8.4509 to 7.9355 and raises
Pearson correlation from 0.8349 to 0.8519, so its accuracy
estimates remain better within one dataset.
Ranking is a different matter. Taylor gives lower Kendall's
$\tau_b$ (0.518 versus 0.529), Spearman's $\rho$ (0.6926 versus
0.7046), and
Precision@10 (0.317 versus 0.383) than the no-layer predictor.
It finds better top candidates, with lower Regret@1 (12.37
versus 13.16) and Regret@5 (10.08 versus 10.45), but has higher
Regret@10 (6.01 versus 4.19).
Taylor's main benefit is thus a more accurate accuracy estimate,
not a better ordering of candidates within a dataset.

\SMSelectionAbridgedTable

Fig.~7 of the main article plots predicted against true best
accuracy for the selected Taylor configuration on all 115 test
records.

\begin{figure}[H]
\centering
\includegraphics[width=\textwidth]{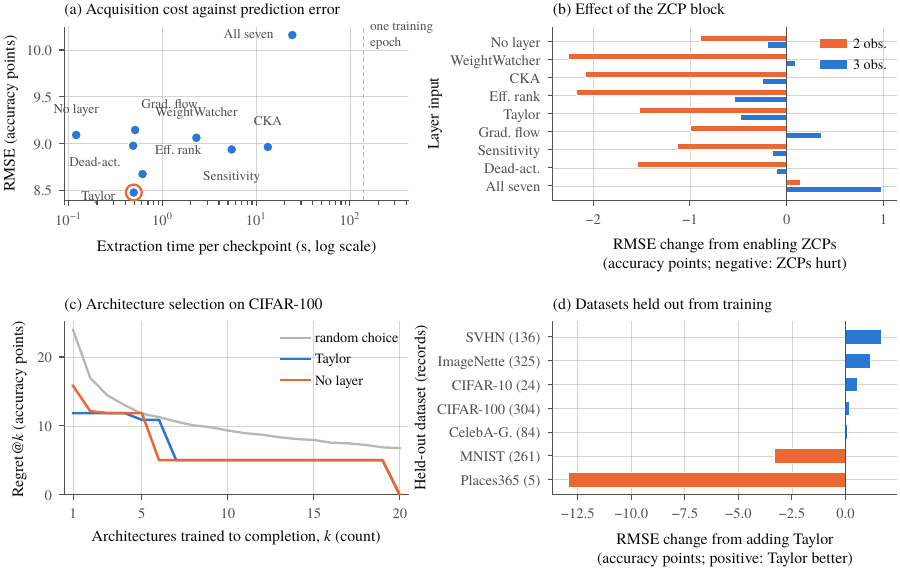}
\caption{Four complementary views; each panel keeps its own
population and aggregation protocol.
(a)~RMSE of each single-statistic predictor (three early
accuracies, ZCPs off) against the time to extract that statistic
per checkpoint, on a log scale. No layer has zero extraction cost
and is drawn at the left edge; the dashed line marks one training
epoch; Taylor (circled) has the lowest error at 0.49\,s.
(b)~RMSE with ZCPs off minus RMSE with ZCPs on, for two (orange)
and three (blue) early accuracies; negative bars mean that adding
ZCPs increases the error.
(c)~Regret@$k$ on the 88 CIFAR-100 held-out records: the accuracy
points between the best record and the best of the $k$ records
ranked highest by the six-seed mean prediction; lower is better,
and the grey line is the expected regret of random choice. Ranking
by the six-seed mean, not per seed, is why values differ from
Table~\ref{tab:selection-quality}.
(d)~Leave-one-dataset-out: each dataset is held out from training
in turn, and bars show no-layer RMSE minus Taylor RMSE on that
dataset (test records in parentheses); positive bars favor
Taylor.}
\label{smfig:panels}
\end{figure}

\subsection{Seed Averaging}

\begin{figure}[H]
\centering
\includegraphics[width=0.62\textwidth]{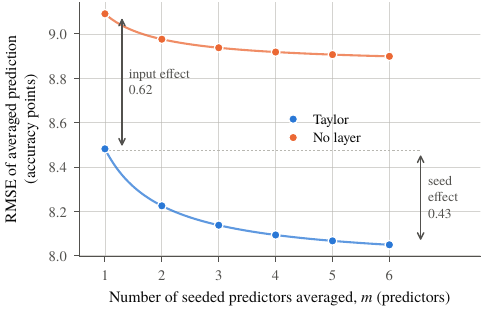}
\caption{Seed averaging for selected Taylor and no layer.
For ensemble size $m$, points are the square root of mean
MSE over all $\binom{6}{m}$ subsets.
Lines are fitted $\sqrt{a+b/m}$ curves.
At $m=6$, the value is the full ensemble RMSE.
Both arrows show RMSE reductions. The input effect (0.62) is the
reduction from adding Taylor with a single predictor (9.09 to
8.47); the seed effect (0.43) is the reduction from averaging
Taylor's six seeds (8.47 to 8.05). Averaging lowers no-layer RMSE
only from 9.09 to 8.90 (0.19), because Taylor's seeds disagree
more.}
\label{fig:sm-ens}
\end{figure}

Figure~\ref{fig:sm-ens} shows the averaging curves.
For selected Taylor, the fitted curve has $a=63.37$ and $b=8.58$;
$b$ is 11.9\% of mean individual-model MSE, comparable in scale to
the reduction from 82.64 to 71.95 when Taylor is added to no layer.
\label{smsec:ens}

Averaging the six predictors improves every configuration and
brings the selected Taylor RMSE from 8.4749 down to 8.0498.
Metrics of the averaged prediction are not the same as means of
the individual predictors' metrics.

\SMEnsembleTable

\subsection{NAS-Bench-201 Results}
\label{sm:nb201-results}

The replication confirms the LEMUR result on a separate corpus.
Taylor improves all five mean Qwen metrics on each dataset's
275 test architectures and reduces primary MAE (targets of at
least 20\%) by 0.6916, 0.9926, and 1.0669 points on
CIFAR-10-valid, CIFAR-100, and ImageNet16-120.

\SMNBDescriptiveTable
\SMNBPrimaryTable
\SMNBHolmTable

All six primary tests remain significant after joint Holm
correction, and the record, record--seed, and operation-group
bootstrap intervals all stay above zero.

\SMNBBootstrapTable
\SMNBSupportingTable
\SMNBMixedTable

The four supporting Qwen metrics were tested with the same
operation-group bootstrap (10\,000 draws, seed 0), with Bonferroni
correction across the 12 dataset--metric intervals. Taylor improves
RMSE, Pearson correlation, Spearman correlation, and $R^2$ on all
three datasets, and all 12 adjusted intervals exclude zero
(Table~\ref{tab:sm-nb201-supporting}).

\begin{table}[H]
\centering
\caption[Supporting NAS-Bench-201 Qwen metrics, no layer versus Taylor]{Supporting NAS-Bench-201 Qwen metrics, no layer (reference) versus
Taylor (candidate), all 275 test architectures per dataset. Gains are
reference minus candidate for RMSE and candidate minus reference
otherwise; positive values favour Taylor. Operation-group bootstrap,
10\,000 draws; Bonferroni correction across 12 intervals.}
\label{tab:sm-nb201-supporting}
\footnotesize
\setlength{\tabcolsep}{3pt}
\rowcolors{2}{}{rowtint}
\begin{tabular}{@{}l?r?r?r?c@{}}
\toprule
Metric & Reference & Candidate & Gain & Adjusted interval \\
\midrule
\multicolumn{5}{@{}l}{\emph{CIFAR-10-valid (275 records, 46 groups)}}\\
RMSE & 4.9499 & 3.9056 & $+1.0443$ & $[0.3420,\ 1.7662]$ \\
Pearson & 0.8355 & 0.8997 & $+0.0641$ & $[0.0164,\ 0.3154]$ \\
Spearman & 0.4946 & 0.7072 & $+0.2126$ & $[0.0833,\ 0.3357]$ \\
$R^2$ & 0.6707 & 0.7943 & $+0.1236$ & $[0.0328,\ 0.6030]$ \\
\midrule
\multicolumn{5}{@{}l}{\emph{CIFAR-100 (275 records, 46 groups)}}\\
RMSE & 5.9436 & 4.4364 & $+1.5073$ & $[0.7301,\ 2.2778]$ \\
Pearson & 0.7839 & 0.8828 & $+0.0989$ & $[0.0329,\ 0.2834]$ \\
Spearman & 0.5841 & 0.8059 & $+0.2218$ & $[0.1023,\ 0.3200]$ \\
$R^2$ & 0.5905 & 0.7719 & $+0.1814$ & $[0.0698,\ 0.4485]$ \\
\midrule
\multicolumn{5}{@{}l}{\emph{ImageNet16-120 (275 records, 46 groups)}}\\
RMSE & 6.6563 & 4.7276 & $+1.9286$ & $[0.9265,\ 3.0461]$ \\
Pearson & 0.6426 & 0.8089 & $+0.1663$ & $[0.0603,\ 0.2941]$ \\
Spearman & 0.5131 & 0.6983 & $+0.1852$ & $[0.0621,\ 0.2975]$ \\
$R^2$ & 0.2337 & 0.6125 & $+0.3788$ & $[0.1623,\ 0.7786]$ \\
\bottomrule
\end{tabular}
\end{table}

The gain does not depend on the language model: with classical
predictors, Taylor gives Bonferroni-adjusted improvements for
HistGB on both CIFAR datasets and for ridge regression on
CIFAR-100.

\SMNBClassicalTable

Section~\ref{sm:matched-lc} reports the four-arm comparison with
loss and confidence signals, including a partial ImageNet16-120
cohort.

\subsection{All Exploratory Paired Tests}
\label{sec:supp-multiplicity}

The complete table lists every comparison--metric estimate with
its raw, within-family Holm, and global BH value.
Positive differences favor the candidate.

\SMFullMultiplicityTable

\subsection{All Within-CIFAR-100 Selection Results}
\label{sec:supp-selection}

The full selection table uses the 88 CIFAR-100 test records and
per-seed metrics.
The best observed accuracy is 71.05\%.
Random selection has expected Regret@1, @5, and @10 of about
23.97, 11.94, and 9.39 points and expected Precision@$k$ of
$k/88$.

\SMFullSelectionTable

\section{Generalization to Unseen Datasets and Architecture Families}
\label{sm:sec8}

\subsection{Taylor Leave-One-Dataset-Out Evaluation}

\begin{figure}[H]
\centering
\includegraphics[width=0.62\textwidth]{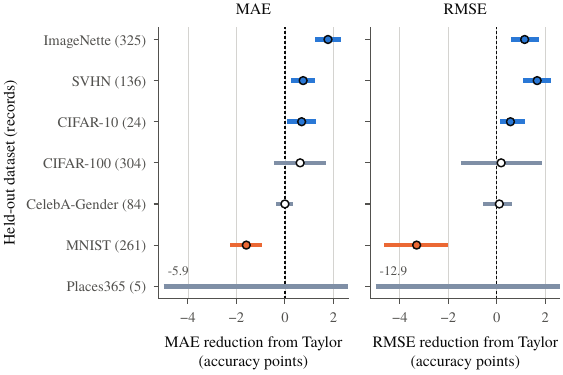}
\caption{Leave-one-dataset-out improvement from Taylor (no layer
minus Taylor, accuracy points; positive favours Taylor) with 95\%
architecture-grouped paired bootstrap intervals; held-out record
counts in parentheses. Filled markers: interval excludes zero
(blue favours Taylor, orange favours no layer). The Places365
interval (5 records) extends beyond the axis.}
\label{fig:sm-lodo}

\smallskip
\begin{minipage}{\linewidth}
\footnotesize
\emph{How to read:} for each row, the predictor is trained on the other
six datasets and tested only on the named dataset, which it has never
seen. Two predictors are compared, both with three early accuracies and
no ZCPs: no layer (early accuracies only) and Taylor (early accuracies
plus Taylor). The dot is the error of no layer minus the error of
Taylor: right of the dashed zero line, Taylor predicts better; left of
it, Taylor predicts worse. The bar is the 95\% interval. Several records
can share one architecture, so the bootstrap resamples whole
architectures rather than single records; this keeps repeated
architectures from making the result look more certain than it is.
A filled marker means the bar does not touch zero; a hollow marker means
the data cannot tell the two predictors apart.
\emph{Result:} Taylor reduces the error on ImageNette, SVHN and CIFAR-10
in both MAE and RMSE; CIFAR-100 and CelebA-Gender are undecided; on
MNIST, Taylor increases the error (MAE $-1.59$, RMSE $-3.31$ points).
Places365 has only five records, so its interval is too wide to be
informative. Taylor therefore carries over to some unseen datasets but
not to all. Exact values are in Table~\ref{tab:lodo-taylor-record-bootstrap}.
\end{minipage}
\end{figure}

Figure~\ref{fig:sm-lodo} shows the per-dataset improvements.

Both conditions exclude ZCPs and use three early accuracies.
Training runs for at most 20 epochs with validation-loss early
stopping (patience 3) and seeds 42--47, and each fold is
evaluated on its held-out records.

\SMLodoMeansTable
\SMLodoPairedTable

Taylor carries over to several unseen datasets.
Unadjusted architecture-grouped intervals support improvements
on all five metrics for ImageNette, on RMSE, MAE, Pearson, and
$R^2$ for SVHN, and on RMSE, MAE, and $R^2$ for CIFAR-10.
MNIST favors the no-layer predictor on all five metrics, and
the full tables show the remaining dataset-specific trade-offs.

\subsection{Taylor Leave-One-Family-Out Evaluation}

This comparison sets Taylor/ZCP-OFF against no-layer/ZCP-ON,
both with three accuracies and seeds 42--47, over the CNN,
Detector, Segmentation, Other, and Transformer families.

\SMLofoMeansTable
\SMLofoPairedTable

For held-out CNNs, Taylor gives an unadjusted grouped MAE
improvement of 0.2407 points (interval $[0.0195,\,0.4672]$).
The other paired intervals include or touch zero.

\section{Layer Granularity and Initialization-Time Measurement}
\label{sm:sec9}

\subsection{Individual-Layer and Averaged Taylor}

The layer average is not only cheaper to supply but also more
accurate: it beats individual-layer inputs on all five metrics,
with RMSE 8.4749 versus 9.0467.

\SMGranularityTable

\subsection{Initialization-Time and Early-Training Taylor}

We compare the calibrated initialization-time Taylor proxy
(858 calibration records) with the early-training Qwen predictor
on the same 86 records. Measuring Taylor during early training
gives clearly lower errors and stronger correlations.

\emph{Initialization-time Taylor:} the Taylor score
\eqref{eq:sm-taylor-definition} is measured once on the untrained
network. The weights are random, the inputs are random noise instead of
real images, and the labels are random (one batch of 8). That gives one
number per architecture, almost for free. A score is not an accuracy, so a straight line
(predicted accuracy $=a\cdot\text{score}+b$) is fitted on 858 training
records whose final accuracy is known and then used to turn each score
into a predicted accuracy; this is the ``supervised affine
calibration''. The early-training predictor instead measures Taylor at
the first three training checkpoints on the real data and gives it to
Qwen together with the early accuracies. The question is therefore
whether Taylor is already useful before training. It is much weaker:
RMSE 24.82 against 9.17 points. Because the early-training predictor
also sees the early accuracies, this gap is not caused by Taylor
alone.

\SMInitVsEarlyTable

\subsection{Matched Initialization Proxies}

Even at initialization, Taylor is a strong proxy.
Evaluated against SynFlow and NASWOT on the same 86 test records,
with common unrounded targets and existing calibrations, it has
the strongest correlations of the three. Its unadjusted
intervals favor it over SynFlow for MAE and Pearson correlation
and over NASWOT for Pearson correlation.

\SMInitProxyMeansTable
\SMInitProxyPairedTable

\subsection{Proxy Combinations}

All calibrators are refitted on 852 common training records with
finite scores. Taylor and NASWOT enter as raw scores and SynFlow
through its signed-log transform; inputs are standardized on the
training data and fitted by ordinary least squares with an
intercept, without interactions or clipping.

Taylor adds information that the other proxies lack: adding it
to either SynFlow or NASWOT improves RMSE, MAE, Pearson
correlation, and $R^2$ under the unadjusted paired intervals.
Taylor plus NASWOT gives the lowest errors, and Taylor alone
keeps the strongest correlations.

\SMInitCombinationMeansTable
\SMInitCombinationPairedTable

\section{Why Taylor Works}
\label{sm:sec10}
\label{sec:explanatory-hypotheses}

\emph{This section in short.}
\begin{enumerate}
\item The Taylor product of an activation is a linearized (first-order)
estimate of how much the loss would change if that activation were
removed
(Section~\ref{sec:sm-taylor-rationale}).
\item Without absolute values, the sum over a layer would be the same
number in every simple layer, the loss minus the prediction entropy;
the absolute values add a layer-specific cancellation term
(Propositions~\ref{smprop:signed}--\ref{smprop:avg}).
\item Taylor can be large only when the product of two quantities is
large: how wrong the network still is and how strongly the layer
affects the output (Proposition~\ref{smprop:kernel}).
\item An extra input lowers the best possible error exactly when it
changes the best prediction given the inputs already available
(Proposition~\ref{smprop:info}).
\item In a one-parameter toy model, two training states with the same
accuracy become correct at different times, and Taylor tells them
apart (Propositions~\ref{smprop:sep} and~\ref{smprop:twock}); the loss
does too.
\item No early measurement can predict final accuracy perfectly when
later training differs \eqref{eq:sm-limit}.
\end{enumerate}
These results show that a mechanism exists; whether it helps in real
networks is tested in the main article and in
Section~\ref{sm:matched-lc}. We do not analyse the fixed-kernel
(lazy-training) regime, whose results bound the training loss rather
than test accuracy.

\subsection{Setup}

\emph{Notation used in this section.}
\begin{itemize}
\item $B$: images in the minibatch $\mathcal B$; $j$: one image; $x_j$
its input and $y_j$ its true class; $C$: number of classes; $c$: one
class.
\item $z_j$: the logits (one score per class) of image $j$;
$p_j=\operatorname{softmax}(z_j)$ its class probabilities; $e_{y_j}$
the vector with 1 at the true class and 0 elsewhere.
\item $\ell_j=-\log p_{j,y_j}$: the loss of image $j$;
$\mathcal L_{\mathcal B}$: their mean; $H(p)=-\sum_cp_c\log p_c$: the
entropy, how spread out a prediction is; $\overline H_{\mathcal B}$:
its mean over the batch.
\item $l$: a layer; $L$: the number of layers; $A_l$: the layer's
activations (outputs) and $A_{l,u}$ one of them; $N_l=|A_l|$: their
number, counting batch and spatial positions.
\item $\nabla$ and $\partial$: gradients (how much the loss changes
when a number is nudged); $\langle a,b\rangle$: dot product;
$\odot$: elementwise product; ${}^{\mathsf T}$: transpose;
$o(\epsilon)$: terms that vanish faster than $\epsilon$.
\item $\|v\|_1=\sum|v_i|$, $\|v\|_2=(\sum v_i^2)^{1/2}$,
$\|v\|_\infty=\max|v_i|$; $\lambda_{\max}(K)$: the largest eigenvalue
of a matrix $K$.
\item $\mathbb E$: average over the population;
$\mathbb E[Y\mid X]$: the average of $Y$ among cases with the same
$X$; ``almost surely'': except on a set of probability zero.
\end{itemize}
Symbols introduced later ($S_l$, $\Phi_l$, $J_l$, $g$, $P_l$, $Q_l$,
$D_l$, $\Psi_l$, $b_l$, $G_l$, $K_l$, $\gamma_l$, $\beta_{\mathcal B}$,
$m_X$, $M_X$, $w$, $\eta$, $\psi$, $h$) are defined where they first
appear.

\emph{Acquisition.} The LEMUR extraction pipeline computes Taylor
statistics in training mode on one minibatch from the candidate's
training loader, using its configured batch size and the loss function
selected by the training wrapper; the classification fallback uses
mean-reduced cross-entropy, and model-defined losses take precedence.
For NAS-Bench-201, Taylor is computed in training mode on one fixed
256-image training batch per dataset, reused across checkpoints, with
mean-reduced cross-entropy.

A minibatch $\mathcal B=\{(x_j,y_j)\}_{j=1}^{B}$ produces logits
$z_j\in\mathbb R^{C}$, probabilities $p_j=\operatorname{softmax}(z_j)$,
and the mean-reduced cross-entropy
$\mathcal L_{\mathcal B}=\frac1B\sum_j\ell_j$ with
$\ell_j=-\log p_{j,y_j}$. Its gradient with respect to the logits is
the residual
\begin{equation}
r_j=\nabla_{z_j}\mathcal L_{\mathcal B}
=\tfrac1B\,(p_j-e_{y_j}),
\qquad r=(r_1,\dots,r_B).
\label{eq:sm-residual}
\end{equation}
Layer $l$ produces activations $A_l\in\mathbb R^{N_l}$, with
$N_l=|A_l|$ counting batch and feature positions. The Taylor statistic,
stored as \texttt{taylor\_imp}, is
\begin{equation}
T_l=\frac{1}{N_l}
\sum_u\left|
A_{l,u}\frac{\partial\mathcal L_{\mathcal B}}
{\partial A_{l,u}}
\right|.
\label{eq:sm-taylor-definition}
\end{equation}
For convolutional outputs, we average over batch and spatial
dimensions and then over channels, which gives the elementwise mean;
other outputs are averaged over the batch and their remaining feature
dimensions. The absolute value is taken before averaging, which
distinguishes the statistic from pruning criteria that take the
magnitude after spatial aggregation or use squared terms
\cite{Molchanov2017Pruning,Molchanov2019Taylor}. The gradient keeps the
usual loss-minimization sign, and finite layer scores are averaged
without weighting \eqref{eq:sm-run-aggregation}. The signed counterpart is
$S_l=\sum_uA_{l,u}\,\partial\mathcal L_{\mathcal B}/\partial A_{l,u}$.
We write $\Phi_l$ for the map from $A_l$ to the batch logits
$z=(z_1,\dots,z_B)$ and $J_l=\partial z/\partial A_l$ for its
Jacobian, the table of derivatives of every logit with respect to every
activation of layer $l$.
All derivatives are taken at a differentiable operating point, with
parameters, minibatch, and stochastic realization fixed.

\subsection{Activation-Gate Interpretation}
\label{sec:sm-taylor-rationale}

Replace $A_l$ by $g\odot A_l$ with one gate $g_u$ per element.
The gated activation is $g_uA_{l,u}$, whose derivative with respect
to $g_u$ is $A_{l,u}$, so the chain rule gives the gate identity
\begin{equation}
\left.\frac{\partial\mathcal L_{\mathcal B}}{\partial g_u}
\right|_{g=\mathbf 1}
=A_{l,u}\frac{\partial\mathcal L_{\mathcal B}}{\partial A_{l,u}},
\qquad
N_lT_l=\sum_u\left|\frac{\partial\mathcal L_{\mathcal B}}
{\partial g_u}\right|_{g=\mathbf 1},
\label{eq:sm-activation-gate}
\end{equation}
the second equation following by summing absolute values. A
first-order expansion in $g_u$ around $1$ shows that scaling the
single element $A_{l,u}$ by $1-\epsilon$ changes the loss by
$-\epsilon A_{l,u}\,\partial\mathcal L_{\mathcal B}/
\partial A_{l,u}+o(\epsilon)$. Setting $\epsilon=1$, that is $g_u=0$,
removes the activation, so each product is, up to sign, the
linearized estimate of the loss change from removing $A_{l,u}$
(a linearization, not a small-perturbation approximation, since
$\epsilon=1$ is not small), the quantity used by Taylor
pruning criteria~\cite{Molchanov2017Pruning}; the gates follow the
construction of~\cite{Molchanov2019Taylor}. $T_l$ averages the
magnitudes of these estimates, and division by $N_l$ makes layers of
different sizes comparable. The predictor receives the run-level mean
\eqref{eq:sm-run-aggregation} of $T_l$ over layers with finite scores at
each of epochs 1--3.

SNIP applies the same construction to parameter gates
\cite{Lee2019SNIP}, SynFlow uses parameter--gradient products for a
data-free objective~\cite{Tanaka2020SynFlow}, and NASWOT uses
activation-pattern agreement \cite{Mellor2021NASWithoutTraining}.
Taylor thus sits in the same family as established proxies, but it is
measured on real data after a few epochs of training.

\subsection{The Signed Score Reduces to an Output Quantity}

\begin{assumption}[Homogeneous downstream map]
\label{smass:homog}
For some $k\in\{0,1\}$, $\Phi_l(cA_l)=c^k\Phi_l(A_l)$ for all
scaling factors $c>0$ in a neighborhood of $c=1$: multiplying the
layer's activations by $c$ multiplies the logits by $c$ ($k=1$) or
leaves them unchanged ($k=0$).
\end{assumption}

The assumption holds with $k=1$ when every operation after layer $l$ is
a bias-free linear or convolutional map, a ReLU or leaky ReLU, or max-
or average-pooling, and no skip connection bypasses $A_l$. It holds with
$k=0$ when scaling $A_l$ scales the input of an exactly
scale-invariant normalization uniformly, such as batch normalization
in training mode or layer normalization applied to a bias-free
function of $A_l$, and no dependence on $A_l$ bypasses that
normalization (ignoring the stabilizing constant in its denominator
and with the stochastic realization fixed). A normalization layer on
every path is not sufficient by itself: normalizing $WA_l+b$ is not
invariant to scaling $A_l$, because the bias does not scale. Batch normalization in
evaluation mode, the reference measurement mode, is instead a fixed
scale and shift, and its shift acts like a bias. It is not generally guaranteed in the presence of biases or of
residual branches whose skip path does not pass through $A_l$.

\begin{proposition}[Signed score]
\label{smprop:signed}
Under Assumption~\ref{smass:homog} with $k=1$,
\begin{equation}
\begin{aligned}
S_l&=\langle r,z\rangle
=\frac1B\sum_{j=1}^{B}\bigl(\langle p_j,z_j\rangle-z_{j,y_j}\bigr)\\
&=\mathcal L_{\mathcal B}-\overline H_{\mathcal B},
\end{aligned}
\label{eq:sm-signed}
\end{equation}
where $\overline H_{\mathcal B}=\frac1B\sum_jH(p_j)$ and
$H(p)=-\sum_cp_c\log p_c$ is the predictive entropy. The value is the
same for every layer satisfying the assumption. With $k=0$, $S_l=0$.
\end{proposition}

\begin{proof}
Differentiating $\Phi_l(cA_l)=c^k\Phi_l(A_l)$ at $c=1$ gives
$J_lA_l=kz$. The chain rule gives
$\nabla_{A_l}\mathcal L_{\mathcal B}=J_l^{\mathsf T}r$, hence
$S_l=\langle J_l^{\mathsf T}r,A_l\rangle=\langle r,J_lA_l\rangle
=k\langle r,z\rangle$. By \eqref{eq:sm-residual},
$\langle r_j,z_j\rangle=\frac1B(\langle p_j,z_j\rangle-z_{j,y_j})$.
Finally, $H(p_j)=\log\sum_ce^{z_{j,c}}-\langle p_j,z_j\rangle$ and
$\ell_j=\log\sum_ce^{z_{j,c}}-z_{j,y_j}$, so
$\langle p_j,z_j\rangle-z_{j,y_j}=\ell_j-H(p_j)$.
\end{proof}

\emph{In words:} without absolute values, Taylor would be the same number
in every such layer, the loss minus the entropy, and would say nothing
about the layer itself.

Let $P_l$ and $Q_l$ be the sums of the positive parts and of the
absolute negative parts of the products
$A_{l,u}\,\partial\mathcal L_{\mathcal B}/\partial A_{l,u}$, so that
$N_lT_l=P_l+Q_l$ and $|S_l|=|P_l-Q_l|$. Since
$P_l+Q_l=|P_l-Q_l|+2\min(P_l,Q_l)$,
\begin{equation}
N_lT_l=|S_l|+D_l,\qquad D_l:=2\min(P_l,Q_l),
\label{eq:sm-cancel}
\end{equation}
and under Assumption~\ref{smass:homog} with $k=1$ Proposition
\ref{smprop:signed} gives the floor
\begin{equation}
N_lT_l\geq\bigl|\mathcal L_{\mathcal B}-\overline H_{\mathcal B}\bigr|.
\label{eq:sm-bound}
\end{equation}
Under this assumption, the cancellation term $D_l$ is the only
layer-specific part of $N_lT_l$.

Assumption~\ref{smass:homog} is not generally guaranteed with
biases and residual branches, which are present in most evaluated
architectures. The following local weakening admits them and names
the resulting deviation exactly.

\begin{assumption}[Homogeneous map with bypass]
\label{smass:bypass}
In a neighborhood of the current activations, the batch logits
decompose as $z=\Psi_l(A_l)+b_l$, where $\Psi_l$ is positively
$k$-homogeneous in $A_l$ for some $k\in\{0,1\}$ and $b_l$ does not
depend on $A_l$.
\end{assumption}

Assumption~\ref{smass:homog} is the special case $b_l=0$. Because the
decomposition is only required locally, it covers networks built from
piecewise-linear operations (linear and convolutional maps with
biases, ReLU, max- and average-pooling, residual additions, and batch
normalization in evaluation mode): within a fixed activation pattern
such a network is affine in $A_l$, so $k=1$ with $b_l$ the constant
offset of that local affine map. For example, near $a=2$,
$\operatorname{ReLU}(a+1)=a+1$. Biases and bypasses followed by
nonlinear operations do not generally admit a global decomposition of
this form, and the offset $b_l$ is not measured here.

\begin{proposition}[Signed score with bypass]
\label{smprop:bypass}
Under Assumption~\ref{smass:bypass},
\begin{equation}
S_l=k\bigl(\langle r,z\rangle-\langle r,b_l\rangle\bigr)
=k\bigl(\mathcal L_{\mathcal B}-\overline H_{\mathcal B}
-\langle r,b_l\rangle\bigr).
\label{eq:sm-bypass}
\end{equation}
With $k=1$ the entire layer dependence of the signed score is the
term $-\langle r,b_l\rangle$; with $k=0$, $S_l=0$ as before.
\end{proposition}

\begin{proof}
Since $b_l$ does not depend on $A_l$, $J_l=\partial z/\partial A_l
=\partial\Psi_l/\partial A_l$. Differentiating
$\Psi_l(cA_l)=c^k\Psi_l(A_l)$ at $c=1$ gives
$J_lA_l=k\Psi_l(A_l)=k(z-b_l)$, so
$S_l=\langle J_l^{\mathsf T}r,A_l\rangle=\langle r,J_lA_l\rangle
=k\langle r,z-b_l\rangle$. Proposition~\ref{smprop:signed} identifies
$\langle r,z\rangle$ with
$\mathcal L_{\mathcal B}-\overline H_{\mathcal B}$.
\end{proof}

The predictor receives the layer-averaged score, not the individual
$T_l$. The next statement decomposes that average exactly.

\begin{proposition}[Layer-averaged decomposition]
\label{smprop:avg}
Let $\overline T=\frac1L\sum_lT_l$, let $D_l=2\min(P_l,Q_l)$ be the
cancellation term of \eqref{eq:sm-cancel}, and write
\begin{equation}
m_N=\frac1L\sum_{l=1}^{L}\frac1{N_l},
\qquad
\overline D=\frac1L\sum_{l=1}^{L}\frac{D_l}{N_l}.
\label{eq:sm-avgterms}
\end{equation}
If every layer satisfies Assumption~\ref{smass:homog} with $k=1$,
\begin{equation}
\overline T
=m_N\bigl|\mathcal L_{\mathcal B}-\overline H_{\mathcal B}\bigr|
+\overline D .
\label{eq:sm-avgdecomp}
\end{equation}
Under Assumption~\ref{smass:bypass} with $k=1$ the first term is
replaced by
$\frac1L\sum_lN_l^{-1}
\bigl|\mathcal L_{\mathcal B}-\overline H_{\mathcal B}
-\langle r,b_l\rangle\bigr|$.
\end{proposition}

\begin{proof}
Equation~\eqref{eq:sm-cancel} gives $N_lT_l=|S_l|+D_l$. Divide by
$N_l$, substitute $S_l$ from Proposition~\ref{smprop:signed}
(respectively Proposition~\ref{smprop:bypass}), and average over the
$L$ layers.
\end{proof}

\emph{In words:} under the stated homogeneity assumptions, the
layer-averaged Taylor score depends on an output-level loss/entropy
quantity, which the loss/confidence block of
Section~\ref{sm:matched-lc} also contains; on the activation sizes
$N_l$, which count batch and spatial positions as well as features;
and on cancellation. Parameter count and depth are imperfect size
descriptors and do not determine $m_N$, and not supplying $\overline D$
explicitly does not mean that the other inputs cannot predict it. The
experiments test the usefulness of the complete Taylor feature, not
the isolated contribution of cancellation. This decomposition is a
possible explanation for the overlap between Taylor and
loss/confidence, not a demonstrated mechanism: real networks contain
biases and residual paths, which add the unmeasured term
$\langle r,b_l\rangle$ where only linear operations follow them and
otherwise make the propositions inexact, and an input-normalizing
layer on every path sets $S_l=0$.

\subsection{Gate Kernel and Sensitivity Bounds}

Let $G_l=\partial z/\partial g|_{g=\mathbf 1}=J_l\operatorname{diag}(A_l)$
be the Jacobian of the logits with respect to the activation gates, and
define the gate kernel
\begin{equation}
K_l=G_lG_l^{\mathsf T}=J_l\operatorname{diag}(A_l)^2J_l^{\mathsf T}.
\label{eq:sm-gatekernel}
\end{equation}

\begin{proposition}[Gate-kernel identity and sensitivity]
\label{smprop:kernel}
Let $\gamma_l=\nabla_g\mathcal L_{\mathcal B}|_{g=\mathbf 1}$. Without
further assumptions,
\begin{equation}
\gamma_l=G_l^{\mathsf T}r,
\qquad
N_lT_l=\|\gamma_l\|_1,
\qquad
\|\gamma_l\|_2^2=r^{\mathsf T}K_lr.
\label{eq:sm-kernelid}
\end{equation}
Consequently:
(a)~for relative perturbations $g=\mathbf 1+\delta$ with
$\|\delta\|_\infty\le\epsilon$, the largest first-order loss change is
$\epsilon N_lT_l$, and with $\|\delta\|_2\le\epsilon$ it is
$\epsilon(r^{\mathsf T}K_lr)^{1/2}$;
(b)~$(r^{\mathsf T}K_lr)^{1/2}\le N_lT_l\le
\sqrt{N_l}\,(r^{\mathsf T}K_lr)^{1/2}$;
(c)~with the minibatch Brier score
$\beta_{\mathcal B}=\frac1B\sum_j\|p_j-e_{y_j}\|_2^2$,
\begin{equation}
N_lT_l\le
\Bigl(N_l\,\lambda_{\max}(K_l)\,\beta_{\mathcal B}/B\Bigr)^{1/2}.
\label{eq:sm-brier}
\end{equation}
\end{proposition}

\begin{proof}
The gated activation enters the logits only through $g\odot A_l$, so
$\partial z/\partial g=J_l\operatorname{diag}(A_l)$ and
$\gamma_l=G_l^{\mathsf T}r$. Its entries are the products of
the gate identity \eqref{eq:sm-activation-gate}, so
$\|\gamma_l\|_1=N_lT_l$, and
$\|\gamma_l\|_2^2=r^{\mathsf T}G_lG_l^{\mathsf T}r$.
(a)~The first-order change is $\langle\gamma_l,\delta\rangle$; its
maximum over the $\ell_\infty$- and $\ell_2$-balls of radius $\epsilon$
is $\epsilon\|\gamma_l\|_1$ and $\epsilon\|\gamma_l\|_2$ (dual norms).
(b)~$\|v\|_2\le\|v\|_1\le\sqrt n\,\|v\|_2$ for $v\in\mathbb R^n$.
(c)~$r^{\mathsf T}K_lr\le\lambda_{\max}(K_l)\|r\|_2^2$ and, by
\eqref{eq:sm-residual}, $\|r\|_2^2=\beta_{\mathcal B}/B$; combine with
the upper bound in~(b).
\end{proof}

\emph{In words:} for relative perturbations of the activations of at
most $\epsilon$ each, the maximum first-order loss change per
activation is $\epsilon T_l$. By
\eqref{eq:sm-brier} it can be large only when the product of the
Brier score, which measures how wrong the network still is, and
$\lambda_{\max}(K_l)$, which measures how strongly the layer affects
the logits, is large. Because the two bounds in~(b) differ by
$\sqrt{N_l}$, the kernel explains Taylor but does not determine it.

The sum-reduced residual is $B$ times \eqref{eq:sm-residual} and
$\gamma_l=G_l^{\mathsf T}r$ is linear in $r$, so for the same network
state and minibatch the two loss reductions differ by the batch size,
\begin{equation}
T_l^{\mathrm{sum}}=B\,T_l^{\mathrm{mean}}.
\label{eq:sm-batch}
\end{equation}

Raw mean-loss scores therefore carry an explicit factor $1/B$, a
confound whenever the analysis batch size varies across records.

\subsection{Conditional Predictive Information}

Let $X$ denote the existing inputs, $S$ an additional statistic, and
$Y$ the target, with finite second moments; write
$m_X=\mathbb E[Y\mid X]$ and $m_{XS}=\mathbb E[Y\mid X,S]$.

\begin{proposition}[Conditional information]
\label{smprop:info}
\begin{equation}
\begin{aligned}
&\mathbb E[(Y-m_X)^2]-\mathbb E[(Y-m_{XS})^2]\\
&\quad=\mathbb E[(m_{XS}-m_X)^2]\geq0,
\end{aligned}
\label{eq:sm-info}
\end{equation}
with equality if and only if $m_{XS}=m_X$ almost surely. For any fixed
predictor $\widehat f$ of $(X,S)$,
\begin{equation}
\mathbb E[(Y-\widehat f)^2]
=\mathbb E[(Y-m_{XS})^2]+\mathbb E[(m_{XS}-\widehat f)^2].
\label{eq:sm-fit}
\end{equation}
\end{proposition}

\begin{proof}
Write $Y-m_X=(Y-m_{XS})+(m_{XS}-m_X)$ and expand. The cross term
vanishes because $m_{XS}-m_X$ is a function of $(X,S)$ and
$\mathbb E[Y-m_{XS}\mid X,S]=0$. The same argument with $\widehat f$ in
place of $m_X$ gives \eqref{eq:sm-fit}.
\end{proof}

\emph{In words:} an extra input lowers the best possible squared error
exactly when it changes the best prediction for fixed existing inputs.
How strongly an input is related to the target on its own does not
decide this~\cite{Guyon2003FeatureSelection}, which is why Taylor can
be the most useful input without the highest dCor
(Section~\ref{sm:sec4}). A fitted predictor gains only as far as it
estimates $m_{XS}$ well \eqref{eq:sm-fit}, so finite data can remove
or reverse the gain. Because the primary metric is MAE, we state the
same result for absolute error.

The same conclusion holds for absolute error. Let
$\mathbb E|Y|<\infty$ and let $M_X$ and $M_{XS}$ be versions of the
conditional medians of $Y$ given $X$ and given $(X,S)$. Because
$M_{XS}$ minimizes $\mathbb E|Y-g(X,S)|$ over measurable functions
$g$ of $(X,S)$, and $M_X$ is such a function, constant in $S$,
\begin{equation}
\mathbb E\lvert Y-M_X\rvert-\mathbb E\lvert Y-M_{XS}\rvert\geq0 ,
\label{eq:sm-median}
\end{equation}
with equality, when the conditional law of $Y$ given $(X,S)$ has an
almost surely unique median, exactly when $M_{XS}=M_X$ almost surely.

Definition~1 of the main article and the condition $M_{XS}=M_X$ are
different requirements, and neither implies the other: an added
statistic can change the conditional mean while leaving the
conditional median unchanged, and conversely. Reporting MAE and RMSE
assesses predictive performance under two different losses, whose
population-optimal predictors depend on conditional medians and
means, respectively; the fitted predictors are evaluated on finite
data and do not test these population conditions directly. Unlike \eqref{eq:sm-info}, the absolute-error
gain has no expression as a single moment of $M_{XS}-M_X$, so
\eqref{eq:sm-median} bounds its sign but not its size. The
propositions concern population quantities, not rank correlation.

\subsection{Finite-Horizon Distinguishability}

\emph{In words:} one training example is learned through a single
number $w$, and the prediction is wrong while $w<0$. Two runs at
$w_1<w_2<0$ have the same accuracy (zero) but different Taylor values,
and the second becomes correct sooner, so Taylor predicts what accuracy
cannot.

A single logit $z=w$ (input $x=1$, label $1$) is trained with
$\ell(w)=\log(1+e^{-w})$ by gradient flow, the continuous-time limit
of gradient descent, $\dot w=-\eta\,\ell'(w)=\eta/(1+e^w)$, where
$\dot w$ is the rate of change of $w$ over training time $t$ and
$\eta>0$ the learning rate. Every state with
$w<0$ misclassifies the example. The activation is the logit itself, so
\begin{equation}
\begin{aligned}
T(w)&=|w\,\ell'(w)|=\frac{-w}{1+e^w},\qquad w<0,\\
T'(w)&=\frac{we^w-e^w-1}{(1+e^w)^2}<0.
\end{aligned}
\end{equation}
With $\psi(w)=w+e^w$, the flow satisfies
$\psi(w(t))=\psi(w(t_0))+\eta(t-t_0)$, and the boundary $w=0$ is
reached after the remaining time
\begin{equation}
h(w,\eta)=\frac{1-\psi(w)}{\eta}.
\label{eq:sm-cross}
\end{equation}

\begin{proposition}[Separation at one checkpoint]
\label{smprop:sep}
Let $\eta$ be fixed and known. Two states $w_1<w_2<0$ have identical
accuracy and different Taylor values, and for every horizon
$t\in(h(w_2,\eta),h(w_1,\eta))$ their outcomes differ. If both states
are equally likely, the minimum squared error for predicting the
outcome at $t$ is $1/4$ from accuracy alone and $0$ from $T$.
\end{proposition}

\begin{proof}
$T$ is strictly decreasing on $w<0$, so it determines $w$; $\psi$ is
strictly increasing, so $h(w_1,\eta)>h(w_2,\eta)$. At a horizon between
the two crossing times, the second state has crossed the boundary and
the first has not. Accuracy is $0$ for both, so the best predictor from
accuracy is the constant $1/2$, with squared error $1/4$; $T$
determines the outcome exactly.
\end{proof}

\begin{proposition}[Two checkpoints identify an unknown rate]
\label{smprop:twock}
Let $\eta$ be unknown, vary across runs, and not be identifiable from
the other supplied inputs. (i)~No function of the accuracy and the
Taylor value at a single checkpoint determines the remaining time to
the boundary. (ii)~Taylor values at two checkpoints $t_1<t_2$ before
the crossing determine it:
\begin{equation}
h=\bigl(1-\psi(w_2)\bigr)\frac{t_2-t_1}{\psi(w_2)-\psi(w_1)},
\label{eq:sm-twock}
\end{equation}
where $w_i$ is recovered from the Taylor value at $t_i$ through
$T^{-1}$.
\end{proposition}

\begin{proof}
(i)~Two runs with the same state at the checkpoint and rates
$\eta_a\ne\eta_b$ have the same accuracy and Taylor value but, by
\eqref{eq:sm-cross}, different remaining times. (ii)~$T$ is invertible
on $w<0$, and the flow gives
$\eta=(\psi(w_2)-\psi(w_1))/(t_2-t_1)$; substitute into
\eqref{eq:sm-cross} at $w_2$.
\end{proof}

In this model, Taylor is therefore not conditionally redundant given
early accuracy in the sense of the main article's Definition~1, and
Proposition~\ref{smprop:twock} motivates supplying Taylor at several
checkpoints. These statements assume deterministic gradient flow, a
fixed horizon, and a known map from the Taylor value to the state; they
show that the mechanism exists, not that it survives layer averaging,
stochastic training, and finite-sample fitting, and they do not
establish that three checkpoints are optimal for real networks.
Moreover, the loss $\ell(w)$ is also strictly monotone on $w<0$, so
both propositions hold with the loss in place of Taylor: the separation
is not unique to Taylor. This is why Section~\ref{sm:matched-lc} tests
Taylor against loss and confidence signals rather than against
accuracy alone.

\subsection{Limits and Layer Averaging}

A ceiling follows for any early measurement. Suppose two
populations share the same early-training observation $z$ but reach
final accuracies $y_a\neq y_b$ with probability $1/2$ each. Any
predictor that is a deterministic function of $z$ returns a single
value $q$, and $\tfrac12[(q-y_a)^2+(q-y_b)^2]$ is minimized at the
midpoint, so its squared error is at least
\begin{equation}
\tfrac14(y_a-y_b)^2 .
\label{eq:sm-limit}
\end{equation}
No early-training input, Taylor included, escapes this bound when
later training differs in unobserved ways.

No result of the form $Y=\Phi(\overline T,\text{early accuracies})$ can
therefore hold in general; unobserved recipe variation can contribute
additional target uncertainty in a heterogeneous training-run corpus.

In an illustrative layer model $T_l=\mu+\varepsilon_l$,
\begin{equation}
\operatorname{Var}(\overline T-\mu)
=\frac{1}{L^2}\Bigl[\sum_l\operatorname{Var}(\varepsilon_l)
+2\sum_{l<j}\operatorname{Cov}(\varepsilon_l,\varepsilon_j)\Bigr],
\end{equation}
so under a centered, equal-variance noise model, averaging reduces
the variance according to the covariance between layers. Without
equal variances this need not hold: independent errors with variances
1 and 100 give an average with variance 25.25, larger than the first
layer's. This illustrative result does not establish that averaging
improves downstream prediction; the advantage of the layer average in
Section~\ref{sm:sec9} is an empirical finding.

\subsection{Correspondence with the Experiments}

The reported experiments address several implications of this
analysis; they do not directly test every statement.

\paragraph{Batch scaling (\eqref{eq:sm-batch})}
Matched mean/sum pairs satisfy
$T_{\mathrm{sum}}\approx BT_{\mathrm{mean}}$ in every available check
(Section~\ref{sm:acq}), and rescaling mean-loss scores by $B$ reduces
the cross-batch discrepancy for every eligible CIFAR pair. The
corollary holds only for the same minibatch and state; different batch
sizes also change the examples, the activations and gradients, and
batch-normalization statistics, so the agreement is not exact.

\paragraph{Overlap with loss and confidence (\eqref{eq:sm-cancel})}
Accuracy plus loss/confidence has lower MAE than accuracy plus Taylor
on all three datasets, and adding Taylor to loss/confidence gives
positive MAE improvements on both complete CIFAR cohorts whose
intervals include zero (Section~\ref{sm:matched-lc}). This pattern is
consistent with overlapping information, but does not establish the
proposed decomposition as its cause.

\paragraph{Fixed versus heterogeneous recipes (\eqref{eq:sm-limit})}
On NAS-Bench-201, where the training recipe is fixed, Taylor reduces
the primary MAE by 23.7--26.6\%, with every predictor seed improving
(Section~\ref{sm:nb201-results}). On the heterogeneous LEMUR corpus,
the nested evaluation gives a smaller mean MAE reduction over six
predictor seeds (6.8115 versus 7.0754) that does not survive
Bonferroni correction (Section~\ref{sm:nested-taylor}).
This difference is consistent with the proposition; the experiments do
not isolate it as the cause.

\paragraph{Not tested}
Proposition~\ref{smprop:signed} predicts that, on networks satisfying
Assumption~\ref{smass:homog}, the signed score is identical across
layers and equals $\mathcal L_{\mathcal B}-\overline H_{\mathcal B}$.
Proposition~\ref{smprop:twock} predicts a benefit from several
checkpoints. Neither prediction is tested in the reported experiments.

\section{Layer Statistics, Error Measures, and Statistical Methods}
\label{sm:sec-math}

This section collects every remaining definition used in the study:
the six layer statistics other than Taylor, the dependence measures,
the prediction-error metrics and uncertainty calculations, the
measurement-agreement quantities of the controlled acquisition study,
and the decomposition used to discuss transfer.

\subsection{The Other Layer Statistics}
\label{sec:layer-statistics}

We analyze supported convolutional, transposed-convolutional,
and linear modules. Taylor importance is defined in
\eqref{eq:sm-taylor-definition} (Section~\ref{sm:sec10}); the other six
statistics are defined here.
Let $W_l$ denote a layer's weight matrix or flattened tensor,
$A_l$ its output activation tensor, and
$\mathcal L_{\mathcal B}$ the loss on the analysis minibatch.

\subsubsection{WeightWatcher}

\emph{What it measures:} how heavy-tailed the spread of the
eigenvalues of the layer's weight matrix ($W^{\mathsf T}W$) is; a
smaller $\alpha$ means a heavier tail.

WeightWatcher fits a spectral power-law exponent
$\widehat\alpha_l$, stored as \texttt{ww\_alpha}, to
\begin{equation}
p(\lambda)\propto\lambda^{-\alpha_l}.
\end{equation}
Here $\lambda$ runs over the eigenvalues of $W_l^{\mathsf T}W_l$
(up to WeightWatcher's normalization), $W_l$ is the layer's weight
matrix, $p(\lambda)$ is the distribution of these eigenvalues, and the
power law is fitted to its upper tail; $\widehat\alpha_l$ is the
fitted exponent. The returned rows are matched to supported layers by
type and order~\cite{MartinPengMahoney2021WeightWatcher}.

\subsubsection{Gradient Flow}

\emph{What it measures:} the size of the gradient on the layer's
weights, i.e.\ how strongly training is still changing the layer.

The weight-gradient norm is
\begin{equation}
g_l=\left\|\operatorname{vec}
\left(\nabla_{W_l}\mathcal L_{\mathcal B}\right)\right\|_2,
\end{equation}
where $\nabla_{W_l}\mathcal L_{\mathcal B}$ is the gradient of the
batch loss with respect to every weight of layer $l$,
$\operatorname{vec}$ flattens it into one long vector, and
$\|\cdot\|_2$ is the Euclidean length (square root of the sum of
squares). It is stored as \texttt{grad\_norm} after backpropagation.

\subsubsection{Dead-Activation Fraction}

\emph{What it measures:} the share of the layer's outputs that are
practically zero, for example ReLU units that are switched off.

The dead-activation fraction is
\begin{equation}
d_l=\frac{1}{|A_l|}
\sum_u\mathbf 1\{|A_{l,u}|<10^{-6}\},
\end{equation}
where $|A_l|=N_l$ is the number of activations of layer $l$,
$A_{l,u}$ is one activation, and $\mathbf 1\{\cdot\}$ is 1 when the
condition holds and 0 otherwise, so $d_l$ is the share of activations
smaller than $10^{-6}$ in magnitude. It is stored as
\texttt{dead\_frac}, with the average taken over batch and feature
dimensions.

\subsubsection{CKA Redundancy}

\emph{What it measures:} how similar the layer's outputs are to those
of the other layers (1: the same information up to rotation and
scaling; 0: unrelated); a high value means the layer adds little that
the others do not.

Activations are represented by a matrix
$X_l\in\mathbb R^{n\times f_l}$:
convolutional outputs are spatially averaged, and
two-dimensional outputs are used directly.
After column centering, linear CKA is
\begin{equation}
\operatorname{CKA}(X_l,X_j)=
\frac{\|X_j^{\mathsf T}X_l\|_F^2}
{\|X_l^{\mathsf T}X_l\|_F\|X_j^{\mathsf T}X_j\|_F},
\end{equation}
Here $n$ is the number of images in the analysis batch, $f_l$ the
number of features (channels) of layer $l$, and row $i$ of $X_l$ holds
the layer's features for image $i$; $X_j$ is the same matrix for
another layer $j$. Column centering subtracts each column's mean,
${}^{\mathsf T}$ denotes the transpose, and $\|\cdot\|_F$ is the
Frobenius norm, the square root of the sum of all squared entries.
The value is set to zero when the denominator is zero.
With more than one representation, a layer's redundancy is its
mean CKA with the other layers; with only one, it is missing.
The field is \texttt{cka\_redund}
\cite{Kornblith2019CKA}.

\subsubsection{Effective Rank}

\emph{What it measures:} how many independent directions the layer's
weights really use, as a fraction of the maximum, following the
entropy-based effective rank of Roy and
Vetterli~\cite{Roy2007EffectiveRank}; a low value means
the weights are close to low-rank.

For positive singular values $\sigma_{l,i}$,
\begin{equation}
p_{l,i}=\frac{\sigma_{l,i}}{\sum_j\sigma_{l,j}},
\qquad
r_{\mathrm{eff},l}
=\exp\left(-\sum_i p_{l,i}\log p_{l,i}\right),
\end{equation}
where $\sigma_{l,i}$ is the $i$-th singular value of the layer's
weight tensor reshaped into an $m_l\times n_l$ matrix, $p_{l,i}$ is
its share of the total, and $r_{\mathrm{eff},l}$, the exponential of
the entropy of these shares, is the effective number of singular
values in use. The rank is zero when no singular value is
positive.
We normalize it as
\begin{equation}
q_l=\frac{r_{\mathrm{eff},l}}{\min(m_l,n_l)},
\end{equation}
where $m_l$ and $n_l$ are the numbers of rows and columns of the
reshaped weight matrix, so $\min(m_l,n_l)$ is the largest possible
rank and $q_l$ lies between 0 and 1.
The feature is stored as \texttt{rank\_ratio} and reported as
effective rank~\cite{DelGiudice2020EffectiveDimensionality}.

\subsubsection{Sensitivity}

\emph{What it measures:} how much the loss rises, relative to the
normal loss, when the layer is switched off.

Sensitivity temporarily sets one layer's weights and biases to
zero on cached analysis batches and measures the relative
change in mean loss:
\begin{equation}
s_l=
\frac{\overline{\mathcal L}_{\mathrm{zero},l}
-\overline{\mathcal L}_{\mathrm{base}}}
{\max(|\overline{\mathcal L}_{\mathrm{base}}|,10^{-8})}.
\end{equation}
Here $\overline{\mathcal L}_{\mathrm{base}}$ is the mean loss over
the analysis batches with the network unchanged,
$\overline{\mathcal L}_{\mathrm{zero},l}$ the mean loss with layer
$l$'s weights and biases set to zero, and the $\max$ with $10^{-8}$
prevents division by zero. The parameters are restored afterward.
Sensitivity uses up to five batches; the other data-dependent
statistics use one.

\subsubsection{Run-Level Aggregation}

\emph{What it does:} turns the per-layer values into one number per
statistic, run, and epoch by averaging over the layers.

For feature $z$, run $r$, and epoch $e$,
\begin{equation}
\overline z_{r,e}
=\frac{1}{|L_{r,e,z}|}
\sum_{l\in L_{r,e,z}}z_{r,e,l},
\label{eq:sm-run-aggregation}
\end{equation}
where $z_{r,e,l}$ is the value of statistic $z$ in layer $l$ of run
$r$ at epoch $e$, $L_{r,e,z}$ is the set of layers with finite values,
and $|L_{r,e,z}|$ is their number.
Layers are averaged within a record rather than treated as
independent observations.

\subsection{Dependence Measures}
\label{sec:dependence-methods}

Following the cross-dataset setting of \cite{ABrain.NN-Stat},
we report distance correlation, an equipartition-based MIC
approximation, and Spearman correlation. \emph{What they measure:} how
strongly a layer statistic and the target accuracy are related across
records, whether the relation is straight, curved, or of another
shape; unlike Spearman correlation, distance correlation and MIC also
detect relations that are not monotone.

Distance correlation uses double-centered pairwise distances
and the AVL implementation in \texttt{dcor}
\cite{Szekely2007DistanceCorrelation}, together with its
analytical independence test~\cite{Szekely2013DcorTest}. Distance
correlation lies between 0 and 1 and is 0 only when the two variables
are independent.

The MIC approximation rank-sorts each variable and lays grids over
the scatter plot of the $n$ records, with $a$ columns and $b$ rows;
\emph{equipartition} means that every column (and every row) holds
the same number of points. It searches all grids with $a,b\geq2$ and
\begin{equation}
ab\leq B(n)=\max(4,\lfloor n^{0.6}\rfloor).
\end{equation}
where $B(n)$ caps the number of cells (this $B$ is unrelated to the
batch size). Let $\widehat p_{ij}$ be the share of records in the
cell in column $i$ and row $j$, and $\widehat p_{i\cdot}$ and
$\widehat p_{\cdot j}$ the shares in column $i$ and row $j$. Then
\begin{equation}
\widehat I=
\sum_{\widehat p_{ij}>0}\widehat p_{ij}
\log\frac{\widehat p_{ij}}
{\widehat p_{i\cdot}\widehat p_{\cdot j}},
\end{equation}
is the mutual information of the grid, which is 0 when the column
of a point says nothing about its row. Dividing by
$\log(\min(a,b))$, its largest possible value, scales it to $[0,1]$,
and the reported score is the maximum of
$\widehat I/\log(\min(a,b))$ over these grids.
Ties are ordered by observation index.
The score lies in $[0,1]$ and requires variation in both
variables~\cite{Reshef2011MIC}.

Significance comes from 200 target permutations: the target values
are shuffled across records 200 times, which destroys any real
relation, and the score is recomputed each time. If $E$ of these
shuffled scores reach or exceed the observed score,
$p=(E+1)/201$; the $+1$ counts the observed score itself, so $p$ is
never zero.
Benjamini--Hochberg adjustment is applied jointly within each
dependence measure and target alignment
\cite{Benjamini1995FDR}.

\subsection{Prediction Error and Uncertainty}
\label{sec:evaluation-metrics}

For the $n$ test records, with target $y_i$ (the true final
accuracy of record $i$), prediction $\widehat y_i$, and mean target
$\overline y$,
\begin{equation}
\operatorname{MAE}=\frac1n\sum_i|y_i-\widehat y_i|,
\end{equation}
\begin{equation}
\operatorname{RMSE}=
\sqrt{\frac1n\sum_i(y_i-\widehat y_i)^2},
\end{equation}
and
\begin{equation}
R^2=1-\frac{\sum_i(y_i-\widehat y_i)^2}
{\sum_i(y_i-\overline y)^2}.
\end{equation}
MAE is the average size of a prediction error, RMSE weights large
errors more because it squares them, and $R^2$ is the share of the
variation in the targets that the predictions explain: 1 is perfect,
0 is no better than always predicting $\overline y$, and negative
values are worse than that. Pearson and Spearman correlations measure
linear and rank agreement between targets and predictions.

Summaries average the metrics of each fitted predictor.
Seed-level intervals use Student's $t$ distribution with two
degrees of freedom for three repetitions and five for six seeds.

Paired comparisons on the selection split use the
bootstrap~\cite{Efron1979Bootstrap} with 10\,000 record
bootstrap draws; the random generator is NumPy
\texttt{default\_rng(0)}.
Both conditions and all seeds share the same resampled indices,
and each draw recomputes the metrics per predictor before
averaging.
Positive differences favor the candidate: reference minus
candidate for errors, and candidate minus reference for
correlations and $R^2$.

In the leave-one-dataset-out and leave-one-family-out comparisons, the
bootstrap draws whole groups of architectures, and the metrics still
count each record once. The initialization-proxy comparisons draw from
the 86 matched records, and the fitted lines that turn proxy scores
into accuracies are not refitted in each draw.
Draw counts by analysis: 10\,000 for the 90 exploratory
comparison--metric tests; 20\,000 for the supporting record and
record--seed bootstraps of the LEMUR primary endpoint, the cell sign
flips, and the classical paired comparisons; 10\,000 for the ensemble
comparisons; 5\,000 class-stratified draws for the predictor AUROC
intervals; and 10\,000 for the separate epoch-3 baseline comparison.

Let $d_b$ be the difference between the two methods in bootstrap
draw $b$, for $b=1,\dots,B$, where here $B$ is the number of draws.
The two-sided tail probability is
\begin{equation}
p=\min\{1,\max\{B^{-1},\,2\min(F_-,F_+)\}\},
\label{eq:sm-boot-p}
\end{equation}
with $F_-=B^{-1}\sum_b\mathbf1\{d_b\leq0\}$ and
$F_+=B^{-1}\sum_b\mathbf1\{d_b\geq0\}$ the shares of draws with a
difference of at most and at least zero. The $p$-value is twice the
smaller share, and it cannot go below $1/B$, the resolution of $B$
draws.
Holm correction is applied within each test family and
Benjamini--Hochberg correction across families
\cite{Holm1979,Benjamini1995FDR}.

\subsection{Measurement Agreement}
\label{sec:sm-agreement}

Repeat variability of a candidate's $R$ repeated Taylor measurements
($R=6$), with mean $\overline T$ and standard deviation $s$, is
summarized by the coefficient of variation, the spread relative to
the mean,
\begin{equation}
\mathrm{CV}=s/|\overline T|.
\label{eq:sm-cv}
\end{equation}

For positive condition means of two analysis batch sizes $32$ and $128$,
\begin{equation}
\begin{aligned}
D_{\mathrm{raw}}
&=\left|\log_2
\frac{\overline T_{128}}{\overline T_{32}}\right|,\\
D_{\mathrm{rescaled}}
&=\left|\log_2
\frac{128\overline T_{128}}{32\overline T_{32}}\right|,
\end{aligned}
\label{eq:sm-acq-discrepancy}
\end{equation}
where $\overline T_{32}$ and $\overline T_{128}$ are a candidate's
mean Taylor values measured with batches of 32 and 128 images. 0 means
equal values, 1 a twofold and 2 a fourfold difference. The second
expression applies to mean-reduced loss and reflects the batch
scaling of \eqref{eq:sm-batch}.

\subsection{Transfer Between Populations}

Let $P$ be the population the predictor is trained on and $Q$ the
population it is tested on (for example, all datasets but one, and the
held-out dataset). For inputs $U$, target $Y$, a predictor $f_P$
fitted under $P$, and the best possible prediction $m_Q(U)$ under $Q$,
\begin{equation}
R_Q(f_P)=\mathbb E_Q[\operatorname{Var}_Q(Y\mid U)]
+\mathbb E_Q[(m_Q(U)-f_P(U))^2],
\end{equation}
where $\operatorname{Var}_Q(Y\mid U)$ is the spread of the target
that remains for fixed inputs. The test error therefore splits into
irreducible target variability, which no predictor can remove, and the
mismatch between the fitted predictor and the best prediction in the
test population
\cite{Sugiyama2007CovariateShift}.

\section{Matched Comparison with Loss and Confidence Signals}
\label{sm:matched-lc}

Loss and confidence are the obvious output-level competitors to
an internal statistic. We therefore compare four matched HistGB
input sets: accuracy (A), accuracy plus loss/confidence (A+LC),
accuracy plus Taylor (A+T), and all signals (A+LC+T).

\subsection{Protocol}

A contains the accuracies at epochs 1--3 and their consecutive
differences. LC contains training loss, probe cross-entropy,
true-label probability, maximum-class probability, and
predictive entropy at each epoch, and T contains one Taylor score
per epoch.
Training loss is recorded as the example-count-weighted
mean of minibatch losses accumulated during each epoch,
rather than recomputed using the end-of-epoch weights.
The other four signals are measured on the fixed
256-example probe batch, in the same forward pass as Taylor.
For probe image $i$ with true label $y_i$, let $p_i(c)$ be the
softmax probability the network assigns to class $c$; each
signal is the mean over the 256 images of
\begin{itemize}
\item probe cross-entropy: $-\log p_i(y_i)$, how wrong the network is;
\item true-label probability: $p_i(y_i)$, the probability placed on the
correct class;
\item maximum-class probability: $\max_c p_i(c)$, the confidence in the
top guess, right or wrong;
\item predictive entropy: $-\sum_c p_i(c)\log p_i(c)$, how spread out the
prediction is (natural logarithm).
\end{itemize}
The LC block contains all five signals at each of epochs 1--3.

All early features come from the same candidate runs (seed 777).
Records, targets, operation-grouped partitions, fitting settings,
and predictor seed labels are identical across arms.
For CIFAR-10, this comparison uses local early accuracies so that
they match the LC and Taylor measurements.

HistGB uses squared-error loss, learning rate 0.1, 100 boosting
iterations, at most 31 leaves, at least 20 samples per leaf, 255
histogram bins, no depth limit, no L2 regularization, and no
early stopping. Mean imputation is fitted on training plus
validation data. Without early stopping, HistGB is deterministic,
so the six seed-labeled fits (42--47) give identical predictions
within each arm.

\subsection{Cohorts and Results}

\begin{figure}[H]
\centering
\includegraphics[width=\textwidth]{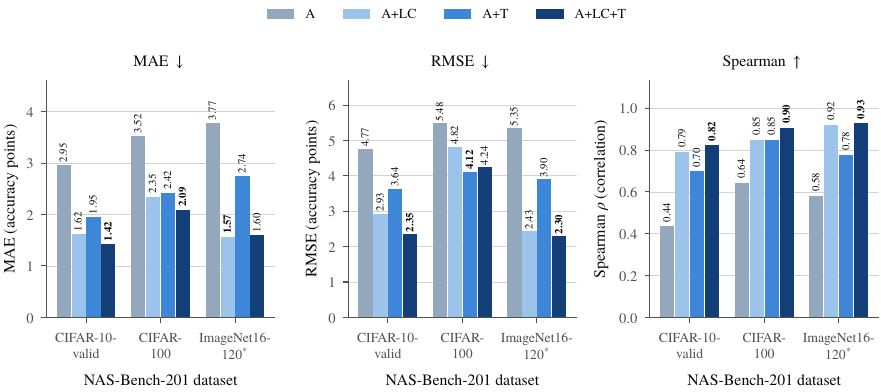}
\caption{Matched HistGB comparison on all retained test
architectures. A: early accuracy; LC: loss and confidence; T: Taylor.
Bold labels mark the best arm per dataset and metric. *Partial
ImageNet16-120 cohort (799 of 1\,100 architectures).}
\label{fig:sm-lc-arms}
\end{figure}

\begin{figure}[H]
\centering
\includegraphics[width=\textwidth]{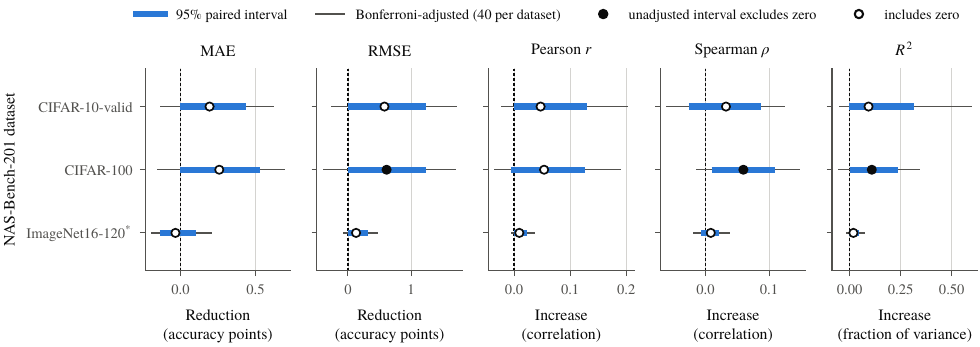}
\caption{Improvement from adding Taylor to accuracy and
loss/confidence (A+LC+T versus A+LC), targets of at least 20\%.
Positive values favour Taylor. Thick bars: 95\% paired
operation-group bootstrap intervals; thin bars: Bonferroni-adjusted
for 40 intervals per dataset. Filled markers: the unadjusted
interval excludes zero. Values are in
Table~\ref{tab:sm-lc-increment}.}
\label{fig:sm-lc-increment}
\end{figure}

The CIFAR cohorts each contain all 1\,100 records; the partial
ImageNet16-120 cohort contains 799 validated records with their
split assignments unchanged.
Targets are the peak of the benchmark seed-mean validation curve
for CIFAR-10 and the mean epoch-200 validation accuracy over
seeds 777 and 888 for the other datasets, without rounding.

\SMLCCohortTable
\SMLCResultsTable

Figure~\ref{fig:sm-lc-arms} shows the four arms, and Figure~\ref{fig:sm-lc-increment} the increment beyond loss and confidence.
Taylor improves every metric over accuracy alone: under the
Bonferroni-40 correction of Section~\ref{sec:sm-lc-increment},
all five adjusted intervals for A versus A+T exclude zero on all
three datasets, both on all test records and on targets of at least
20\% (Table~\ref{tab:sm-lc-at}).

\begin{table}[H]
\centering
\caption[Accuracy versus accuracy with Taylor, HistGB]{Accuracy alone (A, reference) versus accuracy with Taylor (A+T,
candidate), HistGB, test records with target accuracy at least 20\%.
Positive gains favour Taylor. Operation-group bootstrap, 10\,000
draws; Bonferroni correction across 40 intervals per dataset. The
corresponding all-record intervals also all exclude zero.}
\label{tab:sm-lc-at}
\footnotesize
\setlength{\tabcolsep}{3pt}
\rowcolors{2}{}{rowtint}
\begin{tabular}{@{}l?r?r?r?c@{}}
\toprule
Metric & Reference & Candidate & Gain & Adjusted interval \\
\midrule
\multicolumn{5}{@{}l}{\emph{CIFAR-10 (273 records, 45 groups)}}\\
RMSE & 4.7827 & 3.6520 & $+1.1307$ & $[0.5122,\ 1.8623]$ \\
MAE & 2.9740 & 1.9607 & $+1.0133$ & $[0.4836,\ 1.7169]$ \\
Pearson & 0.6179 & 0.7900 & $+0.1721$ & $[0.0553,\ 0.3491]$ \\
Spearman & 0.4230 & 0.6908 & $+0.2678$ & $[0.0804,\ 0.4316]$ \\
$R^2$ & 0.3075 & 0.5962 & $+0.2887$ & $[0.0985,\ 1.0506]$ \\
\midrule
\multicolumn{5}{@{}l}{\emph{CIFAR-100 (272 records, 44 groups)}}\\
RMSE & 5.2406 & 3.9042 & $+1.3364$ & $[0.2367,\ 2.6537]$ \\
MAE & 3.4485 & 2.3598 & $+1.0887$ & $[0.4756,\ 1.8310]$ \\
Pearson & 0.6817 & 0.8347 & $+0.1530$ & $[0.0178,\ 0.3678]$ \\
Spearman & 0.6323 & 0.8433 & $+0.2110$ & $[0.0755,\ 0.3719]$ \\
$R^2$ & 0.4352 & 0.6865 & $+0.2513$ & $[0.0361,\ 0.5102]$ \\
\midrule
\multicolumn{5}{@{}l}{\emph{ImageNet16-120, partial cohort (187 records, 41 groups)}}\\
RMSE & 5.1883 & 3.7683 & $+1.4200$ & $[0.3028,\ 2.7074]$ \\
MAE & 3.6752 & 2.6551 & $+1.0201$ & $[0.3304,\ 2.0574]$ \\
Pearson & 0.5744 & 0.7640 & $+0.1896$ & $[0.0255,\ 0.3896]$ \\
Spearman & 0.5123 & 0.7366 & $+0.2243$ & $[0.0611,\ 0.4402]$ \\
$R^2$ & 0.1785 & 0.5666 & $+0.3881$ & $[0.0706,\ 0.8322]$ \\
\bottomrule
\end{tabular}
\end{table}
Combining all signals gives the lowest MAE and the highest
Spearman correlation on both complete CIFAR cohorts, and adding
Taylor to A+LC lowers RMSE and raises Spearman correlation in all
three comparisons. These improvements are not statistically
established after multiplicity adjustment
(Section~\ref{sec:sm-lc-increment})
(Section~\ref{sm:sec10} discusses the expected overlap).

\subsection{Incremental Taylor Comparison}
\label{sec:sm-lc-increment}

The primary contrast compares A+LC with A+LC+T on test
architectures with targets of at least 20\%. Improvements are
oriented so that positive values favour adding Taylor: A+LC minus
A+LC+T for MAE and RMSE, and A+LC+T minus A+LC for Pearson
correlation, Spearman correlation, and $R^2$. MAE is the primary
metric; the other four are secondary.
Absolute errors are averaged over predictor seed labels for each
architecture, followed by 10\,000 paired operation-group bootstrap
draws with seed 0. Predictor seeds are not resampled.

Bonferroni correction covers 40 intervals within each dataset:
four contrasts (A versus A+LC, A versus A+T, A+LC versus A+LC+T,
and A+T versus A+LC+T), each on all records and on targets of at
least 20\%, for each of the five metrics. Each adjusted interval
therefore has level $1-0.05/40$.

Adding Taylor improves all five metrics on both complete CIFAR
cohorts (Table~\ref{tab:sm-lc-increment}). RMSE falls by 19.7\%
on CIFAR-10 and 13.2\% on CIFAR-100, against 11.9\% and 11.3\%
for MAE, so the gain is concentrated in large errors.
Before adjustment, the CIFAR-100 intervals for RMSE, Spearman
correlation, and $R^2$ exclude zero, and the remaining CIFAR
intervals include zero. On the partial ImageNet16-120 cohort, MAE
worsens by 0.0337 and the other four metrics improve slightly,
with every interval including zero.
After Bonferroni adjustment, every interval includes zero on all
three datasets. The incremental contribution of Taylor beyond
accuracy and loss/confidence is therefore consistent in direction
on the complete cohorts but not statistically established.

\begin{table}[H]
\centering
\caption[Taylor beyond accuracy and loss/confidence, HistGB]{Incremental contribution of Taylor beyond accuracy and
loss/confidence (A+LC versus A+LC+T) on test records with target
accuracy at least 20\%. Positive improvements favour Taylor.
Unadjusted 95\% intervals from 10\,000 paired operation-group
bootstrap draws; bold intervals exclude zero. Improvements are
computed from unrounded values.}
\label{tab:sm-lc-increment}
\footnotesize
\rowcolors{2}{}{rowtint}
\begin{tabular}{@{}l?r?r?r?c@{}}
\toprule
Metric & A+LC & A+LC+T & Improvement & 95\% paired interval \\
\midrule
\multicolumn{5}{@{}l}{\emph{CIFAR-10 (273 records, 45 operation groups)}}\\
MAE & 1.6266 & 1.4330 & $+0.1937$ & $[-0.0030,\ 0.4365]$ \\
RMSE & 2.9382 & 2.3600 & $+0.5782$ & $[-0.0049,\ 1.2352]$ \\
Pearson & 0.8655 & 0.9128 & $+0.0473$ & $[-0.0005,\ 0.1294]$ \\
Spearman & 0.7864 & 0.8187 & $+0.0322$ & $[-0.0261,\ 0.0875]$ \\
$R^2$ & 0.7386 & 0.8314 & $+0.0927$ & $[-0.0007,\ 0.3143]$ \\
\midrule
\multicolumn{5}{@{}l}{\emph{CIFAR-100 (272 records, 44 operation groups)}}\\
MAE & 2.2830 & 2.0246 & $+0.2584$ & $[-0.0011,\ 0.5300]$ \\
RMSE & 4.6227 & 4.0105 & $+0.6122$ & $\mathbf{[0.0015,\ 1.2330]}$ \\
Pearson & 0.7756 & 0.8291 & $+0.0535$ & $[-0.0059,\ 0.1257]$ \\
Spearman & 0.8420 & 0.9016 & $+0.0596$ & $\mathbf{[0.0097,\ 0.1087]}$ \\
$R^2$ & 0.5605 & 0.6692 & $+0.1087$ & $\mathbf{[0.0002,\ 0.2371]}$ \\
\midrule
\multicolumn{5}{@{}l}{\emph{ImageNet16-120, partial cohort (187 records, 41 operation groups)}}\\
MAE & 1.5673 & 1.6010 & $-0.0337$ & $[-0.1383,\ 0.1055]$ \\
RMSE & 2.4388 & 2.3103 & $+0.1285$ & $[-0.0058,\ 0.3166]$ \\
Pearson & 0.9105 & 0.9198 & $+0.0093$ & $[-0.0003,\ 0.0227]$ \\
Spearman & 0.9063 & 0.9146 & $+0.0083$ & $[-0.0068,\ 0.0219]$ \\
$R^2$ & 0.8185 & 0.8371 & $+0.0186$ & $[-0.0009,\ 0.0445]$ \\
\bottomrule
\end{tabular}
\end{table}

\subsection{Remaining Contrasts of the Correction Family}
\label{sec:sm-lc-remaining}

Table~\ref{tab:sm-lc-summary} summarises which metrics each of the
four contrasts supports. The pattern is the same on all test records
and on targets of at least 20\%.

\begin{table}[H]
\centering
\caption[Supported metrics for the four Bonferroni-40 contrasts]{Metrics
whose Bonferroni-40 adjusted interval lies entirely above zero, for each
of the four contrasts in the correction family. The pattern is identical
on all test records and on targets of at least 20\%. Every other outcome
is inconclusive, which is not evidence of equivalence.}
\label{tab:sm-lc-summary}
\footnotesize
\setlength{\tabcolsep}{4pt}
\rowcolors{2}{}{rowtint}
\begin{tabular}{@{}l?l?l?l@{}}
\toprule
Comparison & CIFAR-10-valid & CIFAR-100 & ImageNet16-120$^\dagger$ \\
\midrule
A $\rightarrow$ A+T & All five & All five & All five \\
A $\rightarrow$ A+LC & All five & MAE, Spearman & All five \\
A+LC $\rightarrow$ A+LC+T & None & None & None \\
A+T $\rightarrow$ A+LC+T & MAE, RMSE, Spearman, $R^2$ & Spearman & All five \\
\bottomrule
\end{tabular}

\smallskip
\noindent\parbox{\linewidth}{\footnotesize
$^\dagger$Partial cohort; see Table~\ref{tab:matched-cohort-scope}.}
\end{table}

\subsection{Post-hoc Sensitivity Analyses of the Taylor Increment}
\label{sec:sm-lc-posthoc}

The analyses in this subsection were run after the pre-specified
analysis above and are reported as post-hoc sensitivity analyses.
They use the A+LC versus A+LC+T contrast on all available test
records: 275 architectures in 46 operation families on CIFAR-10-valid
and on CIFAR-100, and 198 architectures in 43 families on the partial
ImageNet16-120 cohort. Positive differences favour Taylor, and
identical seed-labelled predictions are collapsed.

\emph{Cluster BCa intervals.}
Bias-corrected and accelerated (BCa) intervals~\cite{Efron1987BCa}
use 100\,000 paired draws that resample whole operation families.
At the unadjusted 95\% level they exclude zero for nine of the ten
metric--dataset pairs on the complete CIFAR cohorts: MAE, RMSE,
Pearson correlation, and $R^2$ on CIFAR-10-valid, and all five
metrics on CIFAR-100 (Table~\ref{tab:sm-lc-bca}). The CIFAR-10-valid
Spearman interval includes zero. On the partial ImageNet16-120
cohort, RMSE improves and MAE worsens slightly; only the Pearson
interval excludes zero, and its lower end lies so close to zero that
its sign depends on the number of random draws (slightly negative with
10\,000 draws, slightly positive with 100\,000), so it is not treated as
a stable finding.
The CIFAR-100 Spearman increase, from 0.84707 to 0.90478
($\Delta\rho=+0.05771$), is the only comparison whose BCa interval
remains positive after Bonferroni adjustment over the 15
metric--dataset comparisons, with adjusted interval
$[0.00331,\ 0.16476]$; its upper end still varies slightly with the
random draws. No comparison excludes zero under Bonferroni-adjusted
percentile intervals.

\begin{table}[H]
\centering
\caption[Taylor beyond loss/confidence, post-hoc BCa]{Post-hoc
improvements from adding Taylor to accuracy and loss/confidence
(A+LC versus A+LC+T), all available test records (275, 275, and
198). Positive values favour Taylor: reductions for MAE and RMSE
(accuracy percentage points), increases for the correlations and
$R^2$. Intervals are unadjusted 95\% BCa intervals from 100\,000
paired operation-family bootstrap draws. Bold intervals exclude
zero. $^\ast$Boundary-sensitive lower endpoint.}
\label{tab:sm-lc-bca}
\footnotesize
\rowcolors{2}{}{rowtint}
\begin{tabular}{@{}l?l?r?c@{}}
\toprule
Dataset & Metric & Improvement & BCa 95\% interval \\
\midrule
CIFAR-10-valid & MAE & $+0.19097$ & $\mathbf{[0.01363,\ 0.46519]}$ \\
 & RMSE & $+0.57606$ & $\mathbf{[0.08711,\ 1.41951]}$ \\
 & Pearson & $+0.02051$ & $\mathbf{[0.00030,\ 0.08386]}$ \\
 & Spearman & $+0.03153$ & $[-0.01607,\ 0.09759]$ \\
 & $R^2$ & $+0.04085$ & $\mathbf{[0.00047,\ 0.18491]}$ \\
\midrule
CIFAR-100 & MAE & $+0.25501$ & $\mathbf{[0.01752,\ 0.55512]}$ \\
 & RMSE & $+0.57600$ & $\mathbf{[0.11026,\ 1.35236]}$ \\
 & Pearson & $+0.03130$ & $\mathbf{[0.00355,\ 0.10440]}$ \\
 & Spearman & $+0.05771$ & $\mathbf{[0.01883,\ 0.12411]}$ \\
 & $R^2$ & $+0.06043$ & $\mathbf{[0.00607,\ 0.18312]}$ \\
\midrule
ImageNet16-120 (partial) & MAE & $-0.02675$ & $[-0.15252,\ 0.10334]$ \\
 & RMSE & $+0.13138$ & $[-0.01188,\ 0.31777]$ \\
 & Pearson & $+0.00569$ & $[0.0000147,\ 0.01570]^\ast$ \\
 & Spearman & $+0.00702$ & $[-0.00155,\ 0.02553]$ \\
 & $R^2$ & $+0.01140$ & $[-0.00067,\ 0.02931]$ \\
\bottomrule
\end{tabular}
\end{table}

\emph{Analytic intervals for Pearson correlation.}
The Pearson comparison asks whether the predictions of A+LC+T
correlate more strongly with recorded target accuracy than those of
A+LC. The two correlations share one variable, the target accuracy,
and are computed
on the same architectures, so they are overlapping and dependent and
a test for independent correlations does not apply. Zou's
method~\cite{Zou2007} builds a Fisher-$z$ confidence interval for
each correlation, transforms both back to the correlation scale, and
combines them into an interval for their difference using the
estimated correlation between the two correlation estimates, which
depends on the correlation between the two prediction vectors. It provides
a confidence-interval approach to comparing dependent, overlapping
correlations, an alternative to significance tests such as those of
Steiger and Williams, and requires no resampling.
Zou's intervals for differences between dependent, overlapping
correlations~\cite{Zou2007} exclude zero for the Pearson increase on
all three datasets (Table~\ref{tab:sm-lc-zou}). These intervals
treat every architecture as independent, although similar
architectures (from the same operation family) tend to behave alike.
When whole families are resampled instead, the plain percentile
intervals for Pearson include zero on all three datasets, whereas the
BCa intervals exclude zero on both CIFAR datasets.
They are therefore reported here as a sensitivity analysis only.

\begin{table}[H]
\centering
\caption[Taylor beyond loss/confidence, Zou intervals]{Post-hoc
Pearson increases from adding Taylor to accuracy and
loss/confidence, all available test records, with unadjusted 95\%
Zou intervals for dependent, overlapping correlations. The intervals
use an independent-row approximation and ignore operation-family
clustering.}
\label{tab:sm-lc-zou}
\footnotesize
\rowcolors{2}{}{rowtint}
\begin{tabular}{@{}l?r?r?r?c@{}}
\toprule
Dataset & A+LC & A+LC+T & Increase & Zou 95\% interval \\
\midrule
CIFAR-10-valid & 0.94205 & 0.96255 & $+0.02051$ & $[0.01276,\ 0.03083]$ \\
CIFAR-100 & 0.85958 & 0.89088 & $+0.03130$ & $[0.01745,\ 0.04976]$ \\
ImageNet16-120 (partial) & 0.94563 & 0.95132 & $+0.00569$ & $[0.00073,\ 0.01260]$ \\
\bottomrule
\end{tabular}
\end{table}

\emph{Dependence on interval construction.}
Percentile intervals from the same family bootstrap include zero for
every comparison except the CIFAR-100 Spearman increase. These
analyses use the same predictions and are not independent
confirmations. Evidence for
the Taylor increment beyond loss and confidence therefore depends on
the interval construction and is presented as post-hoc support, not
as a pre-specified result.

\section{Controlled Taylor Acquisition Study}
\label{sm:acq}

For Taylor to be useful in practice, its measurement has to be
reproducible. This study varies the measurement settings on
LEMUR candidates, independently of any predictor.

\subsection{Design}

The cohorts contain 15 CIFAR-10, 166 CIFAR-100, and 159
ImageNette architecture groups from the inner-training partition
of the first outer fold, with representatives chosen
deterministically. The CIFAR-100 cohort reuses verified
measurements from an earlier run of the same protocol.

Candidates are trained with seed 777, frozen model and transform
sources, their recorded training batch sizes and
hyperparameters, and a nominal 50-epoch schedule.
Taylor is measured right after epochs 1--3 at in-memory
observation points, without saving model checkpoints.

The design crosses analysis batch size (32 or 128), network mode
(evaluation or training), augmentation (off or on), and
cross-entropy reduction (mean or sum).
Two minibatches for each acquisition seed (101, 202, 303) give
six repeats per condition.
The reference condition is batch 32, evaluation mode, no
augmentation, and mean loss.

Each measurement runs on a copy of the network and records
checks that the original state, module modes, gradients, and
random states are preserved, together with the expected,
measured, and missing modules.

\subsection{Coverage and State Checks}

Candidate completion is 14/15, 163/166, and 152/159.
Measurement failures included out-of-memory errors and
invalid extraction outputs. Candidates failed because of unsupported
preprocessing, failed deterministic-transform checks, one
out-of-memory error, and incompatible image sizes.

Every available state-check file passes all four checks
(42, 490, and 456 files). The CIFAR-100 count includes one
observation point from a candidate that later failed.

\SMAcqCoverageTable

\subsection{Rank Agreement and Repeat Variability}

\begin{figure}[H]
\centering
\includegraphics[width=\textwidth]{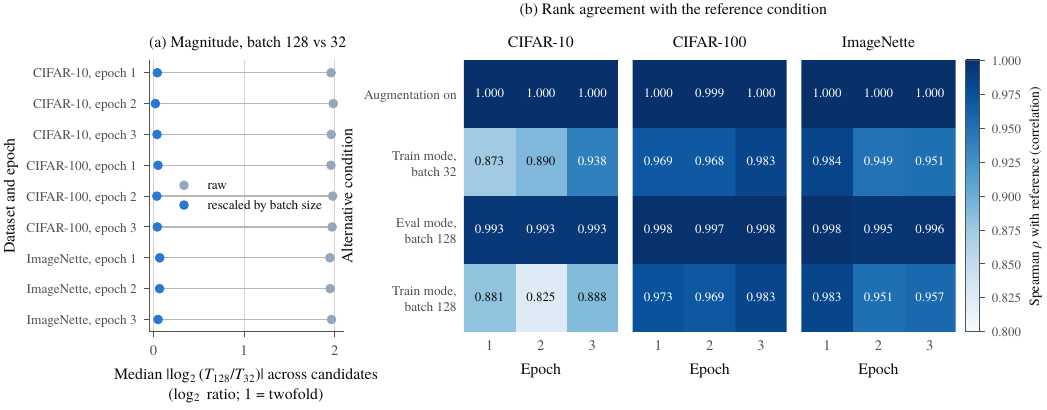}
\caption{Taylor measurement robustness in the controlled acquisition
study. (a) Median absolute $\log_2$ ratio between batch-128 and
batch-32 Taylor magnitudes (mean-reduced loss, evaluation mode,
augmentation off), before and after multiplying by the batch size;
a value of 2 is a fourfold difference. (b) Spearman correlation
between Taylor rankings under each alternative condition and the
reference condition (evaluation mode, batch 32, augmentation off).}
\label{fig:sm-robust}

\smallskip
\begin{minipage}{\linewidth}
\footnotesize
\emph{How to read:} this figure checks whether the Taylor measurement
itself is stable when technical settings change; no predictor is
involved. Each alternative changes one or two settings relative to the
reference (batch 32, evaluation mode, no augmentation, mean loss).
(a)~Each row compares Taylor measured on a batch of 128 with a batch of
32 for the same candidates. On the $x$-axis, 0 means identical values,
1 a twofold and 2 a fourfold difference. The raw values (grey) differ
fourfold, because a mean-reduced loss divides every gradient, and hence
Taylor, by the batch size, and $128/32=4$; after multiplying by the
batch size (blue) the values agree. (b)~Each cell is the Spearman
correlation between the ranking of candidates by Taylor under the
alternative setting and under the reference; 1.000 means the same
order.
\emph{Result:} augmentation and batch size leave the ranking
essentially unchanged (0.993--1.000). Training mode changes it more,
most on CIFAR-10 (0.825--0.938, from only 12--14 candidates), so network mode is the setting that
must be fixed and reported.
\end{minipage}
\end{figure}

Figure~\ref{fig:sm-robust} summarizes the magnitude and ranking
agreement.

Rank comparisons use completed candidates with all repeats
successful and stable module coverage, matched between the
reference and each alternative condition.
Taylor rankings are essentially unchanged by augmentation and by
the batch-size change in evaluation mode. Switching the network
to training mode changes them more, especially on CIFAR-10, so
network mode is the setting to fix and report.

\SMAcqSensitivityTable

Repeat variability in the reference condition is measured by the
coefficient of variation \eqref{eq:sm-cv} over the six measurements.
Medians describe typical variability, and ranges identify the
candidates that vary most.

\SMAcqCVTable

High relative variability was concentrated in a small subset of
candidates. No CIFAR-10 candidate exceeded a coefficient of
variation of 0.5 at any checkpoint. On CIFAR-100, two candidates
exceeded this threshold at epoch 1, one at epoch 2, and none at
epoch 3; only one candidate exceeded 1.0, at epoch 1. On
ImageNette, exactly one candidate exceeded 0.5 at each checkpoint,
and this was the same candidate that exceeded 1.0 at all three
checkpoints. These counts qualify the large maxima in
Table~\ref{smtab:acq-cv}: they reflect a small high-variability
tail rather than uniformly high variability across the eligible
cohort. Nevertheless, single-minibatch measurements should not be
assumed equally reliable for every architecture.

\subsection{Raw and Batch-Rescaled Magnitudes}

Mean-loss scores are rescaled as $\widetilde T_B=BT_B$, and
sum-loss scores are left unchanged.
Matched mean/sum pairs satisfy
$T_{\mathrm{sum}}\approx BT_{\mathrm{mean}}$ within relative
tolerance $10^{-4}$ and absolute tolerance $10^{-10}$ in every
available check (1\,902, 22\,775, and 20\,600 for the three
datasets).

Cross-batch pairs are matched on candidate, epoch, mode,
augmentation, loss reduction, and module coverage, with all
repeats successful.
Discrepancies follow \eqref{eq:sm-acq-discrepancy}
(Section~\ref{sm:sec-math}).
No matched pair has a zero score.

In the evaluation-mode, no-augmentation comparison, the median
raw discrepancy is close to two, as expected from the $1/B$
scaling of a mean loss. Rescaling removes most of it, improving
every eligible CIFAR pair and 136 of 137 ImageNette pairs in each
tested condition, while sum-reduced scores stay unchanged.
Within a fixed batch size, rescaling also preserves rankings.
Multiplying by the batch size therefore substantially improves the
comparability of Taylor magnitudes across batch sizes, without exact
invariance \eqref{eq:sm-batch}.

\SMAcqRescaleTable

\subsection{Recorded Extraction Time}

For each completed candidate, we take the median duration of its
successful evaluation-mode, no-augmentation, mean-loss
measurements over epochs and repeats. The table reports the
median and range of these candidate medians.

\SMAcqTimingTable

\section{Nested Architecture-Grouped Evaluation of Taylor}
\label{sm:nested-taylor}

Because Taylor was chosen on the selection split's test records,
we also estimate its benefit with configuration selection kept
entirely inside the training data.

\subsection{Partitions and Inner Selection}

The frozen 1\,151-record snapshot contains 651 groups, formed as
connected components of model-name aliases and identical parsed
model source. Three outer folds are allocated deterministically
and balanced by size, without using prediction targets, and each
development partition contains an inner grouped
training/validation holdout.

\SMNestedPartitionsTable

The search compares Taylor and no-layer inputs, the historical
and compact prompt formats, and learning rates
$5\times10^{-5}$ and $10^{-4}$. Each of the eight configurations
per fold uses three early accuracies, no ZCPs, Qwen3-8B, and seven
fitting epochs. The full procedure, from inner search to outer
refits, is run separately for each predictor seed 42--47, so the
selected configuration can differ between seeds.

The configuration with the lowest inner classification RMSE is
selected. Invalid, nonfinite, or out-of-range predictions are
scored with absolute error 100 instead of being dropped, and ties
go to the lower trial identifier.
All selections were locked before the outer inputs were prepared
and evaluated. Table~\ref{smtab:nested-selections} reports the
locked selections for all six predictor seeds. Seed 43 selected
Taylor in every fold, whereas seed 44 selected no-layer inputs in
every fold. Seeds 42, 45, 46, and 47 selected a mixture of feature
conditions across folds. These choices were based exclusively on
inner-validation classification RMSE, not outer-test performance.

\SMNestedSelectionsTable

\subsection{Matched Outer Refits}

On each complete outer development partition, we fit a fresh
Taylor predictor and a fresh no-layer predictor that share the
fold's selected prompt and learning rate.
Each seed involves 24 inner fits and six outer refits.
For every seed, the outer inputs, selection locks, and prediction
files matched their recorded checksums, and every classification
prediction was valid.

\subsection{Combined Out-of-Fold Results}

Each of the 1\,139 classification records receives one outer
prediction per condition and seed. Metrics are computed on the
pooled out-of-fold predictions within each seed and then averaged
over the six seeds; predictions are not ensembled.
No target threshold is applied; the 12 detection and
segmentation records remain in the output files.

\SMNestedSeedTable

Taylor has lower MAE than no-layer inputs in all six seeds
(Table~\ref{smtab:nested-seeds}). RMSE, Pearson and Spearman
correlation, and $R^2$ favor Taylor in four seeds; seeds 42 and 46
favor no-layer inputs on all four.
The inner-selected procedure follows each fold's locked feature
choice. Because it can combine Taylor and no-layer predictions
across folds, its pooled metrics need not lie between the two arms:
in seed 46 it is lower than both on MAE and RMSE, and in seed 42 it
has the highest RMSE.

\SMNestedPooledTable

Averaged over seeds, Taylor lowers MAE by 0.264 points and RMSE by
0.256 points, and the correlations and $R^2$ also favor Taylor
(Table~\ref{smtab:nested-pooled}).
The paired bootstrap draws 10\,000 architecture-group resamples,
stratified within each outer fold, and applies the same resample
to both conditions and every seed.
The unadjusted MAE interval excludes zero; after Bonferroni
correction over the five metrics, every interval includes zero.
BCa intervals from the same resampling scheme agree: MAE
$+0.264$ $[0.020,\ 0.526]$ unadjusted and $[-0.053,\ 0.605]$ after
Bonferroni-5 adjustment, with the RMSE, correlation, and $R^2$
intervals including zero in both cases.
Seed agreement is descriptive, because all seeds share the same
records and folds; Section~\ref{sm:limitations} states the
conditioning of these intervals.

\section{Limitations and Interpretation Boundaries}
\label{sm:limitations}

\subsection{Selection and Statistical Inference}

LEMUR test records informed feature and endpoint selection;
multiplicity correction does not remove this selection effect.
NAS-Bench-201 and nested evaluation provide complementary
evidence, but selection-split findings remain exploratory.
The LEMUR experiments establish accuracy-estimation benefits, not a
within-task architecture-selection advantage. Grouping architectures by name and source keeps
known duplicates out of the test set, but two differently named
architectures can still be nearly the same network.
Seed-level intervals describe fitting variability on fixed
records; paired intervals condition on fitted predictors.
Same-seed repetitions are not independent seeds, and cell-wise
sign flips ignore shared record and seed structure.

The analytical dCor test requires caution for small scalar
samples. MIC uses an equipartition approximation rather than
optimized MIC or MIC$_e$. Places365 has five records in the
predictor snapshot; its separate same-epoch dependence estimates
use only 7--10 complete pairs.

\subsection{Inputs and Interpretation}

Classical and Qwen predictors use different representations.
Individual-layer comparisons also change context length,
batching, and one fitting record; initialization-time versus
early-training comparisons change predictor family and inputs,
not measurement time alone.

LODO and LOFO results are setting-dependent, some groups are
small, and Taylor LOFO also changes ZCP inclusion.
Target-derived collapse references are descriptive, while pooled
correlations establish neither within-task ranking quality nor
an early-stopping policy.

The risk framework assumes that adding an input does not lower the
fitting error. Conditional redundancy and estimation error are possible
explanations, not identified mechanisms. Substitution coordinates
share an oppositely signed RMSE term, and feature conditions
share test records. The ensemble-size fit is algebraic for
subsets of a fixed predictor pool; ensembling adds fitting and
inference cost.

The local Taylor expansion does not bound actual layer-removal
loss. The scalar example assumes dynamics, does not establish
information unique to Taylor over loss or confidence, and does
not guarantee learnability from finite data.

\subsection{NAS-Bench-201 and Loss/Confidence}

NB201 uses one frozen grouped split per dataset and fresh
within-dataset fits, not zero-shot transfer; target and
early-accuracy definitions vary across datasets.
Ridge preprocessing precedes internal cross-validation, and
the ImageNet16-120 Qwen mixed model retains a boundary warning.

The four-arm ImageNet16-120 cohort is a nonrandom partial sample
from interrupted ordered shards; bootstrap intervals omit this
selection uncertainty. Acquisition uses one training seed, and
identical HistGB predictions across seed labels do not measure
fitting variability. Incremental MAE intervals beyond loss and
confidence include zero, establishing neither superiority nor
equivalence; multiplicity correction is within dataset. Post-hoc
BCa support for MAE and RMSE depends on interval construction, and
the classical and Qwen predictors use different representations.

\subsection{Controlled Acquisition}

Controlled measurements do not reproduce every historical
extraction version. The stored LEMUR and NAS-Bench-201 Taylor values were
measured in training mode, where rankings agree least with the
evaluation-mode reference ($\rho=0.83$), so the predictive results are
conditional on that mode. Stored LEMUR Taylor values use each
candidate's training batch size (1 to 4096) without batch rescaling,
and no predictor receives the batch size, so part of their variation
reflects batch size rather than network state; NAS-Bench-201 uses one
fixed batch of 256. State checks cover tracked quantities at
documented observation points; failures and missing coverage
restrict comparisons to condition-specific successful subsets.

CV combines minibatch and acquisition-seed variation and can
increase with a small mean. Batch rescaling improves typical
magnitude agreement, not universal invariance; downstream
predictive effects were not tested.

Timings include copying and cleanup, are not hardware-matched
or isolated kernel measurements, and use all successful
observations rather than complete repeats.
The 0.49\,s benchmark in Section~\ref{sm:sec5} uses a separate
cohort and setup.

\subsection{Nested Evaluation}

Nested evaluation covers a restricted frozen search space, uses
one inner holdout per fold, and groups aliases and identical
parsed source without guaranteeing semantic separation.
Both outer arms share a jointly selected prompt and learning
rate rather than separately optimized settings.

Six predictor seeds share records and folds. Paired intervals
condition on observed folds, fitted predictors, and inner
selections, without repeating selection or resampling seeds;
none excludes zero after Bonferroni correction across five
metrics. Different populations and partitions prevent a direct
before-and-after error comparison with the 115-record
selection split.